\documentclass[10pt, a4paper, copyright, nonumbering]{mll_style}

\usepackage{natbib}
\setcitestyle{authoryear,round,citesep={;},aysep={,},yysep={;}}
\usepackage{xspace}
\usepackage{adjustbox}
\usepackage{array}
\usepackage{float}
\usepackage{placeins}
\usepackage{dblfloatfix}
\usepackage{enumitem}
\usepackage{setspace}
\usepackage{multirow}
\usepackage{makecell}
\usepackage{longtable}
\usepackage{xltabular}
\usepackage{threeparttable}
\usepackage{siunitx}
\usepackage{pdflscape}
\usepackage{mathtools}
\usepackage{bm}
\usepackage{dsfont}
\usepackage{subcaption}
\usepackage{tikz}
\usepackage{pgfplots}
\pgfplotsset{compat=1.18}
\usepackage{algorithm}
\usepackage{algpseudocode}
\usepackage{listings}
\usepackage[capitalize,noabbrev]{cleveref}
\usepackage[textsize=tiny]{todonotes}
\usepackage{fontawesome5}
\usepackage[most]{tcolorbox}
\usepackage{CJKutf8}
\usepackage{pifont}
\usepackage{caption}
  \usepackage{etoolbox}
  \AtBeginEnvironment{tabular}{\scriptsize}

\usepackage{booktabs}
\usepackage{pifont}

\usepackage{tabularx}
\usepackage{array}
\usepackage{multirow}
\usepackage{xcolor}
\usepackage{enumitem}
\usepackage{float}
\usepackage{fvextra}
\usepackage{fancyvrb}
\usepackage{colortbl}
\usepackage{wrapfig}
\usepackage{graphicx} 
\usepackage{tcolorbox}\tcbuselibrary{breakable,skins}
\usepackage{fancyvrb}
\newcounter{promptbox}
\usepackage{xspace}
\usepackage{amsmath} 
\usepackage{booktabs} 
\usepackage{amssymb}
\usepackage{makecell}
\usepackage[utf8]{inputenc}

\usepackage{booktabs}
\usepackage{tabularx}
\usepackage{array}
\usepackage[table]{xcolor}

\newcommand{\best}[1]{\cellcolor{blue!12}\textbf{#1}}
\newcommand{\second}[1]{\cellcolor{blue!5}#1}
\newcolumntype{L}{>{\raggedright\arraybackslash}X}
\providecommand{\llj}{\textsuperscript{\rmfamily\tiny *}}
\newcommand{\openai}{\raisebox{-1.2pt}{\includegraphics[height=0.90em]{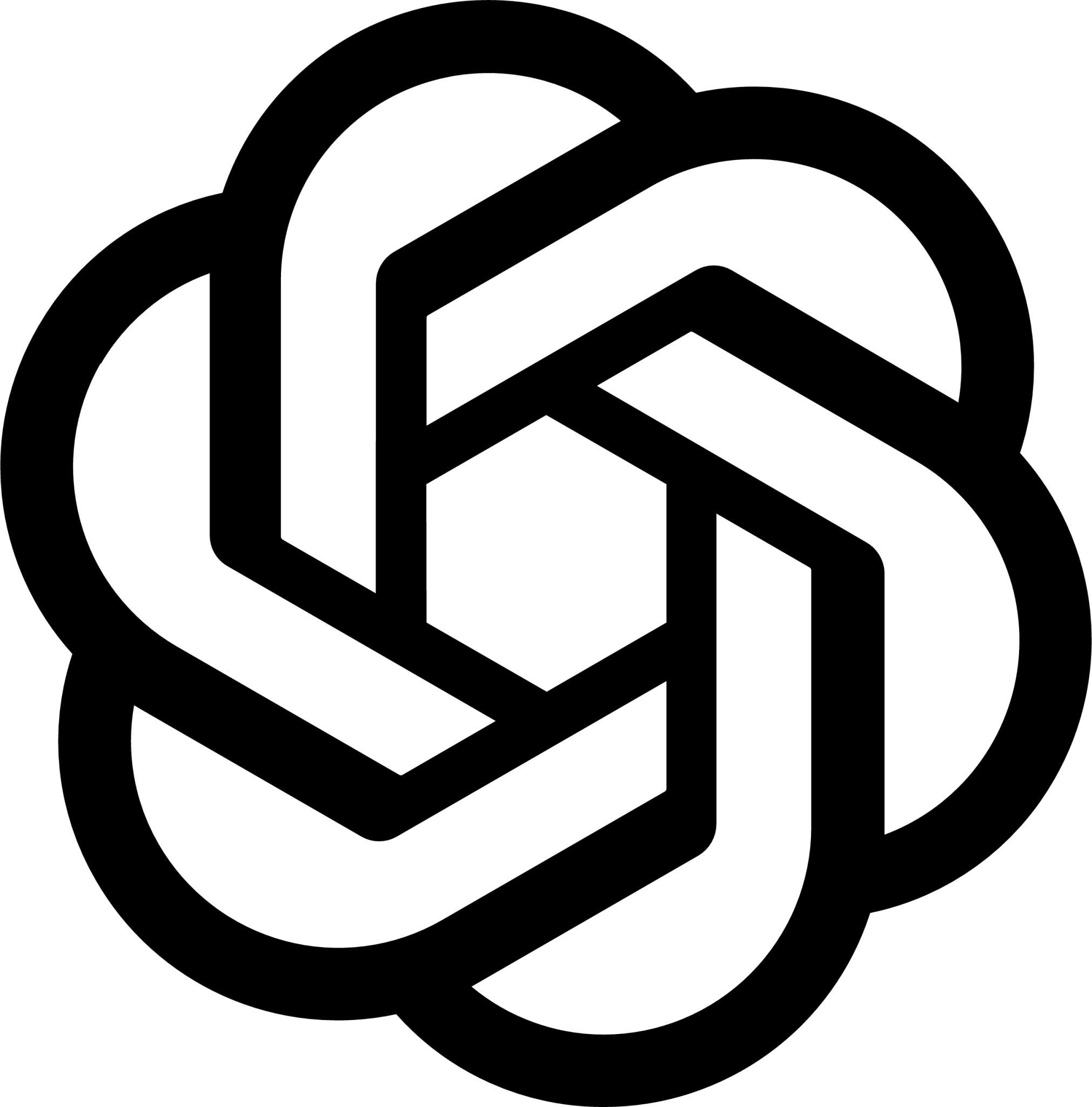}}\xspace}

\newcommand{\deepseek}{\raisebox{-1.0pt}{\includegraphics[height=0.80em]{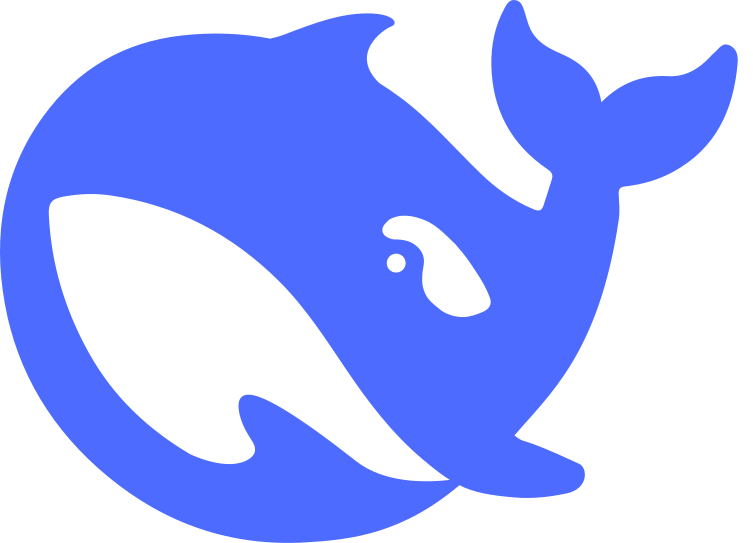}}\xspace}

\newcommand{\meta}{\raisebox{-0.7pt}{\includegraphics[height=0.85em]{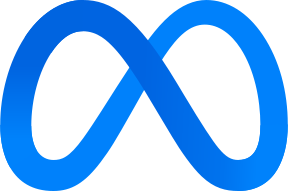}}\xspace}

\newcommand{\google}{\raisebox{-1.0pt}{\includegraphics[height=0.90em]{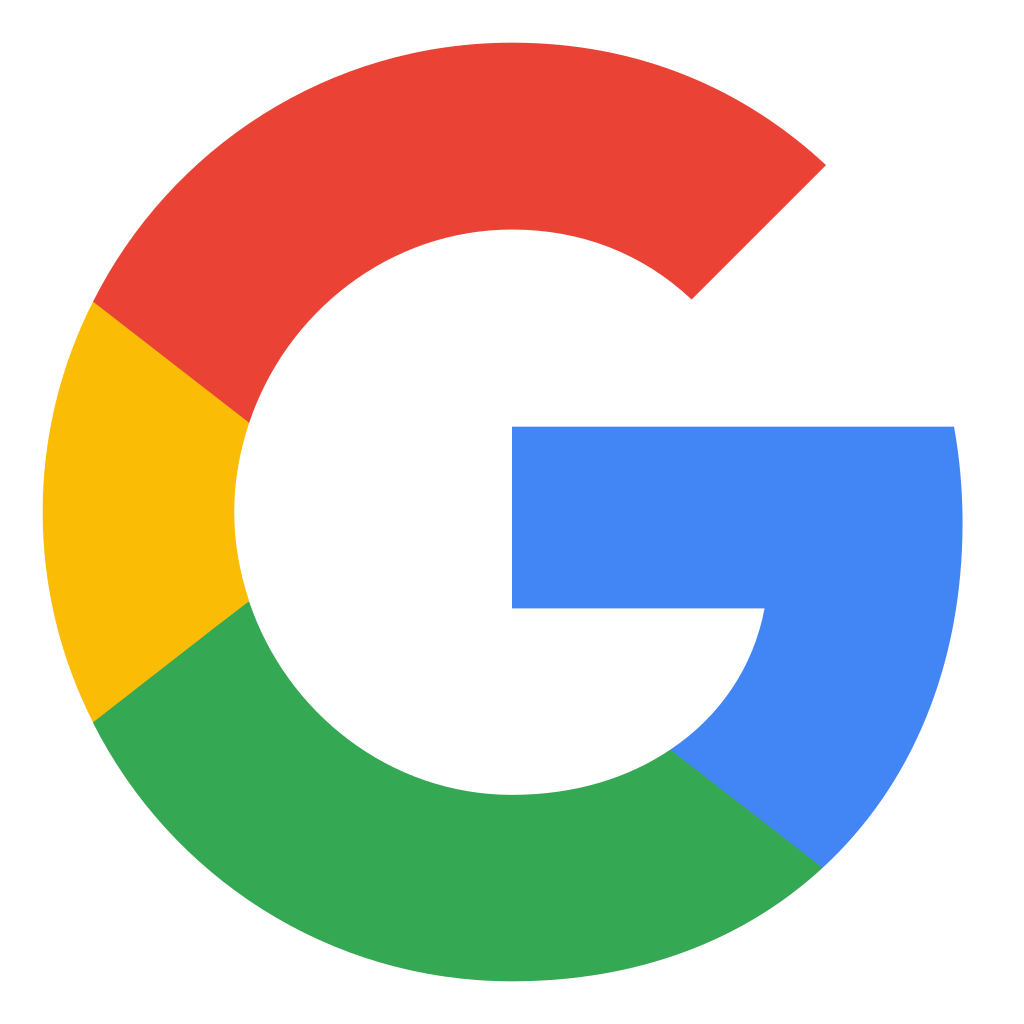}}\xspace}

\newcommand{\qwen}{\raisebox{-1.0pt}{\includegraphics[height=0.90em]{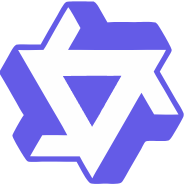}}\xspace}

\newcommand{\claude}{\raisebox{-1.2pt}{\includegraphics[height=0.90em]{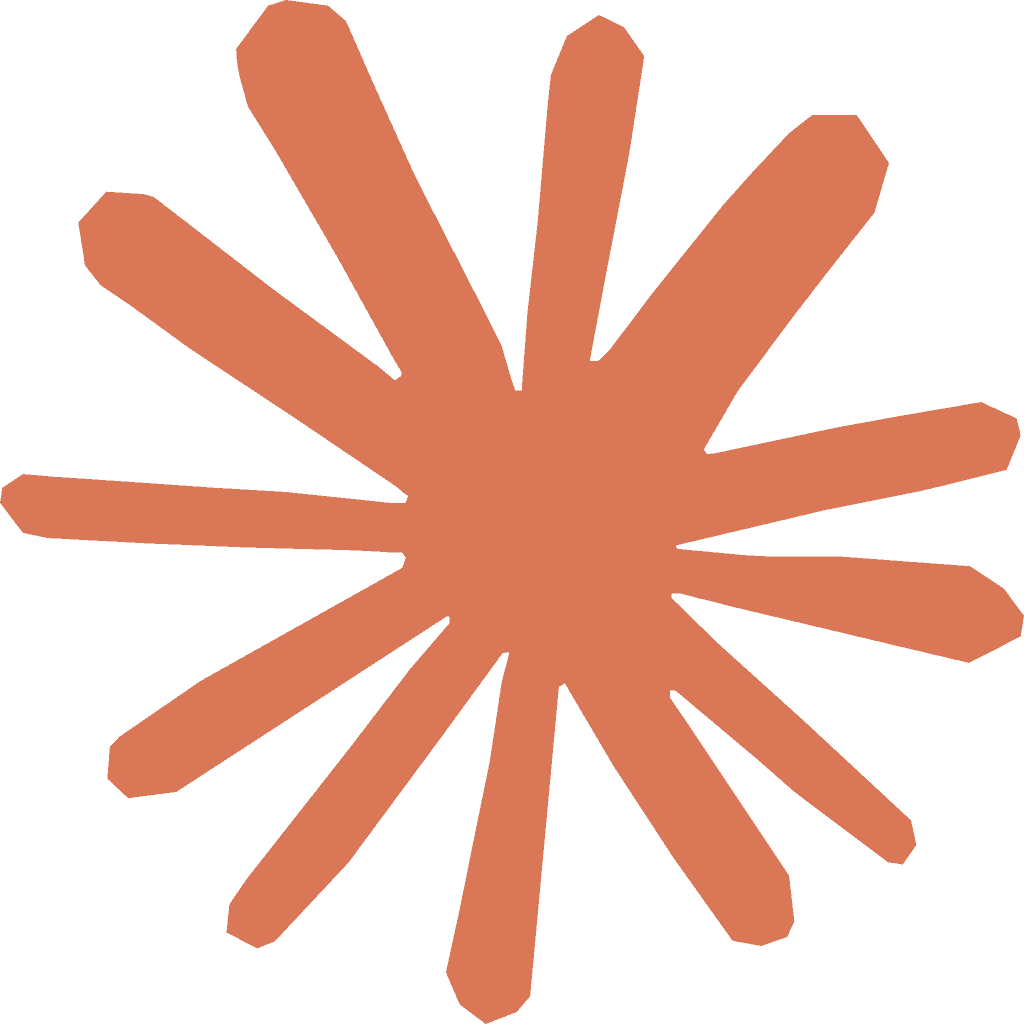}}\xspace}

\newcommand{\grok}{\raisebox{-1.5pt}{\includegraphics[height=1.00em]{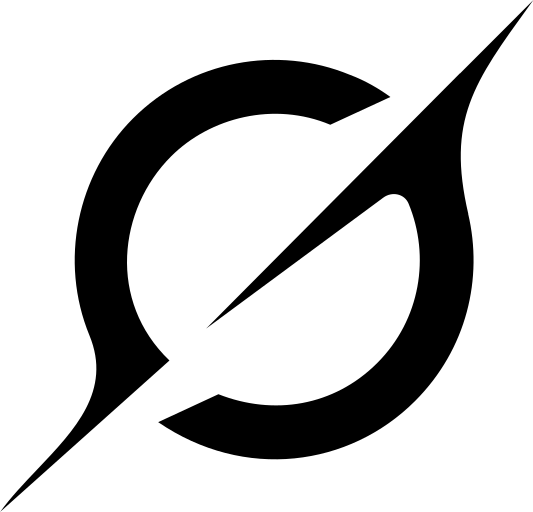}}\xspace}

\newcommand{\kimi}{\raisebox{-1.2pt}{\includegraphics[height=0.95em]{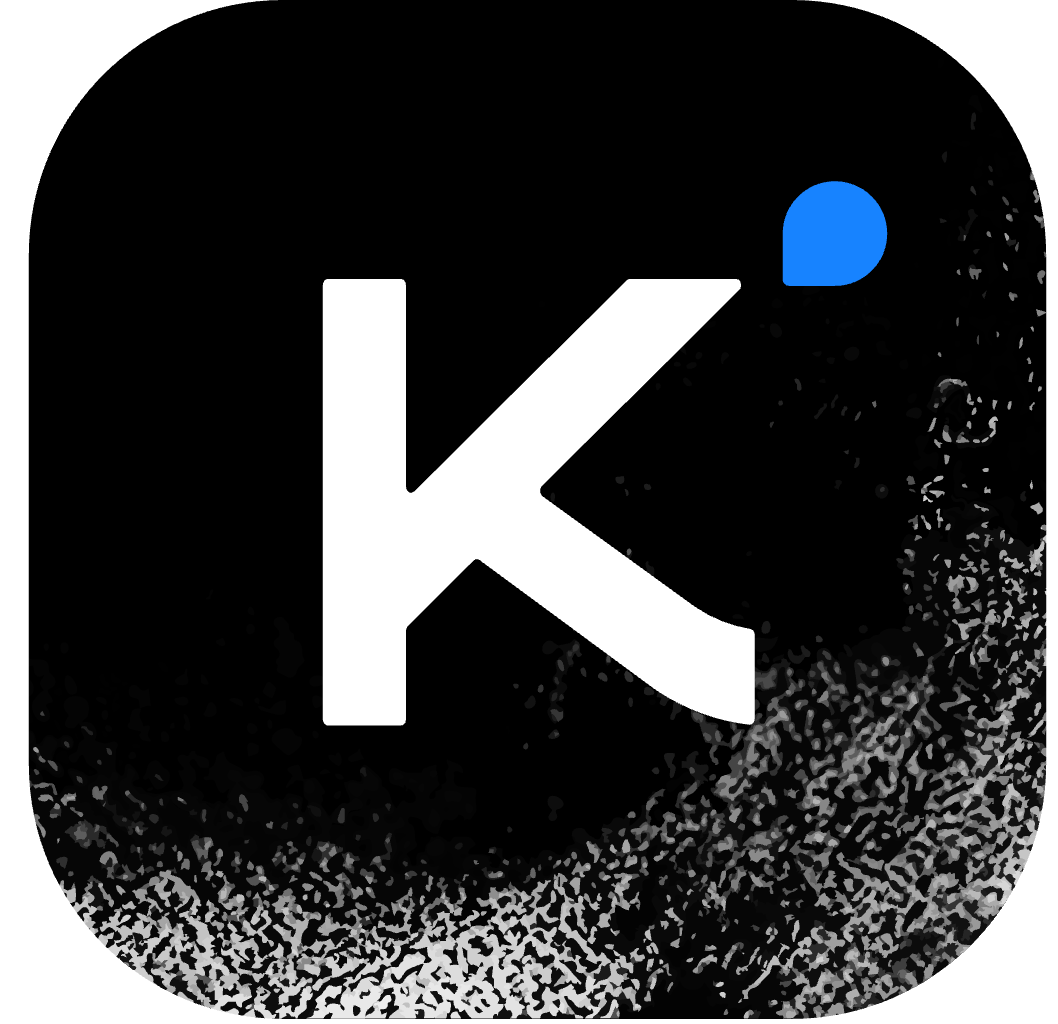}}\xspace}

\newcommand{\lingshu}{\raisebox{-1.3pt}{\includegraphics[height=1.00em]{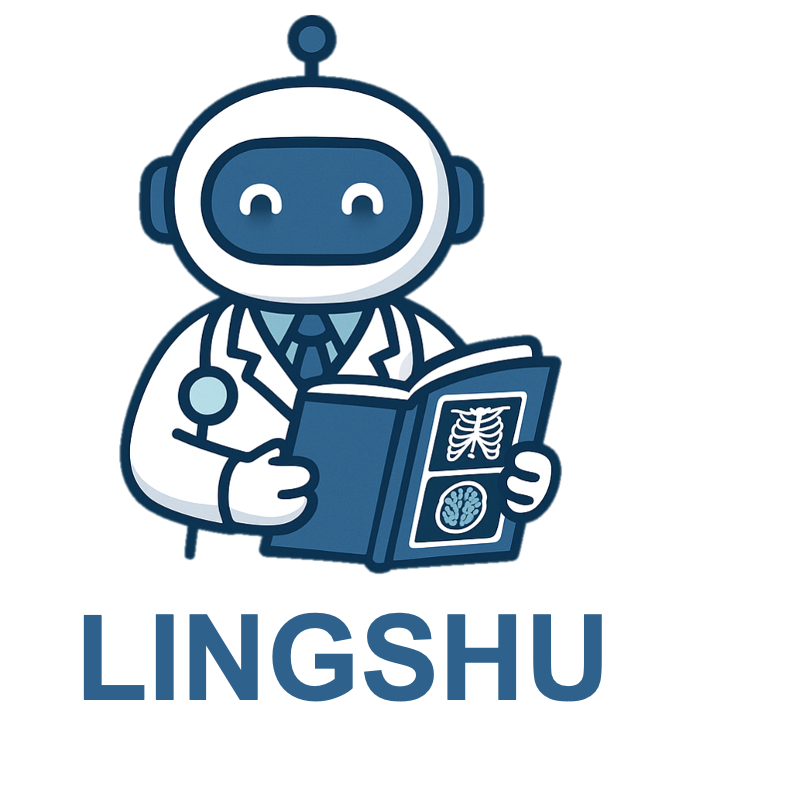}}\xspace}

\newcommand{\website}{\raisebox{-1.3pt}{\includegraphics[height=1.00em]{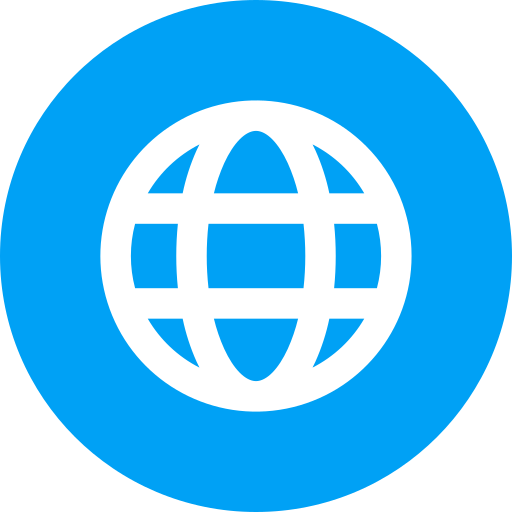}}\xspace}

\newcommand{\sd}[1]{\,$_{\pm#1}$}
\newcommand\benchmark{\textsc{ClinTRACE}\xspace}

\usepackage[toc,page,header]{appendix}
\usepackage{minitoc}
\usepackage{titletoc}

\definecolor{blkA}{RGB}{245,247,255} 
\definecolor{blkB}{RGB}{245,250,245} 
\definecolor{blkC}{RGB}{255,247,245} 
\definecolor{gainGreen}{RGB}{24,130,72}
\definecolor{mutedGray}{RGB}{120,120,120}

\theoremstyle{plain}

\theoremstyle{definition}

\theoremstyle{remark}

\newif\ifUseAbbrev
\UseAbbrevfalse %

\reportnumber{001}

\title{\benchmark: Benchmarking Clinical Reasoning as Evidence Accumulates}

\date{}

\author[*]{%
  \textbf{Zhiwen You}\textsuperscript{\normalfont 1}\quad
  \textbf{Austin C. Rezigh, MD}\textsuperscript{\normalfont 2}\quad
  \textbf{Zihui Yun}\textsuperscript{\normalfont 3}\\
  \vspace{-5pt}
  \textbf{Alec B. Rezigh, MD}\textsuperscript{\normalfont 4}\quad
  \textbf{Saman Nematollahi, MD}\textsuperscript{\normalfont 5}\quad
  \textbf{Yue Guo, MBBS, PhD}\textsuperscript{\normalfont 1}\\
  \vspace{6pt}
  {\normalsize \textsuperscript{1}School of Information Sciences, University of Illinois Urbana-Champaign}\\
  {\normalsize \textsuperscript{2}Medicine Institute, Allegheny Health Network, Drexel University College of Medicine}\\
  {\normalsize \textsuperscript{3}Independent Researcher}\\
  {\normalsize \textsuperscript{4}Department of Medicine, Baylor College of Medicine}\\
  {\normalsize \textsuperscript{5}Division of Infectious Diseases, Department of Medicine, University of Arizona College of Medicine}\\
  \vspace{8pt}
  {\website \href{https://fairhealth.github.io/clintrace/}{fairhealth.github.io/clintrace}}
  \vspace{-10pt}
}

\begin{abstract}
AI-assisted clinical decision support requires large language models (LLMs) to reason and make decisions as evidence accumulates, rather than merely predict final diagnoses. However, existing benchmarks rarely provide expert reasoning traces aligned with the evidence available at each stage, making it difficult to assess how models reason and adapt to new information. To address this gap, we introduce \benchmark, a longitudinal clinical reasoning benchmark built from live, multi-expert discussions of real-world cases. Unlike retrospective rationales, these discussions capture physicians' reasoning before subsequent findings are revealed, providing a direct reference for evaluating how clinical reasoning evolves over time. Using a physician co-designed taxonomy and an audited data-extraction pipeline, we structure these discussions into time-aligned trajectories that link available evidence to expert interpretations, hypothesis updates, and proposed actions. The dataset includes 1,464 public cases with 84,044 atomic reasoning steps, plus 184 non-public cases reserved for evaluation. We formulate five complementary tasks to evaluate longitudinal clinical reasoning, covering progressive diagnosis and reasoning, action planning, hypothesis tracking, evidence--hypothesis relation prediction, and clinical statement typing. Evaluation of 11 general-purpose and medical LLMs reveals a substantial gap between diagnostic accuracy and the ability to capture expert reasoning. The leading model achieves 76.7\% top-5 diagnostic accuracy but only 33.3\% reasoning comprehensiveness. Supervised fine-tuning improves selected longitudinal reasoning capabilities and shows promising transfer beyond \benchmark, with diagnostic gains on two external benchmarks. By providing detailed expert reasoning references throughout the diagnostic process, \benchmark examines where model reasoning differs from expert reasoning and studies the value of expert trajectories for model training. We release the public dataset by request and retain the non-public cases as a protected evaluation set.

\end{abstract}
\begin{document}
\begin{CJK*}{UTF8}{gbsn}

\doparttoc
\faketableofcontents

    \maketitle

\section{Introduction}

Clinical diagnosis is not a one-shot prediction task. As patient information accumulates, clinicians interpret new evidence, revise diagnostic hypotheses, and select appropriate next actions~\citep{norman2010diagnostic,sox2024medical}. Final diagnosis accuracy captures only the endpoint of this process. A model may reach the correct diagnosis while overlooking important evidence, retaining hypotheses contradicted by new findings, or proposing inappropriate actions~\citep{hager2024evaluation,you2026plainqafact,qiu2025quantifying,chen2026grounding}. This distinction matters for clinical decision support, as randomized trials show that strong standalone model performance does not consistently translate into improved clinician performance when LLM assistance is introduced~\citep{goh2024,goh2025gpt4,qazi2026diagnostic,everett2026tool,you2026improving,rounding2026impact}. Evaluating clinical AI therefore requires assessing not only what models ultimately predict, but also how their reasoning and decisions evolve as a case unfolds.

Evaluating this process requires aligning three elements at each stage: the information available at that time, the judgments made before future findings are known, and the resulting updates to hypotheses and actions. Existing benchmarks rarely preserve all three. Endpoint-oriented benchmarks primarily evaluate predictions from complete cases or accumulated electronic health records (EHRs)~\citep{jin2021disease,wornow2023ehrshot,cui2025timer}; rationale-based benchmarks often reconstruct reasoning after the outcome is known~\citep{wu2025medcasereasoningevaluatinglearningdiagnostic,qiu2025quantifying,zhou2025medthink}; and sequential or interactive benchmarks generally lack aligned step-level references from clinicians reasoning under the same partial information~\citep{agentclinic2026,medagentbench2025,vivabench2025,erreason2025}. Consequently, these settings cannot directly test whether a model updates its reasoning prospectively as evidence arrives or produces a plausible explanation only after sufficient diagnostic information is available (Table~\ref{tab:benchmark_comparison}).

Live, staged clinical case discussions provide a natural source of expert reasoning aligned with the evidence available at each stage. Building on this setting, we introduce \benchmark (\textbf{Clin}ical \textbf{T}rajectories of \textbf{R}easoning \textbf{A}cross \textbf{C}umulative \textbf{E}vidence), a longitudinal clinical reasoning benchmark built primarily from Virtual Morning Report (VMR) sessions hosted by the Clinical Problem Solvers (CPSolvers), a global community focused on clinical reasoning education. In each session, a presenter reveals a de-identified real-world case in stages, while multiple medical discussants led by at least one physician  verbalize their reasoning without access to subsequent findings. We structure these discussions into trajectories that link the available evidence at each stage to expert interpretations, diagnostic hypothesis updates, and proposed actions. We further include 184 non-public cases from RLR, a subscription-only CPSolvers series in which two world-level physician-educators present cases to one another and reason through evidence as it is revealed. Our evaluation of 11 general-purpose and medical LLMs shows that strong diagnostic performance does not necessarily translate into complete coverage of the intermediate reasoning documented by experts.

Our contributions are:
\begin{itemize}[noitemsep, topsep=1pt, leftmargin=10pt]

\item \textbf{Live, staged expert reasoning dataset.}
We construct \benchmark from multi-expert case discussions using a physician co-designed taxonomy and audited extraction pipeline, providing time-aligned reasoning traces in a public corpus and a protected evaluation set (\S\ref{sec:data-collection}).

\item \textbf{Longitudinal evaluation framework.}
We formulate five complementary tasks and a time-aware protocol to assess how models interpret evidence, revise hypotheses, and select actions as cases unfold, extending evaluation beyond final-diagnosis accuracy (\S\ref{sec:benchmark-tasks}).

\item \textbf{Systematic analysis of model behavior.}
We evaluate 11 general-purpose and medical LLMs under three prompting strategies that differ in the clinical information and expert guidance provided, showing that strong diagnostic performance coexists with incomplete coverage of expert reasoning. Further analyses characterize differences in reasoning composition and timing (\S\ref{sec:experiments}).

\item \textbf{Learning from expert trajectories.}
Fine-tuning on two open-source LLMs using expert reasoning trajectories improves coverage of expert reasoning and recall of newly added diagnostic hypotheses, while \texttt{Llama} also achieves improved diagnostic accuracy on two external benchmarks (\S\ref{sec:experiments}).

\end{itemize}

\newcommand{\sectionrow}[1]{%
  \rowcolor{black!4}
  \multicolumn{7}{@{\hspace{2pt}}l@{\hspace{2pt}}}{\textit{#1}} \\
}

\begin{table*}[!h]
\centering
\caption{\centering Comparison of representative clinical reasoning benchmarks.}
\label{tab:benchmark_comparison}
\scriptsize
\setlength{\tabcolsep}{2.5pt}
\renewcommand{\arraystretch}{1.08}

\begin{tabular*}{\textwidth}{@{\extracolsep{\fill}}l r l l l l l@{}}
\toprule
\textbf{Benchmark} & \textbf{N} & \textbf{Source} & \textbf{Flow} &
\textbf{Reference} & \textbf{Targets} & \textbf{Access} \\
\midrule

\sectionrow{Static endpoint evaluation}

MedQA \citep{jin2021disease}
& 12,723 & USMLE & Complete & -- & Dx & Open \\

DiagnosisArena \citep{zhu2025diagnosisarena}
& 1,113 & Case Reports & Complete & Endpoint & Dx & Open \\

\sectionrow{Retrospective reasoning evaluation}

MedThink-Bench \citep{zhou2025medthink}
& 500 & QA/exams & Complete & Post hoc & Dx/Rat & Open \\

DiReCT~\citep{wang2024direct}
& 511 & MIMIC-IV & Complete & Post hoc tree & Dx/Ei & Gated \\

MedCaseReasoning
\citep{wu2025medcasereasoningevaluatinglearningdiagnostic}
& 14,489
& Case Reports
& Complete
& Post hoc report
& Dx/Rat
& Open \\

MedR-Bench \citep{qiu2025quantifying}
& 1,453 & Case Reports & Comp./Inter. & Post hoc report & Ex/Dx/Tx/Dx & Open \\

\sectionrow{Sequential or interactive evaluation}

MIMIC-IV-Ext CDM~\citep{hager2024evaluation}
& 2,400 & MIMIC-IV & Interactive & Guidelines & Tests/Dx/Tx & Gated \\

MediQ~\citep{li2024mediq}
& 1,412 & QA/vignettes & Interactive & -- & Que/Dx & Open \\

SCT-Bench \citep{mccoy2025assessment}
& 750 & Vignettes & Single update & Elicited panel & Hyp & Open/Gated \\

ER-REASON \citep{erreason2025}
& 3,984 & EHR & Staged & Post hoc subset & Dis/Act/Dx & Gated \\

Dinc et al.~\citep{dinc2025comparative}
& 164 & CPSolvers/Custom & Stages & Endpoint & Dx & Open \\

MedChain~\citep{liu2025medchain}
& 12,163 & Online Platform & Sequential & Workflow only & His/Ex/Dx/Tx & Open \\

VivaBench \citep{vivabench2025}
& 1,762 & QA/vignettes & Interactive & -- & His/Test/Dx & Open \\

SDBench~\citep{nori2025sequential}
& 304 & NEJM CPC & Interactive & -- & Que/Dx/Cost & Not released \\

ClinDiag-Benchmark~\citep{chen2026grounding}
& 4,421 & Mixed & Interactive & -- & His/Ex/Test/Dx & Open/Gated \\

\sectionrow{Ours}

\textbf{\benchmark}
& \textbf{1,464 (+184)}
& \textbf{CPSolvers}
& \textbf{Stages}
& \textbf{Live multi exp}
& \shortstack{\textbf{Dx/Rat/Act} \\ \textbf{Hyp/Type}}
& \textbf{O+P} \\

\bottomrule
\end{tabular*}
\vspace{1pt}

{
\textit{Abbreviations:}
Act, action planning;
Comp./Inter., complete/interactive;
Cost, diagnostic cost;
CPC, clinicopathological conference;
Mixed: case reports and MIMIC-IV;
Dx, diagnosis;
Dis, diaposition;
Que, questions
Hyp, hypothesis tracking;
His, history;
Ei, evidence interpretation;
Ex, physical examination;
exp, expert;
O+P, open + proprietary;
Test(s), diagnostic test(s);
Tx, treatment;
Rat, rationale;
Type, statement typing;
USMLE, United States Medical Licensing Examination.
``+184'' denotes our proprietary evaluation set.
}
\end{table*}

\section{Related Work}
\label{sec:related-work}

\textbf{Clinical reasoning benchmarks.}
Clinical benchmarks have assessed medical knowledge through multiple-choice examinations and question-answering tasks~\citep{jin2021disease,zuo2025medxpertqa,usmle2026}, while more recent studies incorporate richer context from clinical vignettes, case reports, and longitudinal electronic health records (EHRs)~\citep{mcduff2025nejm,zhu2025diagnosisarena,you-etal-2024-uiuc,wornow2023ehrshot,fleming2023medalign}. Reasoning-oriented benchmarks further provide rationales or decompose diagnosis into intermediate tasks: MedCaseReasoning and MedR-Bench extract reasoning from published case reports~\citep{wu2025medcasereasoningevaluatinglearningdiagnostic,qiu2025quantifying}, and MedThink adds expert-authored rationales to medical exam questions~\citep{zhou2025medthink}. Longitudinal and interactive benchmarks introduce temporal structure through accumulated EHRs or simulated encounters in which agents acquire information and select actions~\citep{wornow2023ehrshot,pellegrini2025ehrs,agentclinic2026,medagentbench2025,clinicalagent2026,vivabench2025}. However, these settings typically either expose the complete case, focus on prediction or retrospective reasoning generation tasks from fixed inference prompts. Therefore, they provide limited supervision for how expert reasoning evolves as new evidence is revealed. \benchmark is built from de-identified cases presented sequentially in live CPSolvers sessions, aligning each stage of case release with multi-expert clinical discussion. This design yields multi-perspective reasoning trajectories, enabling direct evaluation of both diagnostic outcomes and the evolution of clinical reasoning over time.

\textbf{Process-level evaluation and model--expert comparison.}
Clinical model evaluation commonly emphasizes endpoint diagnosis accuracy, aggregate rationale quality, task completion, or holistic physician ratings~\citep{hager2024evaluation,qiu2025quantifying,amiedm2025,convai2025,you2026alignment}. As shown in Table~\ref{tab:benchmark_comparison}, existing benchmarks span static endpoint, retrospective reasoning, and sequential or interactive settings, but their reference signals are limited to endpoints, post hoc rationales or trees, guidelines, or workflow structure. ER-REASON evaluates multiple stages of an emergency-care workflow, yet it covers only a small subset of post hoc case-level rationale (72 cases) and are reconstructed retrospectively~\citep{erreason2025}. Consequently, these benchmarks provide limited support for identifying where and when model reasoning diverges from clinician reasoning as evidence unfolds. \benchmark uses live multi-expert reasoning as the reference and composes five complementary tasks that compare 11 LLMs with clinicians across diagnosis, evidence attribution, hypothesis revision, action planning, and reasoning composition as cases unfold.

\begin{figure}[!h]
    \centering
    \includegraphics[width=0.85\linewidth]{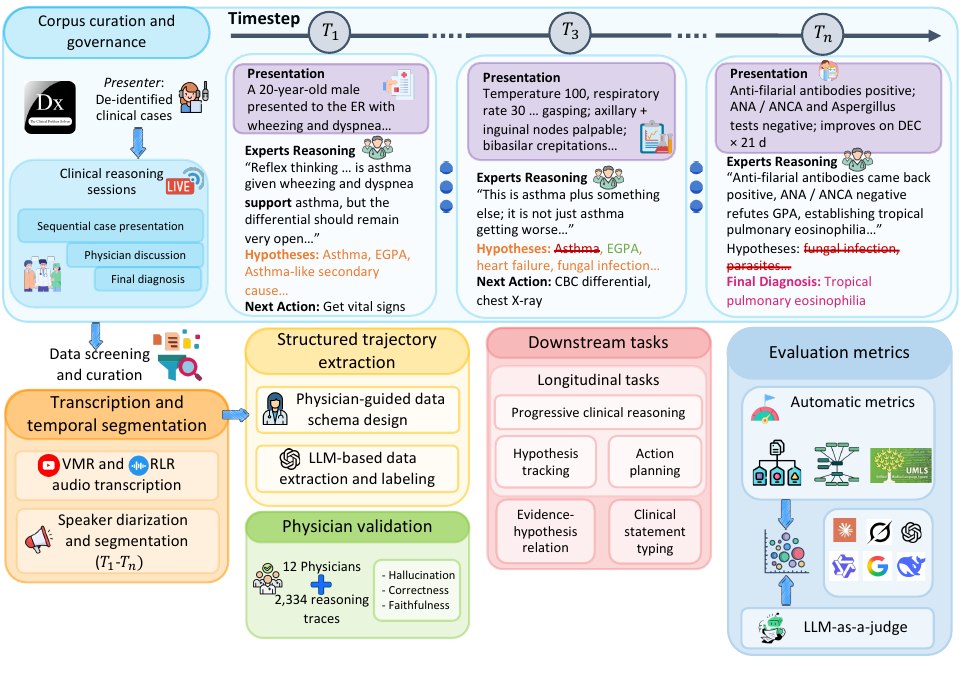}
    \caption{Overview of \benchmark. Expert reasoning traces are aligned with sequentially revealed evidence from real-world clinical cases. The figure illustrates the physician-audited curation pipeline, structured timestep-level annotations, five downstream tasks, and evaluation metrics.}
    \label{fig:diagram}
\end{figure}

\section{Dataset Construction and Validation}
\label{sec:data-collection}

To preserve temporal fidelity and annotation reliability, we construct \benchmark through four stages (Figure~\ref{fig:diagram}): corpus curation and governance, transcription and temporal segmentation, structured trajectory extraction with temporal constraints, and physician validation. We describe each stage below and then characterize the resulting public VMR dataset.

\textbf{Corpus curation and governance.}
We collected 1,498 recordings from the CPSolvers VMR series. After excluding 7 private sessions and 27 sessions containing only informal conversation without clinical case discussion, we retained 1,464 eligible cases. These cases form the public component of \benchmark and are partitioned by case into training, validation, and test splits. We additionally collected 184 cases from the subscription-only RLR series, reserved exclusively for evaluation and withheld from the public release\footnote{The cutoff date for both VMR and RLR data collection is on June 16, 2026.}. The study was approved by our Institutional Review Board and conducted with permission from CPSolvers.

\textbf{Transcription and temporal segmentation.} We convert each recording into a speaker-attributed transcript using diarization to preserve speaker identity across long sessions. We segment each case whenever the designated presenter reveals new clinical information; the presenter does not participate in the diagnostic discussion. Each clinical fact and reasoning statement is anchored to the timestamp of the corresponding presenter turn. We define a \emph{timestep} as one information-release stage, a \emph{reasoning step} as an atomic reasoning statement within a timestep, and a \emph{trajectory} as the ordered sequence of timesteps for a case. At timestep $t_i$, the state includes only information revealed through $t_i$, with no access to future turns ($t_{>i}$). Implementation details are provided in App.~\ref{appx:data-construction}.

\textbf{Structured trajectory extraction and temporal integrity.}
For a case with timesteps ($t_1$ to $t_n$), the representation at timestep $t_i$ includes the case information available through $t_i$, newly introduced evidence, atomic reasoning steps, evidence--hypothesis relations, requested actions, the cumulative set of active diagnostic hypotheses, and whether the final diagnosis has been revealed. The schema and label taxonomy are co-designed with physicians through iterative review and pilot extraction to capture how discussants interpret evidence, generate and evaluate hypotheses, plan actions, and revise the differential diagnosis. We use \texttt{GPT-5.4} through the Microsoft Azure API to conduct data extraction and labeling from speaker-attributed transcripts using physician-reviewed prompts. Each extracted item is anchored to its source timestep, and the representation at $t_i$ excludes any information introduced after $t_i$. We further separate the clinical evidence and record how evidence supports or refutes hypotheses, as well as when hypotheses are added or removed. These annotations provide structured, multi-perspective trajectories rather than a single, uniquely correct reasoning path. Detailed field definitions, taxonomies, and extraction examples are provided in App.~\ref{appx:dataset}.

\textbf{Physician validation.}
We assess extraction fidelity through a field-level physician audit of 48 randomly sampled VMR cases by 12 CPSolvers-affiliated physicians. Six cases are independently reviewed by two physicians and 42 by one, with reviewers judging both faithfulness to the source discussion and label correctness. Across 1,532 annotation units in the double-reviewed cases, physicians achieve 95.7\% agreement, and 97.7\% of individual annotator judgments rate the extracted units as correct. Across 9,450 annotation units in the remaining 42 cases, pooled extraction accuracy is 96.6\%, with 9 of the 11 evaluated fields exceeding 95\% accuracy. These results support the high fidelity of the extracted trajectories to the source discussions. Detailed protocols and results are provided in App.~\ref{appx:human-eval-data-quality}, with the annotation platform shown in App.~\ref{appx:vmr-platform}.

\begin{figure}[!h]
    \centering
    \includegraphics[width=0.85\linewidth]{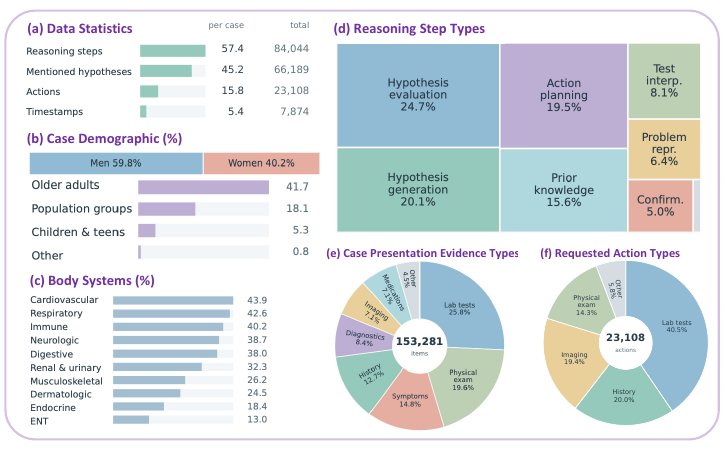}
    \caption{\centering Composition and summary statistics of the public VMR component of \benchmark.}
    \label{fig:vmr-data-stats}
\end{figure}
\textbf{Dataset composition.}
Figure~\ref{fig:vmr-data-stats} summarizes the scale and diversity of the public VMR dataset. The 1,464 cases contain 7,874 timesteps, 84,044 reasoning steps, 66,189 hypothesis mentions, and 23,108 requested actions. Cases span diverse patient groups and organ systems, with broad representation across cardiovascular, respiratory, immune, neurologic, digestive, and other conditions. The annotations cover multiple evidence and action types, while reasoning steps are categorized into functions such as hypothesis generation and evaluation, action planning, test interpretation, and problem representation. Laboratory tests are the most common evidence type in case presentations and the most frequently requested action by experts (see App.~\ref{appx:data-labels} for data composition details).

\section{Tasks and Evaluation Protocol}
\label{sec:benchmark-tasks}

\subsection{Task Formulation}
Clinical reasoning is an iterative process of gathering and interpreting clinical evidence, testing hypotheses, and making diagnostic and management decisions under uncertainty~\citep{sox2024medical}. To assess the different components of this process, we formulate five complementary tasks using sequence-indexed case trajectories (Table~\ref{tab:task_overview}). Three \emph{longitudinal tasks} assess reasoning as evidence unfolds, rather than only after a complete case is available: (1) \emph{progressive diagnostic reasoning} assesses how the differential diagnosis and supporting reasoning evolve over time; (2) \emph{action planning} evaluates prospective diagnostic, monitoring, consultation, and management decisions under partial information; and (3) \emph{hypothesis tracking} compares model-generated hypothesis additions and removals with expert-documented updates following new evidence. Two \emph{pointwise tasks} evaluate local reasoning operations: (4) \emph{clinical evidence and reasoning typing} classifies evidence by information type (e.g., demographic, patient history, clinical symptom, or physical evaluation) and reasoning statements by functional category (e.g., hypothesis generation, hypothesis evaluation, or interpretation of test); and (5) \emph{evidence--hypothesis relation prediction} determines whether a finding supports or refutes a hypothesis. The complete label taxonomy is provided in Table~\ref{tab:extraction_taxonomies}, while per-case counts and token-length statistics are summarized in Table~\ref{tab:dataset_statistics}.

\begin{table*}[!h]
\centering
\caption{\centering Summary of the five downstream tasks of \benchmark.}
\label{tab:task_overview}
\scriptsize
\setlength{\tabcolsep}{5pt}
\renewcommand{\arraystretch}{1.15}
\begin{tabular}{@{}
    >{\raggedright\arraybackslash}p{0.18\textwidth}
    >{\raggedright\arraybackslash}p{0.48\textwidth}
    >{\raggedright\arraybackslash}p{0.27\textwidth}@{}}
\toprule
\textbf{Task} & \textbf{Model input $\rightarrow$ prediction} & \textbf{Reference signal} \\
\midrule

\rowcolor{gray!6}
\textbf{Progressive diagnostic reasoning}
& Case presentation through $t_i$ $\rightarrow$ ranked differential, most likely diagnosis, and supporting reasoning
& Final confirmed diagnosis; reasoning documented through $t_i$ \\
\addlinespace[2pt]

\textbf{Action planning}
& Case presentation through $t_i$ $\rightarrow$ next diagnostic, monitoring, consultation, or management actions and their purposes
& Actions requested before their outcomes were revealed \\
\addlinespace[2pt]

\rowcolor{gray!6}
\textbf{Hypothesis tracking}
& Prior active hypotheses and information newly revealed at $t_{i+1}$ $\rightarrow$ hypotheses to add, retain, or remove and the updated differential
& Hypothesis updates documented after the new information \\
\addlinespace[2pt]

\textbf{Clinical evidence and reasoning typing}
& Evidence span or reasoning statement $\rightarrow$ functional type or reasoning tags
& Annotated statement types and reasoning tags \\
\addlinespace[2pt]

\rowcolor{gray!6}
\textbf{Evidence--hypothesis relation prediction}
& Evidence item and candidate hypothesis $\rightarrow$ support or refute relation with justification
& Physician-verified relation and documented justification \\

\bottomrule
\end{tabular}
\end{table*}

\subsection{Evaluation Protocol}
\label{sec:evaluation_metrics}

We evaluate both final predictions and longitudinal clinical reasoning traces. At each timestep $t_i$, future case data is strictly masked for both model inputs and evaluation references. For evidence–hypothesis relation prediction, we evaluate only physician-verified ``support'' and ``refute'' labels, omitting subjective neutral or weak relations. All task prompts are physician co-designed. To ensure fair comparisons, all models share identical instructions, output schemas, and parsing rules. Task scores are computed per case or timestep. Metrics marked with \llj{} use \texttt{GPT-5.6 Luna} as an LLM judge (LLJ) with default settings. LLJ prompts appear in \ref{appx:llj-prompt}.

\textbf{Diagnosis.} Evaluating diagnostic correctness is challenging because clinically equivalent diagnoses may differ in terminology and coding specificity. To evaluate complementary levels of diagnostic correctness, we report ICD-10 exact match for code-level agreement and top-$k$ differential diagnosis (DDx) accuracy ($k\in\{1,3,5\}$) using an LLJ to determine whether the reference diagnosis is clinically equivalent to any of the first $k$ diagnoses in the ranked differential~\citep{gaber2025evaluating}.

\textbf{Clinical reasoning and planning.} 
Because similar clinical inferences can be expressed in different ways, we use an LLJ to compare model-generated reasoning with expert trajectories. We assess (1) \textit{reasoning trace prevision}, which evaluates the proportion of predicted reasoning statements or actions that matched the clinician reference, (2) \emph{reasoning trace recall}, which measures coverage of reference reasoning steps through semantic matching~\citep{wu2025medcasereasoningevaluatinglearningdiagnostic}, and (3) \emph{reasoning comprehensiveness}, which applies a stricter criterion, crediting a reference rationale only when its key content is explicitly covered without contradictory statements~\citep{zhou2025medthink}. We also measure \emph{clinical concept recall}, defined as $|\mathrm{CUI}_{\mathrm{pred}}\cap\mathrm{CUI}_{\mathrm{ref}}|/|\mathrm{CUI}_{\mathrm{ref}}|$, where $\mathrm{CUI}_{\mathrm{pred}}$ and $\mathrm{CUI}_{\mathrm{ref}}$ are the sets of Unified Medical Language System (UMLS) Concept Unique Identifiers extracted from the predicted and reference reasoning using scispaCy~\citep{erreason2025,neumann2019scispacy,bodenreider2004unified}.
For action planning, we report \emph{clinical concept recall} and an LLJ-based \emph{action recall} to assess their associated clinical concepts and coverage of reference actions, respectively. Reference actions include only those requested before their outcomes are revealed, preserving the prospective nature of the evaluation.

\textbf{Hypothesis tracking.}
Given the information available at each timestep and the previously active hypotheses, models predict which hypotheses to add or remove. We evaluate these updates against expert trajectories using two metrics. \emph{Added-hypothesis recall} measures the proportion of newly introduced reference hypotheses recovered by the model, with matches assessed by an LLJ. \emph{Added-hypothesis precision} evaluates the proportion of model-added hypotheses that match these reference additions. \emph{Ruled-out hypothesis recall} measures the proportion of hypotheses removed by experts that the model eliminates, using string matching. \emph{Ruled-out hypothesis precision} assesses the proportion of model-removed hypotheses that are also removed by experts, using the same string-matching criterion.

\textbf{Statement and relation classification.}
We evaluate evidence types and reasoning step types as single-label multiclass classification, reasoning attributes as multi-label classification, and evidence--hypothesis relations as binary classification (\emph{support} or \emph{refute}). We report macro-F$_1$ separately for each prediction target to give equal weight to classes despite label imbalance.

\textbf{LLM judge validation.}
To calibrate LLM-based evaluation, one physician scores 44 randomly sampled VMR cases that are also evaluated by two LLJs, \texttt{GPT-5.6 Luna} and \texttt{Claude Sonnet 5}. Both judges agree with the physician on 90.9\% of top-1 diagnosis judgments and 97.6\% of action-recall judgments, with lower agreement for reasoning comprehensiveness (88.0--90.4\%) and reasoning trace recall (75.4--76.9\%). Both LLJs assign scores that are equal to or lower than the physician's, indicating their conservative scoring. Given the single physician reviewer, we interpret this analysis as a calibration check rather than definitive evidence of inter-rater reliability (App.~\ref{appx:llj-validation}).

\section{Experiments and Results}
\label{sec:experiments}

\subsection{Experimental Setup}

\textbf{Evaluation data.}
We report benchmark performance on 131 cases from the VMR test split and 184 non-public RLR cases, which have lower public exposure. Supervised fine-tuning (SFT) uses only the VMR training split and is evaluated with a single seed. All longitudinal evaluations follow the temporal constraints defined in Sec.~\ref{sec:evaluation_metrics}; hypothesis tracking begins at the second timestep because it requires a previously established hypothesis set.

\textbf{Models and inference settings.}
Following prior clinical-reasoning evaluations~\citep{wang2026liveclin,wu2025medcasereasoningevaluatinglearningdiagnostic}, we evaluate 11 LLMs in three groups:
(1) three \emph{proprietary general-purpose models}: \texttt{GPT-5.6 Sol} (\texttt{GPT}), \texttt{Claude Opus 5} (\texttt{Claude}), and \texttt{Grok 4.3} (\texttt{Grok});
(2) five \emph{open-source general-purpose models}: \texttt{Kimi K2.6} (\texttt{Kimi}), \texttt{Deepseek V4 Pro} (\texttt{Deepseek}), \texttt{Llama 3.1 8B Instruct} (\texttt{Llama}), \texttt{Qwen 3.5 9B} (\texttt{Qwen9B}), and \texttt{Qwen 3.8 27B} (\texttt{Qwen27B}); and
(3) three \emph{open-source medical models}: \texttt{Lingshu 7B} (\texttt{Lingshu}), \texttt{HuatuoGPT 3 8B} (\texttt{Huatuo}), and \texttt{MedGemma 1.5 4B} (\texttt{MedGemma}).
We use recommended decoding settings when available and provider defaults otherwise. \texttt{Llama} follows prior work~\citep{wu2025medcasereasoningevaluatinglearningdiagnostic}, while \texttt{Qwen27B} uses low reasoning effort due to compute constraints. Detailed experiment configurations are provided in App.~\ref{appx:experiment-details}.

\textbf{Prompting conditions.}
We compare three prompting conditions to examine the effects of case presentation and access to prior expert reasoning.
(1) \emph{Full-case prompting} concatenates case presentations from all timesteps into a single static vignette, without expert reasoning traces.
(2) \emph{Cumulative-context prompting}, our primary setting, provides case presentations from $t_1$ through the evaluated timestep $t_i$, without expert reasoning traces or case presentations from later timesteps.
(3) \emph{Full-oracle prompting} augments the same case presentations used in cumulative-context prompting with expert reasoning traces from earlier timesteps ($t_1,\ldots,t_{i-1}$), while withholding expert reasoning traces at $t_i$ and all later timesteps.
For each task, all conditions use the same output schema and parsing rules defined in Sec.~\ref{sec:evaluation_metrics}.

\subsection{Results and Analysis}
\label{sec:results}

We use \benchmark to characterize model performance as clinical evidence accumulates and to assess the value of expert trajectories as training supervision. We first examine task-level performance, temporal patterns, and differences from documented expert reasoning across VMR and RLR. We then evaluate the effects of prompting conditions and supervised fine-tuning, including transfer to external diagnostic benchmarks.

\begin{table*}[t]
\centering
\scriptsize
\setlength{\tabcolsep}{2.8pt}
\renewcommand{\arraystretch}{1.00}

\caption{Results under cumulative-context prompting on the VMR test split across five tasks, pooled over all evaluated timesteps.
{\scriptsize For each metric, the best mean score is in \textbf{bold} and the second-best is \protect\second{shaded}.
\llj{} denotes evaluation by an LLM judge.
All scores are percentages, reported as means across three random seeds, with sample standard deviations shown as subscripts.}}
\label{tab:vmr_all_results}

\resizebox{\textwidth}{!}{%
\begin{tabular}{@{}lccccccccccc@{}}
\toprule
\textbf{Metric}
& \openai \textbf{GPT}
& \claude \textbf{Claude}
& \grok \textbf{Grok}
& \kimi \textbf{Kimi}
& \deepseek \textbf{DeepSeek}
& \meta \textbf{Llama}
& \qwen \textbf{Qwen9B}
& \qwen \textbf{Qwen27B}
& \lingshu \textbf{Lingshu}
& \textbf{Huatuo}
& \google \textbf{MedGemma} \\
\midrule
\multicolumn{12}{@{}l}{
    \textbf{\textsc{Task 1: Progressive Diagnostic Reasoning}}
} \\
\addlinespace[1pt]

Top-1 DDx Acc (ICD-10)
& \best{29.9}\sd{1.4}
& \second{28.1}\sd{3.9}
& 26.6\sd{1.2}
& 26.0\sd{0.9}
& 25.2\sd{3.0}
& 13.9\sd{1.6}
& 22.8\sd{1.7}
& 23.0\sd{1.4}
& 11.7\sd{1.1}
& 17.3\sd{1.0}
& 13.2\sd{1.0} \\

Top-1 DDx Acc\llj
& \second{50.7}\sd{1.9}
& \best{54.1}\sd{4.5}
& 45.5\sd{2.6}
& 45.8\sd{2.7}
& 46.3\sd{2.4}
& 29.2\sd{2.7}
& 41.2\sd{0.6}
& 41.0\sd{1.8}
& 31.3\sd{2.5}
& 34.2\sd{1.9}
& 29.1\sd{1.8} \\

Top-3 DDx Acc\llj
& \second{64.3}\sd{1.8}
& \best{69.8}\sd{5.4}
& 57.7\sd{2.1}
& 59.3\sd{3.0}
& 59.2\sd{2.0}
& 41.6\sd{2.2}
& 53.5\sd{0.4}
& 54.1\sd{1.8}
& 46.5\sd{1.9}
& 42.9\sd{1.5}
& 44.5\sd{3.0} \\

Top-5 DDx Acc\llj
& \second{70.7}\sd{1.1}
& \best{76.7}\sd{4.9}
& 63.5\sd{2.0}
& 66.4\sd{2.5}
& 64.8\sd{1.9}
& 48.3\sd{2.1}
& 60.5\sd{1.4}
& 60.2\sd{0.2}
& 56.0\sd{1.8}
& 47.0\sd{1.9}
& 52.6\sd{3.6} \\

Clinical concept recall
& 24.7\sd{0.1}
& \best{35.1}\sd{0.7}
& 21.3\sd{0.3}
& 26.3\sd{0.2}
& \second{31.2}\sd{0.7}
& 17.6\sd{0.4}
& 22.2\sd{0.6}
& 27.1\sd{0.4}
& 20.0\sd{0.6}
& 21.6\sd{0.4}
& 27.7\sd{1.2} \\

Reasoning trace recall \llj
& 58.2\sd{0.9}
& \best{76.9}\sd{0.1}
& 50.8\sd{0.5}
& 56.8\sd{0.5}
& \second{58.4}\sd{0.4}
& 29.9\sd{0.6}
& 49.0\sd{0.5}
& 52.6\sd{0.4}
& 32.9\sd{0.6}
& 50.2\sd{1.0}
& 42.7\sd{0.9} \\

Reasoning trace precision\llj
& \best{60.2}\sd{3.0}
& 58.5\sd{2.2}
& 58.0\sd{0.9}
& 57.9\sd{1.4}
& 54.5\sd{0.7}
& 42.2\sd{1.1}
& 53.1\sd{1.9}
& 58.6\sd{0.2}
& 36.0\sd{0.5}
& \second{59.7}\sd{0.8}
& 46.7\sd{2.8} \\

Reasoning comprehensiveness \llj
& 18.5\sd{0.2}
& \best{33.3}\sd{0.5}
& 14.3\sd{0.3}
& 18.5\sd{0.8}
& \second{20.1}\sd{0.3}
& 3.8\sd{0.6}
& 11.8\sd{0.4}
& 16.5\sd{1.0}
& 5.0\sd{0.3}
& 12.7\sd{1.6}
& 9.6\sd{0.7} \\

\addlinespace[3pt]
\midrule
\multicolumn{12}{@{}l}{
    \textbf{\textsc{Task 2: Action Planning}}
} \\
\addlinespace[1pt]

Clinical concept recall
& \second{20.4}\sd{0.5}
& \best{26.7}\sd{1.1}
& 7.6\sd{0.2}
& 10.6\sd{1.1}
& 10.9\sd{0.7}
& 8.7\sd{1.2}
& 6.7\sd{0.2}
& 10.5\sd{0.3}
& 4.8\sd{0.3}
& 11.6\sd{1.1}
& 3.3\sd{1.4} \\

Action recall\llj
& \second{53.3}\sd{0.5}
& \best{67.9}\sd{2.1}
& 29.0\sd{0.9}
& 37.3\sd{0.6}
& 40.7\sd{0.3}
& 16.2\sd{1.5}
& 28.7\sd{1.0}
& 35.6\sd{2.2}
& 13.6\sd{0.4}
& 34.9\sd{0.6}
& 8.8\sd{4.6} \\

Action precision\llj
& \second{26.2}\sd{0.6}
& \best{30.7}\sd{2.5}
& 24.8\sd{0.8}
& 25.4\sd{1.0}
& 21.4\sd{1.2}
& 12.8\sd{0.9}
& 21.1\sd{0.3}
& 20.4\sd{1.1}
& 11.2\sd{1.1}
& 21.0\sd{0.7}
& 13.0\sd{1.8} \\

\addlinespace[3pt]
\midrule
\multicolumn{12}{@{}l}{
    \textbf{\textsc{Task 3: Hypothesis Tracking}}
} \\
\addlinespace[1pt]

Added hypothesis recall\llj
& \second{26.2}\sd{2.5}
& \best{37.1}\sd{0.7}
& 17.7\sd{1.3}
& 19.2\sd{0.6}
& 14.3\sd{1.0}
& 13.6\sd{0.5}
& 9.5\sd{0.6}
& 12.7\sd{1.0}
& 9.7\sd{3.7}
& 18.9\sd{1.9}
& 11.0\sd{1.8} \\

Added hypothesis precision\llj
& 32.2\sd{3.4}
& 42.4\sd{1.8}
& \best{45.2}\sd{2.0}
& \second{45.0}\sd{1.7}
& 37.9\sd{1.4}
& 32.9\sd{1.6}
& 33.6\sd{0.8}
& 40.1\sd{1.4}
& 24.0\sd{2.6}
& 32.6\sd{2.3}
& 20.0\sd{3.0} \\

Ruled-out hypothesis recall
& 60.4\sd{1.3}
& 56.8\sd{4.2}
& \second{64.0}\sd{3.7}
& \best{68.1}\sd{3.7}
& 53.5\sd{4.8}
& 33.3\sd{2.8}
& 62.8\sd{6.2}
& 58.6\sd{2.7}
& 33.7\sd{0.5}
& 62.1\sd{6.1}
& 28.9\sd{3.9} \\

Ruled-out hypothesis precision
& \best{25.0}\sd{1.9}
& 17.7\sd{3.5}
& 14.1\sd{2.5}
& 16.0\sd{4.3}
& \second{22.5}\sd{3.2}
& 18.1\sd{3.5}
& 14.8\sd{5.0}
& 18.3\sd{1.9}
& 20.7\sd{2.1}
& 11.7\sd{2.5}
& 13.5\sd{3.5} \\

\addlinespace[3pt]
\midrule
\multicolumn{12}{@{}l}{
    \textbf{\textsc{Task 4: Clinical Evidence and Reasoning Typing}}
} \\
\addlinespace[1pt]

Evidence type macro-F$_1$
& \second{67.2}\sd{1.5}
& \best{67.6}\sd{1.8}
& 62.7\sd{2.8}
& 61.2\sd{1.2}
& 58.5\sd{1.3}
& 17.6\sd{1.8}
& 58.9\sd{1.0}
& 62.8\sd{5.4}
& 52.5\sd{2.8}
& 61.4\sd{3.1}
& 24.7\sd{1.5} \\

Step type macro-F$_1$
& \best{48.1}\sd{5.2}
& \second{42.6}\sd{4.4}
& \second{42.6}\sd{2.5}
& 41.5\sd{2.8}
& 37.4\sd{3.5}
& 13.6\sd{0.5}
& 38.0\sd{5.7}
& \second{33.9}\sd{1.1}
& 16.4\sd{0.7}
& 31.9\sd{8.0}
& 9.3\sd{0.2} \\

Reasoning attributes macro-F$_1$
& \best{40.6}\sd{2.0}
& 39.0\sd{1.7}
& \second{39.7}\sd{3.0}
& 36.9\sd{2.4}
& 30.0\sd{4.2}
& 7.4\sd{1.4}
& 30.4\sd{2.0}
& 33.1\sd{2.9}
& 6.4\sd{2.4}
& 29.6\sd{1.3}
& 0.3\sd{0.0} \\

\addlinespace[3pt]
\midrule
\multicolumn{12}{@{}l}{
    \textbf{\textsc{Task 5: Evidence--Hypothesis Relation Prediction}}
} \\
\addlinespace[1pt]

Relation macro-F$_1$
& \best{87.3}\sd{0.5}
& 77.7\sd{6.9}
& 57.7\sd{0.7}
& 57.4\sd{0.4}
& 47.2\sd{4.7}
& 64.5\sd{0.9}
& \second{85.5}\sd{0.8}
& 84.7\sd{0.5}
& 67.6\sd{0.7}
& 82.2\sd{0.7}
& 38.1\sd{3.3} \\

\bottomrule
\end{tabular}%
}
\end{table*}

\begin{figure}[!h]
    \centering
    \includegraphics[width=0.89\linewidth]{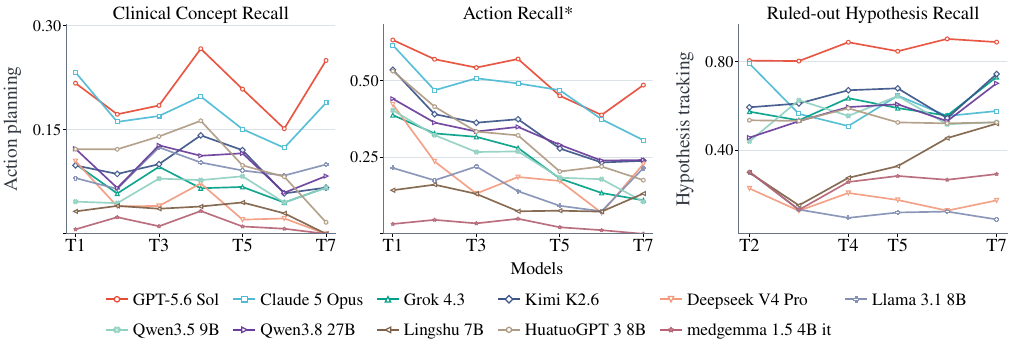}
    \caption{Per-timestep trajectories for clinical concept recall, action recall, and ruled-out hypothesis recall. T1--T7 mark timesteps that new information is revealed. Hypothesis tracking begins at T2 because it measures changes from the preceding timestep. *: LLM judge.}
    \label{fig:main_timestamp_level_results}
\end{figure}

\textbf{Task-specific strengths and incomplete expert-reasoning coverage.}
Table~\ref{tab:vmr_all_results} reports cumulative-context results pooled across evaluated timesteps on VMR. \texttt{Claude} achieves the highest mean top-5 diagnostic accuracy (76.7\%) and reasoning trace recall (76.9\%), but its reasoning comprehensiveness falls to 33.3\% under the stricter coverage criterion and \texttt{GPT} achieves slightly higher precision in reasoning trace recall. Model rankings also differ across tasks: \texttt{Qwen9B} exceeds \texttt{Claude} in evidence--hypothesis relation prediction (85.5\% vs.\ 77.7\% macro-$F_1$), whereas \texttt{Claude} recovers more expert-documented hypothesis additions (37.1\% vs.\ 9.5\%). These results motivate evaluating a profile of reasoning and decision-making tasks rather than relying on a diagnostic score alone.

\textbf{Performance varies across stages of evidence disclosure.}
As evidence accumulates, diagnostic accuracy generally improves across timesteps. Reasoning coverage often declines at earlier stages before recovering (Figures~\ref{fig:progressive_trajectories}). In contrast, action planning and ruled-out hypothesis performance varies across timesteps (Figure~\ref{fig:main_timestamp_level_results}). Additionally, at the final stage of each case, eight models exceed 90\% top-5 diagnostic accuracy on VMR, whereas reasoning comprehensiveness remains much lower, ranging from 8.9\% to 50.1\% (Table~\ref{tab:final_timestamp_vmr_all_results}). These results show that final-stage performance and timestep-level trajectories capture different aspects of model behavior. We interpret absolute-timestep comparisons descriptively because the set of contributing cases may differ across timesteps.

\begin{wrapfigure}{r}{0.45\textwidth}
    \centering
    \includegraphics[width=\linewidth]{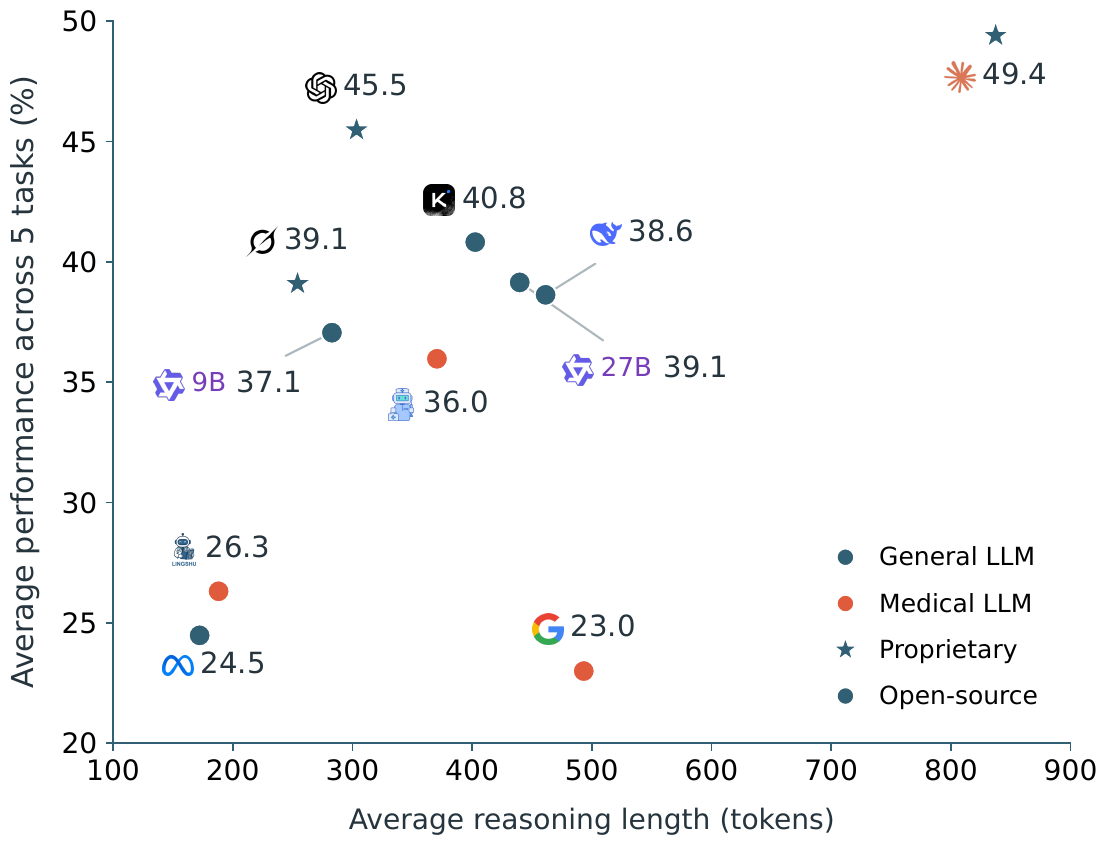}
    \caption{Overall VMR performance and model-generated clinical reasoning length across 11 LLMs. Clinical reasoning length is per timestep.}
    \label{fig:overall_llm_comparison}
\end{wrapfigure}

\textbf{Longer outputs do not consistently correspond to higher scores.}
Figure~\ref{fig:overall_llm_comparison} compares aggregate VMR performance with mean generated reasoning length per timestep. \texttt{Claude} achieves the highest aggregate score (49.4\%) with 837 tokens per timestep, while \texttt{GPT} scores 45.5\% with 303 tokens. In contrast, \texttt{MedGemma} generates 493 tokens but achieves the lowest aggregate score (23.0\%). Thus, longer outputs do not consistently correspond to better performance across the evaluated models. This cross-model comparison does not establish the effect of increasing the reasoning budget for an individual model.

\textbf{Diagnostic accuracy is lower on protected RLR cases for most models.}
In pooled cumulative-context evaluation, ICD-10 accuracy is lower on RLR than on VMR for eight of 11 models, while LLJ-based top-1 and top-5 accuracy each decrease for seven models (Tables~\ref{tab:vmr_all_results} and~\ref{tab:rlr_all_results}). For example, top-5 accuracy falls from 76.7\% to 70.0\% for \texttt{Claude} and from 56.0\% to 44.1\% for \texttt{Lingshu}. In contrast, reasoning trace recall and reasoning comprehensiveness differ by at most 2.0 and 2.1 percentage points, respectively, across sources. These results suggest that RLR presents additional diagnostic challenges for many evaluated models, while incomplete coverage of expert reasoning persists on both sources. The comparison does not isolate the effects of case characteristics, discussion format, or prior exposure.

\begin{table*}[!h]
\centering
\scriptsize
\setlength{\tabcolsep}{2.8pt}
\renewcommand{\arraystretch}{1.00}

\caption{
Final-timestep results of cumulative-context prompting on VMR on Task 1.
Each case contributes only its own final timestamp.
Best and second-best means are \textbf{bold} and \protect\second{shaded}.
\llj{} denotes an LLM judge. RC: reasoning comprehensiveness;
RTR: reasoning trace recall; RTP: reasoning trace precision; CCR: clinical concept recall. All models run three random seeds. Action planning and hypothesis tracking tasks are not applicable at the final timestep.
}
\label{tab:final_timestamp_vmr_all_results}

\resizebox{\textwidth}{!}{%
\begin{tabular}{@{}lccccccccccc@{}}
\toprule
\textbf{Metric}
& \openai \textbf{GPT}
& \claude \textbf{Claude}
& \grok \textbf{Grok}
& \kimi \textbf{Kimi}
& \deepseek \textbf{DeepSeek}
& \meta \textbf{Llama}
& \qwen \textbf{Qwen9B}
& \qwen \textbf{Qwen27B}
& \lingshu \textbf{Lingshu}
& \textbf{Huatuo}
& \google \textbf{MedGemma} \\
\midrule

\multicolumn{12}{@{}l}{
    \textbf{\textsc{Task 1: Progressive Diagnostic Reasoning}}
} \\
\addlinespace[1pt]

Top-1 DDx Acc (ICD-10)
& \best{63.5}\sd{3.3}
& 56.8\sd{4.8}
& \second{62.9}\sd{0.8}
& 59.1\sd{0.2}
& 62.8\sd{3.9}
& 47.8\sd{0.2}
& 62.4\sd{2.0}
& 59.7\sd{1.8}
& 29.6\sd{1.9}
& 52.6\sd{5.2}
& 45.7\sd{3.1} \\

Top-1 DDx Acc\llj
& \best{96.4}\sd{3.1}
& \second{94.0}\sd{3.0}
& 92.9\sd{3.8}
& 92.6\sd{4.3}
& 88.4\sd{3.1}
& 76.1\sd{3.1}
& 92.1\sd{3.4}
& 92.0\sd{3.8}
& 52.7\sd{3.8}
& 85.8\sd{4.5}
& 70.3\sd{2.8} \\

Top-3 DDx Acc\llj
& \best{98.5}\sd{1.3}
& \second{95.9}\sd{3.1}
& 95.4\sd{2.8}
& 95.4\sd{3.5}
& 94.8\sd{0.9}
& 85.0\sd{2.9}
& 94.4\sd{1.2}
& 95.8\sd{1.6}
& 62.1\sd{1.6}
& 90.3\sd{2.5}
& 81.1\sd{2.5} \\

Top-5 DDx Acc\llj
& \best{98.5}\sd{1.3}
& \second{97.0}\sd{4.0}
& 96.4\sd{1.8}
& 95.7\sd{3.1}
& 94.8\sd{0.9}
& 88.0\sd{3.1}
& 95.4\sd{0.8}
& 96.2\sd{1.1}
& 64.6\sd{2.2}
& 90.8\sd{2.3}
& 85.2\sd{1.9} \\

CCR
& 35.0\sd{1.1}
& \best{46.9}\sd{1.8}
& 31.0\sd{1.0}
& 37.4\sd{1.6}
& 34.1\sd{1.4}
& 27.7\sd{0.8}
& 32.8\sd{0.7}
& 40.4\sd{0.0}
& 32.1\sd{1.2}
& 28.8\sd{0.9}
& \second{41.5}\sd{1.1} \\

RTR \llj
& \second{70.7}\sd{0.5}
& \best{85.2}\sd{1.8}
& 64.8\sd{0.5}
& 68.9\sd{2.1}
& 66.2\sd{3.3}
& 41.0\sd{1.0}
& 64.3\sd{1.3}
& 67.8\sd{0.6}
& 44.4\sd{0.5}
& 63.6\sd{1.1}
& 57.0\sd{1.6} \\

RTP\llj
& \best{67.9}\sd{0.8}
& 60.2\sd{1.8}
& \second{65.7}\sd{0.5}
& 58.5\sd{0.6}
& 51.9\sd{3.3}
& 36.5\sd{1.1}
& 53.9\sd{0.2}
& 61.6\sd{0.9}
& 44.1\sd{1.7}
& 62.3\sd{1.5}
& 49.7\sd{2.9} \\

RC \llj
& 32.5\sd{2.5}
& \best{50.1}\sd{2.8}
& 27.7\sd{1.3}
& \second{34.0}\sd{2.2}
& 29.8\sd{1.4}
& 8.9\sd{1.9}
& 21.7\sd{2.5}
& 32.4\sd{3.6}
& 13.0\sd{0.8}
& 24.2\sd{3.1}
& 20.2\sd{2.1} \\

\bottomrule
\end{tabular}%
}
\end{table*}

\begin{figure}[!h]
    \centering
    \includegraphics[width=0.65\linewidth]{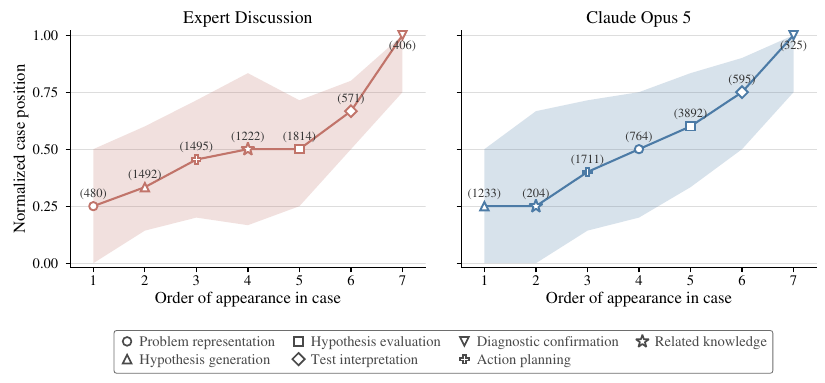}
    \vspace{-9pt}
    \caption{Temporal distributions of reasoning step types in expert discussions (left) and \texttt{Claude} outputs (right). Bands show the interquartile range.}
    \vspace{-12pt}
    \label{fig:step_type_comparison}
\end{figure}

\textbf{Generated reasoning differs in composition and sequence.}
To characterize differences beyond reference coverage, we compare the distribution and normalized positions of reasoning step types in expert discussions and \texttt{Claude} outputs (Figure~\ref{fig:step_type_comparison}). Hypothesis evaluation accounts for 44.6\% of model statements, compared with 24.3\% of expert statements, while prior-knowledge statements account for 2.3\% and 16.3\%, respectively. Problem representations also appear later in the model's normalized reasoning sequence.

\begin{figure}[t]
    \centering
    \includegraphics[width=0.8\linewidth]{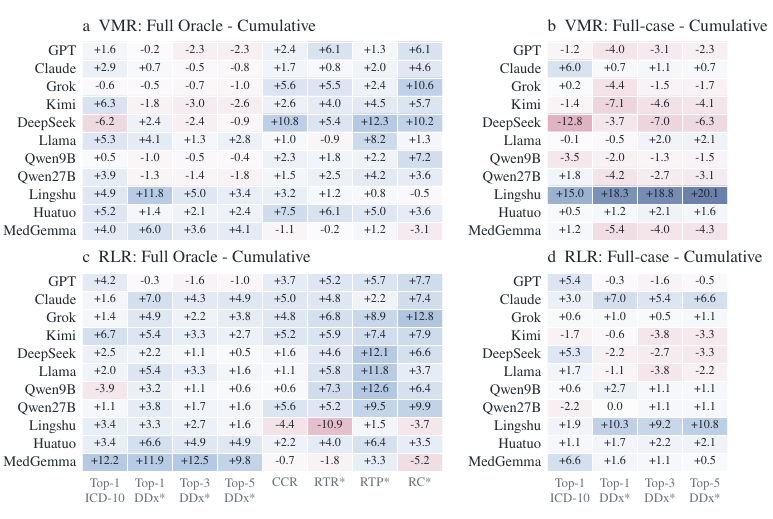}
    \vspace{-9pt}
    \caption{Endpoint performance differences, in percentage points, relative to cumulative-context prompting on VMR (top) and RLR (bottom). 
    {Left: full-oracle prompting in progressive diagnostic reasoning task. Right: full-case prompting for diagnosis. CCR: clinical concept recall; RTR: reasoning trace recall; RTP: reasoning trace precision; RC: reasoning comprehensiveness.}}
    \vspace{-12pt}
    \label{fig:final-timestamp}
\end{figure}

\textbf{Prompting effects depend on the model and prediction target.}
Relative to final-stage cumulative-context prompting, full-case prompting changes diagnostic accuracy in a model- and source-dependent manner (Figure~\ref{fig:final-timestamp}). On VMR, top-1 accuracy decreases for eight models, including a 7.1-point decrease for \texttt{Kimi}, whereas \texttt{Lingshu} gains 20.1 points in top-5 accuracy. On RLR, \texttt{Lingshu} gains 10.8 points in top-5 accuracy. Providing earlier expert reasoning through full-oracle prompting increases reasoning comprehensiveness for nine models on each source, but does not produce uniform gains in diagnosis. These findings distinguish performance with access to prior expert traces from performance based on case presentations alone. Experimental setup of final-stage evaluation is provided in App.~\ref{appx:experiment-details}.

\begin{wrapfigure}{r}{0.32\textwidth}
    \centering
    \includegraphics[width=\linewidth]{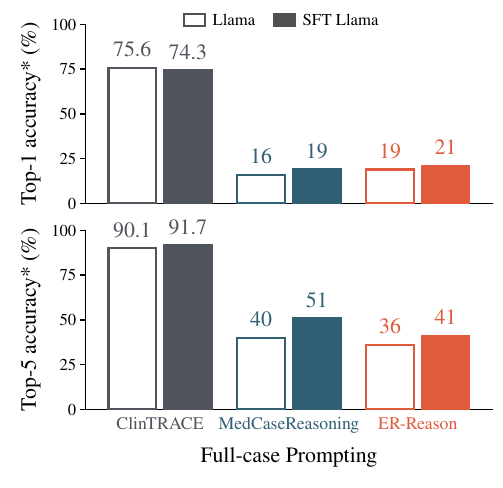}
    \caption{Top-1/5 diagnostic accuracy of \texttt{Llama} and SFT \texttt{Llama} on \benchmark, MedCaseReasoning, and ER-Reason on full-case prompting.}
    \label{fig:sft_pooled_comparison}
\end{wrapfigure}

\textbf{Expert trajectories provide useful, but task-dependent, supervision.}
Under cumulative-context evaluation, SFT increases reasoning trace recall from 30.4\% to 42.7\% for \texttt{Llama} and from 48.1\% to 52.2\% for \texttt{Qwen9B}. Added-hypothesis recall also increases, from 13.3\% to 28.6\% and from 10.1\% to 21.2\%, respectively (Table~\ref{tab:vmr_sft_pooled}). Improvements are not uniform: relation macro-$F_1$ decreases for both models, and \texttt{Qwen9B} also declines in action recall and ruled-out-hypothesis recall. The one-seed experiments therefore demonstrate gains in selected prediction targets rather than a general improvement across all capabilities.

\textbf{Preliminary transfer to external diagnostic benchmarks.}
To assess whether the supervision benefits diagnosis beyond \benchmark, we evaluate the fine-tuned \texttt{Llama} model under full-case prompting on 100 randomly sampled cases from each of MedCaseReasoning~\citep{wu2025medcasereasoningevaluatinglearningdiagnostic} and ER-Reason~\citep{erreason2025} (Figure~\ref{fig:sft_pooled_comparison}). These tasks assess diagnosis prediction from published clinical case reports and emergency-department records, respectively. Top-1/top-5 accuracy increases from 16\%/40\% to 19\%/51\% on MedCaseReasoning and from 19\%/36\% to 21\%/41\% on ER-Reason. These results provide preliminary evidence that supervision from \benchmark can benefit external diagnostic tasks, while broader evaluation is needed to establish the consistency of the gains.

\textbf{Illustrative case analysis.}
Table~\ref{tab:case_study} compares expert traces with \texttt{Claude} outputs for an unfolding case of enterococcal endocarditis. Although the model reaches the correct diagnosis, earlier outputs introduce details not established by the available case presentation, such as ``night-sweat-equivalent symptoms.'' Its hypothesis updates also differ from those documented by the experts. This example shows how stage-specific inspection can identify unsupported statements and reference-discordant updates that a final diagnosis score does not describe.

\section{Conclusion}

Final diagnosis accuracy alone does not capture how model reasoning evolves as evidence accumulates. We introduce \benchmark with time-aligned expert reasoning trajectories from live case discussions and five complementary tasks. Across 11 LLMs, strong diagnostic performance occurs alongside incomplete recovery of expert reasoning, hypothesis updates, and proposed actions. Longer outputs do not consistently yield better performance, and full-case prompting produces model-dependent changes in diagnostic accuracy. Fine-tuning on \benchmark improves reasoning coverage and added hypothesis recall, though gains are not uniform across tasks. Fine-tuned \texttt{Llama} also improves diagnosis on two external benchmarks, providing preliminary evidence of transfer. We will release the public VMR corpus while retaining RLR for protected evaluation to support research toward more reliable clinical AI systems.

\section*{Ethics statement}

This study is approved by our Institutional Review Board and conducted with permission from the CPSolvers. Source cases are de-identified, and data use and release follow the CPSolvers license. The public release contains the VMR component, while the subscription-only RLR cases remain non-public and are used only for protected evaluation. \benchmark is intended for research on clinical reasoning and model evaluation, not for direct clinical decision-making.

\section*{Acknowledgments}
We sincerely thank Reza Manesh and Rabih Geha, founding members of the CPSolvers, for their contributions to this work. We are also deeply grateful to the members of the CPSolvers Academy (listed alphabetically by surname): Abeer Almusleh, Bahae Eddine Elkheyyat, Mark Heslin, Pranay Joshi, Anmolpreet Kaur, Simmy Lahori, Xiaoyun Li, Thabiso Glen Mpotsang, Hee Mun, Vin\'{i}cius de Sousa Barzon Serra, Ramaswamy Sundararajan, and Bettina Gabrielle Tenorio. Their expertise and careful annotations are instrumental in strengthening the quality and rigor of this study, and we greatly appreciate the time and effort they devote to this project. 
This work used Delta GPU at NCSA through allocation CIS260962 and CIS240504 from the Advanced Cyberinfrastructure Coordination Ecosystem: Services \& Support (ACCESS) program, which is supported by U.S. National Science Foundation grants \#2138259, \#2138286, \#2138307, \#2137603, and \#2138296.

\clearpage  

{
\small
\bibliographystyle{plainnat}
\bibliography{main}

@article{dinc2025comparative,
  title={Comparative analysis of large language models in clinical diagnosis: performance evaluation across common and complex medical cases},
  author={Dinc, Mehmed T and Bardak, Ali E and Bahar, Furkan and Noronha, Craig},
  journal={JAMIA open},
  volume={8},
  number={3},
  pages={ooaf055},
  year={2025},
  publisher={Oxford University Press}
}

@inproceedings{wang2024direct,
  title     = {{DiReCT}: Diagnostic Reasoning for Clinical Notes via Large Language Models},
  author    = {Wang, Bowen and Chang, Jiuyang and Qian, Yiming and Chen, Guoxin and Chen, Junhao and Jiang, Zhouqiang and Zhang, Jiahao and Nakashima, Yuta and Nagahara, Hajime},
  booktitle = {Advances in Neural Information Processing Systems},
  volume    = {37},
  year      = {2024},
  url       = {https://proceedings.neurips.cc/paper_files/paper/2024/hash/892850bf793e03b5c410dfd9425b94c8-Abstract-Datasets_and_Benchmarks_Track.html}
}

@inproceedings{li2024mediq,
  title     = {{MediQ}: Question-Asking {LLM}s and a Benchmark for Reliable Interactive Clinical Reasoning},
  author    = {Li, Shuyue Stella and Balachandran, Vidhisha and Feng, Shangbin and Ilgen, Jonathan S. and Pierson, Emma and Koh, Pang Wei and Tsvetkov, Yulia},
  booktitle = {Advances in Neural Information Processing Systems},
  volume    = {37},
  year      = {2024},
  doi       = {10.52202/079017-0908},
  url       = {https://proceedings.neurips.cc/paper_files/paper/2024/hash/32b80425554e081204e5988ab1c97e9a-Abstract-Conference.html}
}

@inproceedings{liu2025medchain,
  title     = {{MedChain}: Bridging the Gap Between {LLM} Agents and Clinical Practice with Interactive Sequence},
  author    = {Liu, Jie and Wang, Wenxuan and Ma, Zizhan and Huang, Guolin and Su, Yihang and Chang, Kao-Jung and Li, Haoliang and Shen, Linlin and Lyu, Michael R. and Chen, Wenting},
  booktitle = {Advances in Neural Information Processing Systems},
  volume    = {38},
  year      = {2025},
  doi       = {10.52202/085713-2498},
  url       = {https://proceedings.neurips.cc/paper_files/paper/2025/hash/6bc02900c74234aa5a0c1a7148ed933f-Abstract-Datasets_and_Benchmarks_Track.html}
}

@article{nori2025sequential,
  title   = {Sequential Diagnosis with Language Models},
  author  = {Nori, Harsha and Daswani, Mayank and Kelly, Christopher and Lundberg, Scott and Ribeiro, Marco Tulio and Wilson, Marc and Liu, Xiaoxuan and Sounderajah, Viknesh and Carlson, Jonathan and Lungren, Matthew P. and Gross, Bay and Hames, Peter and Suleyman, Mustafa and King, Dominic and Horvitz, Eric},
  journal = {arXiv preprint arXiv:2506.22405},
  year    = {2025},
  doi     = {10.48550/arXiv.2506.22405},
  url     = {https://arxiv.org/abs/2506.22405}
}

@article{peng2026vibevoice,
  title={VIBEVOICE-ASR Technical Report},
  author={Peng, Zhiliang and Yu, Jianwei and Chang, Yaoyao and Wang, Zilong and Dong, Li and Hao, Yingbo and Tu, Yujie and Yang, Chenyu and Wang, Wenhui and Xu, Songchen and others},
  journal={arXiv preprint arXiv:2601.18184},
  year={2026}
}

@article{goh2024,
  author  = {Goh, Ethan and Gallo, Robert and Hom, Jason and Strong, Eric and Weng, Yingjie and Kerman, Hannah and Cool, Jos{\'e}phine A. and Kanjee, Zahir and Parsons, Andrew S. and Ahuja, Neera and Horvitz, Eric and Yang, Daniel and Milstein, Arnold and Olson, Andrew P. J. and Rodman, Adam and Chen, Jonathan H.},
  title   = {Large Language Model Influence on Diagnostic Reasoning: A Randomized Clinical Trial},
  journal = {JAMA Network Open},
  year    = {2024},
  volume  = {7},
  number  = {10},
  pages   = {e2440969},
  month   = oct,
  doi     = {10.1001/jamanetworkopen.2024.40969},
  url     = {https://doi.org/10.1001/jamanetworkopen.2024.40969}
}

@article{goh2025gpt4,
  author  = {Goh, Ethan and Gallo, Robert J. and Strong, Eric and Weng, Yingjie and Kerman, Hannah and Freed, Jason A. and Cool, Jos{\'e}phine A. and Kanjee, Zahir and Lane, Kathleen P. and Parsons, Andrew S. and Ahuja, Neera and Horvitz, Eric and Yang, Daniel and Milstein, Arnold and Olson, Andrew P. J. and Hom, Jason and Chen, Jonathan H. and Rodman, Adam},
  title   = {{GPT}-4 Assistance for Improvement of Physician Performance on Patient Care Tasks: A Randomized Controlled Trial},
  journal = {Nature Medicine},
  year    = {2025},
  volume  = {31},
  number  = {4},
  pages   = {1233--1238},
  month   = feb,
  doi     = {10.1038/s41591-024-03456-y},
  url     = {https://doi.org/10.1038/s41591-024-03456-y}
}

@article{qazi2026diagnostic,
  author  = {Qazi, Ihsan Ayyub and Ali, Ayesha and Khawaja, Asad Ullah and Akhtar, Muhammad Junaid and Sheikh, Ali Zafar and Alizai, Muhammad Hamad},
  title   = {Large Language Model Diagnostic Assistance for Physicians in a Lower-Middle-Income Country: A Randomized Controlled Trial},
  journal = {Nature Health},
  year    = {2026},
  volume  = {1},
  number  = {2},
  pages   = {198--205},
  month   = feb,
  doi     = {10.1038/s44360-025-00007-8},
  url     = {https://doi.org/10.1038/s44360-025-00007-8}
}

@article{everett2026tool,
  author  = {Everett, Selin S. and Bunning, Bryan J. and Jain, Priyank and Lopez, Ivan and Agarwal, Anup and Desai, Manisha and Gallo, Robert and Goh, Ethan and Kadiyala, Vinay B. and Kanjee, Zahir and Koshy, Jacob M. and Olson, Andrew and Rodman, Adam and Schulman, Kevin and Strong, Eric and Chen, Jonathan H. and Horvitz, Eric},
  title   = {From Tool to Teammate in a Randomized Controlled Trial of Clinician--{AI} Collaborative Workflows for Diagnosis},
  journal = {npj Digital Medicine},
  year    = {2026},
  volume  = {9},
  number  = {1},
  pages   = {409},
  month   = mar,
  doi     = {10.1038/s41746-026-02545-1},
  url     = {https://doi.org/10.1038/s41746-026-02545-1}
}

@article{rounding2026impact,
  author  = {Rounding, Nicholas and Arif, Luthfi Saiful and Berg, Janine and Cals, Jochen and De Boer, Diederik and De Bont, Eefje and Dijksman, Sander and Findyartini, Ardi and Fouarge, Didier and Fregin, Marie-Christine and Gmyrek, Pawel and Greviana, Nadia and Leijenaar, Ralph and Manji, Soraiya and Mbithi, Annastacia and Obungu, Norah and Pujitresnani, Arierta and Riang’a, Roselyter and Soemantri, Diantha and Sokwalla, Sairabanu Mohamed Rashid and Steens, Sanne and Velasco, Lucia and Wildan, Ardy and Yusuf, Prasandhya Astagiri and Levels, Mark},
  title   = {Impact of {LLM} Assistance on Physician Decision-Making: A Multi-Country Randomized Controlled Trial},
  journal = {npj Digital Medicine},
  year    = {2026},
  month   = sep,
  doi     = {10.1038/s41746-026-03111-5},
  url     = {https://doi.org/10.1038/s41746-026-03111-5}
}

@inproceedings{Plaquet23,
  author={Alexis Plaquet and Hervé Bredin},
  title={{Powerset multi-class cross entropy loss for neural speaker diarization}},
  year=2023,
  booktitle={Proc. INTERSPEECH 2023},
}

@misc{wu2025medcasereasoningevaluatinglearningdiagnostic,
      title={MedCaseReasoning: Evaluating and learning diagnostic reasoning from clinical case reports}, 
      author={Kevin Wu and Eric Wu and Rahul Thapa and Kevin Wei and Angela Zhang and Arvind Suresh and Jacqueline J. Tao and Min Woo Sun and Alejandro Lozano and James Zou},
      year={2025},
      eprint={2505.11733},
      archivePrefix={arXiv},
      primaryClass={cs.CL},
      url={https://arxiv.org/abs/2505.11733}, 
}

@inproceedings{zuo2025medxpertqa,
  author       = {Yuxin Zuo and
                  Shang Qu and
                  Yifei Li and
                  Zhang{-}Ren Chen and
                  Xuekai Zhu and
                  Ermo Hua and
                  Kaiyan Zhang and
                  Ning Ding and
                  Bowen Zhou},
  editor       = {Aarti Singh and
                  Maryam Fazel and
                  Daniel Hsu and
                  Simon Lacoste{-}Julien and
                  Felix Berkenkamp and
                  Tegan Maharaj and
                  Kiri Wagstaff and
                  Jerry Zhu},
  title        = {MedXpertQA: Benchmarking Expert-Level Medical Reasoning and Understanding},
  booktitle    = {Forty-second International Conference on Machine Learning, {ICML}
                  2025, Vancouver, BC, Canada, July 13-19, 2025},
  series       = {Proceedings of Machine Learning Research},
  volume       = {267},
  publisher    = {{PMLR} / OpenReview.net},
  year         = {2025},
  url          = {https://proceedings.mlr.press/v267/zuo25a.html},
  bibsource    = {dblp computer science bibliography, https://dblp.org}
}

@article{hager2024evaluation,
  author  = {Hager, Paul and Jungmann, Friederike and Holland, Robbie and Bhagat, Kunal and Hubrecht, Inga and Knauer, Manuel and Vielhauer, Jakob and Makowski, Marcus and Braren, Rickmer and Kaissis, Georgios and Rueckert, Daniel},
  title   = {Evaluation and Mitigation of the Limitations of Large Language Models in Clinical Decision-Making},
  journal = {Nature Medicine},
  year    = {2024},
  volume  = {30},
  number  = {9},
  pages   = {2613--2622},
  month   = jul,
  doi     = {10.1038/s41591-024-03097-1},
  url     = {https://doi.org/10.1038/s41591-024-03097-1}
}

@article{qiu2025quantifying,
  author  = {Qiu, Pengcheng and Wu, Chaoyi and Liu, Shuyu and Fan, Yanjie and Zhao, Weike and Chen, Zhuoxia and Gu, Hongfei and Peng, Chuanjin and Zhang, Ya and Wang, Yanfeng and Xie, Weidi},
  title   = {Quantifying the Reasoning Abilities of {LLMs} on Clinical Cases},
  journal = {Nature Communications},
  year    = {2025},
  volume  = {16},
  number  = {1},
  pages   = {9799},
  month   = nov,
  doi     = {10.1038/s41467-025-64769-1},
  url     = {https://doi.org/10.1038/s41467-025-64769-1}
}

@article{chen2026grounding,
  author  = {Chen, Xi and Zhou, Hanyu and Yi, Huahui and You, Mingke and Liu, WeiZhi and Wang, Li and Qin, Ziyuan and Li, Hairui and Zhang, Xue and Guo, Yingman and Li, Songlin and Hu, Yunan and Xiong, Qianjiang and Li, Rongxiao and Fan, Lei and Lao, Qicheng and Fu, Weili and Li, Jian and Li, Kang},
  title   = {Grounding Large Language Models in Clinical Diagnostics},
  journal = {Nature Communications},
  year    = {2026},
  volume  = {17},
  number  = {1},
  pages   = {4401},
  month   = mar,
  doi     = {10.1038/s41467-026-70274-w},
  url     = {https://doi.org/10.1038/s41467-026-70274-w}
}

@article{mcduff2025nejm,
  title={Towards Accurate Differential Diagnosis with Large Language Models},
  author={McDuff, Daniel and Schaekermann, Mike and Tu, Tao and Palepu, Anil and Wang, Amy and Garrison, Jake and Singhal, Karan and Sharma, Yash and Azizi, Shekoofeh and Kulkarni, Kavita and others},
  journal={Nature},
  volume={642},
  number={8067},
  pages={451--457},
  year={2025},
  doi={10.1038/s41586-025-08869-4}
}

@article{zhou2025medthink,
  author       = {Shuang Zhou and
                  Wenya Xie and
                  Jiaxi Li and
                  Zaifu Zhan and
                  Meijia Song and
                  Han Yang and
                  Cheyenna Espinoza and
                  Lindsay Welton and
                  Xinnie Mai and
                  Yanwei Jin and
                  Zidu Xu and
                  Yuen{-}Hei Chung and
                  Yiyun Xing and
                  Meng{-}Han Tsai and
                  Emma Schaffer and
                  Yucheng Shi and
                  Ninghao Liu and
                  Zirui Liu and
                  Rui Zhang},
  title        = {Automating expert-level medical reasoning evaluation of large language
                  models},
  journal      = {npj Digit. Medicine},
  volume       = {9},
  number       = {1},
  year         = {2025},
  url          = {https://doi.org/10.1038/s41746-025-02208-7},
  doi          = {10.1038/S41746-025-02208-7},
  bibsource    = {dblp computer science bibliography, https://dblp.org}
}

@article{zhu2025diagnosisarena,
  title={DiagnosisArena: Benchmarking Diagnostic Reasoning for Large Language Models},
  author={Zhu, Yakun and Huang, Zhongzhen and Mu, Linjie and Huang, Yutong and Nie, Wei and Liu, Jiaji and Zhang, Shaoting and Liu, Pengfei and Zhang, Xiaofan},
  journal={arXiv preprint arXiv:2505.14107},
  year={2025}
}

@article{vivabench2025,
  title={Simulating Viva Voce Examinations to Evaluate Clinical Reasoning in Large Language Models},
  author={Chiu, Christopher and Pitis, Silviu and van der Schaar, Mihaela},
  journal={arXiv preprint arXiv:2510.10278},
  year={2025}
}

@article{agentclinic2026,
  title={AgentClinic: a multimodal benchmark for tool-using clinical AI agents},
  author={Schmidgall, Samuel and Ziaei, Rojin and Harris, Carl and Kim, Ji Woong and Reis, Eduardo Pontes and Jopling, Jeffrey and Moor, Michael and others},
  journal={npj Digital Medicine},
  volume={9},
  year={2026},
  doi={10.1038/s41746-026-02674-7}
}

@article{medagentbench2025,
  title={MedAgentBench: A Realistic Virtual EHR Environment to Benchmark Medical LLM Agents},
  author={Jiang, Yixing and Black, Kameron C. and Geng, Gloria and Park, Danny and Zou, James and Ng, Andrew Y. and Chen, Jonathan H.},
  journal={arXiv preprint arXiv:2501.14654},
  year={2025}
}

@article{erreason2025,
  title={ER-REASON: A Benchmark Dataset for LLM-Based Clinical Reasoning in the Emergency Room},
  author={Molina, Mel and Mehandru, Nikita and Golchini, Niloufar and Alaa, Ahmed},
  journal={PhysioNet},
  year={2025},
  doi={10.13026/55s7-3c27}
}

@inproceedings{wornow2023ehrshot,
  author       = {Michael Wornow and
                  Rahul Thapa and
                  Ethan Steinberg and
                  Jason A. Fries and
                  Nigam Shah},
  editor       = {Alice Oh and
                  Tristan Naumann and
                  Amir Globerson and
                  Kate Saenko and
                  Moritz Hardt and
                  Sergey Levine},
  title        = {{EHRSHOT:} An {EHR} Benchmark for Few-Shot Evaluation of Foundation
                  Models},
  booktitle    = {Advances in Neural Information Processing Systems 36: Annual Conference
                  on Neural Information Processing Systems 2023, NeurIPS 2023, New Orleans,
                  LA, USA, December 10 - 16, 2023},
  year         = {2023},
  url          = {http://papers.nips.cc/paper\_files/paper/2023/hash/d42db1f74df54cb992b3956eb7f15a6f-Abstract-Datasets\_and\_Benchmarks.html},
  bibsource    = {dblp computer science bibliography, https://dblp.org}
}

@inproceedings{fleming2023medalign,
  author    = {Fleming, Scott L. and Lozano, Alejandro and Haberkorn, William J. and Jindal, Jenelle A. and Reis, Eduardo P. and Thapa, Rahul and Blankemeier, Louis and Genkins, Julian Z. and Steinberg, Ethan and Nayak, Ashwin and Patel, Birju S. and Chiang, Chia-Chun and Callahan, Alison and Huo, Zepeng and Gatidis, Sergios and Adams, Scott J. and Fayanju, Oluseyi and Shah, Shreya J. and Savage, Thomas and Goh, Ethan and Chaudhari, Akshay S. and Aghaeepour, Nima and Sharp, Christopher D. and Pfeffer, Michael A. and Liang, Percy and Chen, Jonathan H. and Morse, Keith E. and Brunskill, Emma P. and Fries, Jason A. and Shah, Nigam H.},
  title     = {{MedAlign}: A Clinician-Generated Dataset for Instruction Following with Electronic Medical Records},
  booktitle = {Proceedings of the AAAI Conference on Artificial Intelligence},
  volume    = {38},
  number    = {20},
  pages     = {22021--22030},
  year      = {2024},
  note      = {Preprint arXiv:2308.14089, 2023}
}

@article{mccoy2025assessment,
  author  = {McCoy, Liam G. and Swamy, Rajiv and Sagar, Nidhish and Wang, Minjia and Bacchi, Stephen and Fong, Jie Ming Nigel and Tan, Nigel C. K. and Tan, Kevin and Buckley, Thomas A. and Brodeur, Peter G. and Celi, Leo A. and Manrai, Arjun K. and Humbert, A. and Rodman, Adam},
  title   = {Assessment of Large Language Models in Clinical Reasoning: A Novel Benchmarking Study},
  journal = {NEJM AI},
  volume  = {2},
  number  = {10},
  year    = {2025},
  doi     = {10.1056/AIdbp2500120}
}

@article{usmle2026,
  author  = {Siam, Md Kamrul and Varela, Angel and Faruk, Md Jobair Hossain and Cheng, Jerry Q. and Gu, Huanying and Al Maruf, Abdullah and Aung, Zeyar},
  title   = {Benchmarking Large Language Models on the United States Medical Licensing Examination for Clinical Reasoning and Medical Licensing Scenarios},
  journal = {Scientific Reports},
  volume  = {16},
  pages   = {1387},
  year    = {2026}
}

@article{convai2025,
  title={Towards conversational diagnostic artificial intelligence},
  author={Tu, Tao and Schaekermann, Mike and Palepu, Anil and Saab, Khaled and Freyberg, Jan and Tanno, Ryutaro and Wang, Amy and Li, Brenna and Amin, Mohamed and Cheng, Yong and others},
  journal={Nature},
  volume={642},
  number={8067},
  pages={442--450},
  year={2025},
  publisher={Nature Publishing Group UK London}
}

@article{amiedm2025,
  author  = {Palepu, Anil and Li{\'e}vin, Valentin and Weng, Wei-Hung and Saab, Khaled and Stutz, David and Cheng, Yong and Kulkarni, Kavita and Mahdavi, S. Sara and Barral, Joëlle and Webster, Dale R. and Chou, Katherine and Hassidim, Avinatan and Matias, Yossi and Manyika, James and Tanno, Ryutaro and Natarajan, Vivek and Rodman, Adam and Tu, Tao and Karthikesalingam, Alan and Schaekermann, Mike},
  title   = {Towards Conversational {AI} for Disease Management},
  journal = {arXiv preprint arXiv:2503.06074},
  year    = {2025}
}

@article{clinicalagent2026,
  author       = {Yunsong Liu and
                  Zunamys I. Carrero and
                  Xiaofeng Jiang and
                  Dyke Ferber and
                  Georg W{\"{o}}lflein and
                  Li Zhang and
                  Sanddhya Jayabalan and
                  Tim Lenz and
                  Zhouguang Hui and
                  Jakob Nikolas Kather},
  title        = {Benchmarking large language model-based agent systems for clinical
                  decision tasks},
  journal      = {npj Digit. Medicine},
  volume       = {9},
  number       = {1},
  year         = {2026},
  url          = {https://doi.org/10.1038/s41746-026-02443-6},
  doi          = {10.1038/S41746-026-02443-6},
  bibsource    = {dblp computer science bibliography, https://dblp.org}
}

@article{pellegrini2025ehrs,
      title={EHR2Path: Comprehensive Pathway-Level Modeling of Longitudinal Patient Trajectories from Multimodal Electronic Health Records}, 
      author={Chantal Pellegrini and Ege Özsoy and David Bani-Harouni and Matthias Keicher and Nassir Navab},
      year={2026},
      eprint={2506.04831},
      archivePrefix={arXiv},
      primaryClass={cs.LG},
      url={https://arxiv.org/abs/2506.04831}, 
}

@inproceedings{wang2026liveclin,
  title={Liveclin: A live clinical benchmark without leakage},
  author={Wang, Xidong and Guo, Shuqi and Shen, Yue and Chen, Junying and Wang, Jian and Gu, Jinjie and Zhang, Ping and Liu, Lei and Wang, Benyou},
  booktitle={International Conference on Learning Representations},
  volume={2026},
  pages={97981--98011},
  year={2026}
}

@article{you2026improving,
  title={Improving clinical diagnosis with counterfactual multi-agent reasoning},
  author={You, Zhiwen and Chen, Xi and Vashishtha, Aniket and Du, Simo and Erion-Barner, Gabriel and Mei, Hongyuan and Peng, Hao and Guo, Yue},
  journal={arXiv preprint arXiv:2603.27820},
  year={2026}
}

@article{gaber2025evaluating,
  title={Evaluating large language model workflows in clinical decision support for triage and referral and diagnosis},
  author={Gaber, Farieda and Shaik, Maqsood and Allega, Fabio and Bilecz, Agnes Julia and Busch, Felix and Goon, Kelsey and Franke, Vedran and Akalin, Altuna},
  journal={npj Digital Medicine},
  volume={8},
  number={1},
  pages={263},
  year={2025},
  publisher={Nature Publishing Group UK London}
}

@article{you2026plainqafact,
  title={PLAINQAFACT: Retrieval-augmented factual consistency evaluation metric for biomedical plain language summarization},
  author={You, Zhiwen and Guo, Yue},
  journal={Journal of Biomedical Informatics},
  pages={105019},
  year={2026},
  publisher={Elsevier}
}

@article{cui2025timer,
  title={Timer: Temporal instruction modeling and evaluation for longitudinal clinical records},
  author={Cui, Hejie and Unell, Alyssa and Chen, Bowen and Fries, Jason Alan and Alsentzer, Emily and Koyejo, Sanmi and Shah, Nigam H},
  journal={npj Digital Medicine},
  volume={8},
  number={1},
  pages={577},
  year={2025},
  publisher={Nature Publishing Group UK London}
}

@inproceedings{you-etal-2024-uiuc,
    title = "{UIUC}{\_}{B}io{NLP} at {B}io{L}ay{S}umm: An Extract-then-Summarize Approach Augmented with {W}ikipedia Knowledge for Biomedical Lay Summarization",
    author = "You, Zhiwen  and
      Radhakrishna, Shruthan  and
      Ming, Shufan  and
      Kilicoglu, Halil",
    editor = "Demner-Fushman, Dina  and
      Ananiadou, Sophia  and
      Miwa, Makoto  and
      Roberts, Kirk  and
      Tsujii, Junichi",
    booktitle = "Proceedings of the 23rd Workshop on Biomedical Natural Language Processing",
    month = aug,
    year = "2024",
    address = "Bangkok, Thailand",
    publisher = "Association for Computational Linguistics",
    url = "https://aclanthology.org/2024.bionlp-1.11/",
    doi = "10.18653/v1/2024.bionlp-1.11",
    pages = "132--143"
}

@inproceedings{neumann2019scispacy,
  title={ScispaCy: fast and robust models for biomedical natural language processing},
  author={Neumann, Mark and King, Daniel and Beltagy, Iz and Ammar, Waleed},
  booktitle={Proceedings of the 18th BioNLP workshop and shared task},
  pages={319--327},
  year={2019}
}

@article{bodenreider2004unified,
  title={The unified medical language system (UMLS): integrating biomedical terminology},
  author={Bodenreider, Olivier},
  journal={Nucleic acids research},
  volume={32},
  number={suppl\_1},
  pages={D267--D270},
  year={2004},
  publisher={Oxford University Press}
}

@inproceedings{
    you2026alignment,
    title={Alignment Is Not Enough for Safe Medical {LLM} Evaluation},
    author={Zhiwen You and Yikun Han and Jana Diesner and Yue Guo},
    booktitle={The Fortieth Annual Conference on Neural Information Processing Systems Position Paper Track},
    year={2026},
    url={https://openreview.net/forum?id=Tju86JH3mo}
}

@book{sox2024medical,
  title={Medical decision making},
  author={Sox, Harold C and Higgins, Michael C and Owens, Douglas K and Schmidler, Gillian Sanders},
  year={2024},
  publisher={John Wiley \& Sons}
}

@article{norman2010diagnostic,
  title={Diagnostic error and clinical reasoning},
  author={Norman, Geoffrey R and Eva, Kevin W},
  journal={Medical education},
  volume={44},
  number={1},
  pages={94--100},
  year={2010},
  publisher={Wiley Online Library}
}

@article{jin2021disease,
  title={What disease does this patient have? a large-scale open domain question answering dataset from medical exams},
  author={Jin, Di and Pan, Eileen and Oufattole, Nassim and Weng, Wei-Hung and Fang, Hanyi and Szolovits, Peter},
  journal={Applied Sciences},
  volume={11},
  number={14},
  pages={6421},
  year={2021},
  publisher={MDPI}
}
}

\appendix
\clearpage

\newcommand{\appxsec}[3]{
  \par\addvspace{1.1em}%
  \noindent\hyperref[#2]{\makebox[1.6em][l]{\textbf{#1}}\textbf{#3}}%
  \hfill\textbf{\pageref{#2}}\par
  \addvspace{0.45em}}
\newcommand{\appxsub}[3]{
  \noindent\hspace*{1.6em}\hyperref[#2]{\makebox[2.3em][l]{#1}#3}%
  \,\dotfill\,\pageref{#2}\par
  \vspace{0.3em}}

\section*{Contents of Appendix}
\vspace{-0.6em}
\noindent\rule{\linewidth}{0.6pt}
\vspace{-0.4em}

\begingroup
\setlength{\parskip}{0pt}

\appxsec{A}{appx:dataset}{Details of \benchmark}
\appxsub{A.1}{appx:data-construction}{Dataset Construction}
\appxsub{A.2}{appx:data-labels}{Dataset Schema}
\appxsub{A.3}{appx:data-distribution}{Dataset Statistics and Label Distribution}
\appxsub{A.4}{appx:case-taxonomy}{Case Taxonomy}
\appxsub{A.5}{appx:vmr-rlr-comparison}{Provenance of VMR and RLR Reasoning Trajectories}
\appxsub{A.6}{appx:human-eval-data-quality}{Dataset Quality Verification}
\appxsub{A.7}{appx:vmr-platform}{Data Quality Evaluation Platform}

\appxsec{B}{appx:experiment-results}{Experimental Results}
\appxsub{B.1}{appx:experiment-details}{Experimental Setup}
\appxsub{B.2}{appx:final-timestep-results}{Final-Timestep Results}
\appxsub{B.3}{appx:rlr-cumulative-results}{RLR Cumulative-Context Prompting Results}
\appxsub{B.4}{appx:timestamp-trajectories}{Timestep-wise Performance}
\appxsub{B.5}{appx:before_disclosure}{Performance Before Final Diagnosis Disclosure}

\appxsub{B.6}{appx:sft-results-tables}{Supervised Fine-tuning Results}
\appxsub{B.7}{appx:llj-validation}{LLM-as-a-Judge Validation}

\appxsec{C}{appx:case-study}{Case Study}

\appxsec{D}{appx:prompts}{Prompt Templates}
\appxsub{D.1}{appx:downstream-tasks-prompt}{Downstream Tasks Prompts}
\appxsub{D.2}{appx:llj-prompt}{LLM-as-a-Judge Prompts}

\vspace{0.6em}
\noindent\rule{\linewidth}{0.6pt}
\endgroup


\clearpage

\section{Details of \benchmark}  \label{appx:dataset}

\subsection{Dataset Construction} \label{appx:data-construction}
We apply a speech-to-text model to transcribe audio files into speaker-identified clean transcripts. Specifically, after downloading all audio files, we employ \texttt{pyannote/speaker-diarization-community-1}\footnote{\url{https://huggingface.co/pyannote/speaker-diarization-community-1}} \citep{Plaquet23} as a speaker diarization model to record all unique speakers in each discussion for the ones that beyond the 1-hour long case. Given the speech-to-text model \texttt{microsoft/VibeVoice-ASR-HF}\footnote{\url{https://huggingface.co/microsoft/VibeVoice-ASR-HF}} only accept input less than 1 hour, we chunk the audio files into maximum two parts for audios that beyond 1-hour limit. We need to guarantee which speaker reveals the case presentation throughout the discussion, therefore, directly chunking the audio into multiple parts cannot memorize which speaker is speaking in different chunks. \texttt{VibeVoice-ASR-HF} is a multilingual speech-to-text model designed to process 60-minute long-form audio in a single pass, generating structured transcriptions containing speaker, timesteps, and content \citep{peng2026vibevoice}. We use \texttt{GPT-5.4}\footnote{Model version: \texttt{gpt-5.4-2026-03-05}, \url{https://developers.openai.com/api/docs/models/gpt-5.4}} for VMR and RLR data extraction.

\subsection{Dataset Schema} \label{appx:data-labels}

\begin{table}[t]
\centering
\caption{\centering Dataset schema of \benchmark.}
\label{tab:dataset_schema}
\footnotesize
\setlength{\tabcolsep}{4pt}
\renewcommand{\arraystretch}{1.12}

\begin{tabularx}{\columnwidth}{
    @{}
    >{\raggedright\arraybackslash}p{0.40\columnwidth}
    >{\raggedright\arraybackslash}X
    @{}
}
\toprule
\textbf{Field} & \textbf{Description} \\
\midrule

\rowcolor{black!4}
\multicolumn{2}{@{}l}{\textbf{Case}} \\

\texttt{case\_id}
& Unique case identifier. \\

\texttt{gold\_diagnosis}
& Reference final diagnosis. \\

\texttt{reasoning\_trajectory}
& Ordered records at timestamps $t_1,\ldots,t_n$. \\

\addlinespace[3pt]
\rowcolor{black!4}
\multicolumn{2}{@{}l}{\textbf{Timestep}} \\

\texttt{timestep}
& Temporal index of the presentation. \\

\texttt{case\_presentation}
& Information available at the current timestamp. \\

\texttt{observed\_evidence}
& Spans with id, text, and type. \\

\texttt{reasoning\_steps}
& Reasoning with step type, reasoning attributes, and hypothesis updates. \\

\texttt{evidence\_hypothesis\_relations}
& Evidence IDs, hypothesis, relation type, and justification. \\

\texttt{requested\_actions}
& Action, action type, and purpose. \\

\texttt{cumulative\_active\_hypotheses}
& Differentials still active at the timestamp. \\

\texttt{case\_include\_final\_dx}
& Whether the presentation reveals the final diagnosis. \\

\bottomrule
\end{tabularx}
\end{table}

\begin{table}[!t]
\centering
\caption{Taxonomies used to structure the extracted longitudinal clinical reasoning
trajectories. Each observed evidence item is assigned exactly one evidence
type; each reasoning step is assigned exactly one step type and one or more
reasoning attributes. Evidence--hypothesis relations and requested actions
use their respective controlled label sets.}
\label{tab:extraction_taxonomies}
\scriptsize
\setlength{\tabcolsep}{5pt}
\renewcommand{\arraystretch}{1.0}
\newcommand{\grp}[2]{%
  \multicolumn{2}{@{}l}{\textbf{#1}\;\textit{\scriptsize(#2)}}\\[1pt]}
\newcommand{\grpsep}{\addlinespace[2pt]\midrule}
\begin{tabularx}{\linewidth}{@{}>{\ttfamily\raggedright}p{4.55cm}>{\raggedright\arraybackslash}X@{}}
\toprule
\normalfont\textbf{Label} & \textbf{Definition} \\
\midrule
\grp{Evidence type}{one per observed evidence item}
demographic & Age, sex, race, ethnicity, and other identifying characteristics. \\
patient\_history & Prior medical, surgical, social, or personal history (incl.\ pertinent negatives). \\
family\_history & Familial medical history. \\
clinical\_symptom & Reported symptoms or complaints, including pertinent negative symptoms. \\
physical\_evaluation & Physical examination findings and signs. \\
laboratory\_testing & Laboratory values and test results (e.g., chemistry, troponin). \\
pharmacologic\_therapy & Medications the patient is taking, was started or stopped on, or was given. \\
diagnostic\_testing & Non-imaging studies and results (e.g., ECG, echocardiogram, endoscopy, biopsy). \\
imaging & Imaging studies and results (e.g., CT, MRI, X-ray, ultrasound). \\
other & Evidence that fits none of the above categories. \\
\grpsep
\grp{Reasoning step type}{one per reasoning step}
problem\_representation & Concisely summarizes presenting problems, key findings, and context. \\
hypothesis\_generation & Formulates possible diagnostic hypotheses from the available case information. \\
hypothesis\_evaluation & Assesses or compares hypotheses against evidence (rule-in, rule-out, pattern). \\
interpretation\_of\_test & Interprets diagnostic test results to inform ongoing reasoning. \\
diagnostic\_confirmation & Establishes a working or final diagnosis by synthesizing evidence and reasoning. \\
action\_planning & Proposes next clinical actions: tests, treatment, monitoring, or follow-up. \\
prior\_knowledge & General disease knowledge: illness scripts, epidemiology, mechanisms, teaching. \\
other & Reasoning that fits none of the above categories. \\
\grpsep
\grp{Reasoning attributes}{one or more per reasoning step}
history\_extraction & Interprets or extracts key history elements already presented in the case. \\
history\_inquiry & Requests more history (e.g., prior episodes, medications, social/family history). \\
physical\_exam\_interpretation & Interprets physical examination findings. \\
lab\_results\_analysis & Interprets laboratory results. \\
imaging\_interpretation & Interprets imaging findings. \\
risk\_factor\_identification & Identifies risk factors present in the available clinical information. \\
fast\_pattern\_recognition & Recognizes an illness pattern directly, without extensive analytic reasoning. \\
slow\_pattern\_recognition & Recognizes an illness pattern through extensive analytic reasoning. \\
diagnostic\_foothold & Identifies a key clue that anchors subsequent diagnostic reasoning. \\
hypothesis\_revision & Updates previously considered diagnostic hypotheses. \\
parallel\_hypothesis\_tracking & Considers or tracks multiple diagnostic hypotheses simultaneously. \\
uncertainty\_articulation & Explicitly expresses diagnostic uncertainty or a diagnostic dilemma. \\
test\_selection & Selects a specific laboratory, imaging, biopsy, or other test to obtain next. \\
treatment\_plan & Recommends a therapy, procedure, supportive care, monitoring, or follow-up. \\
other & Reasoning attribute that fits none of the above categories. \\
\grpsep
\grp{Evidence--hypothesis relation}{one per evidence--hypothesis link}
supporting & Evidence directly supports the hypothesis. \\
weakened & Evidence lowers the likelihood of the hypothesis but does not rule it out. \\
refuting & Evidence effectively rules out the hypothesis. \\
neutral & Evidence is relevant but neither clearly supports nor weakens the hypothesis. \\
\grpsep
\grp{Requested action type}{one per requested action}
clinical\_history & Requests additional history from the patient. \\
laboratory\_testing & Requests laboratory testing. \\
electrocardiogram & Requests an ECG/EKG. \\
imaging & Requests an imaging study (e.g., ultrasound, CT, MRI, X-ray). \\
physical\_exam & Requests a physical examination maneuver or finding. \\
other & Requested action that fits none of the above categories. \\
\bottomrule
\end{tabularx}
\end{table}

We label our dataset into multiple fine-grained categories across different fields. As depicted in Table~\ref{tab:dataset_schema}, each case is split into multiple timesteps, with extracted clinical evidence, reasoning trajectories, actions, and cumulative hypotheses. We report the detailed taxonomy of our extracted data in Table~\ref{tab:extraction_taxonomies}, including clinical evidence type, reasoning step type, reasoning attributes, evidence-hypothesis relation, and requested action type.

\begin{table}[!t]
\centering
\caption{Summary statistics of the curated intermediate clinical reasoning
benchmark. We split VMR into train/validation/test sets with the same ratio.
RLR serves as a proprietary test set.
Values are reported as mean $\pm$ standard deviation. Token counts use the OpenAI \texttt{tiktoken} encoding
\texttt{o200k\_base}. Case presentation length is measured per timestamp;
diagnostic reasoning length is measured per reasoning step and after summing
steps within each timestamp.}
\label{tab:dataset_statistics}
\scriptsize
\setlength{\tabcolsep}{0pt}
\renewcommand{\arraystretch}{1.15}
\begin{tabular*}{\linewidth}{@{\extracolsep{\fill}}l r r r r r@{}}
\toprule
\textbf{Statistic}
& \textbf{Train}
& \textbf{Validation}
& \textbf{Test}
& \textbf{Overall}
& \textbf{RLR} \\
\midrule

\rowcolor{black!4}
\multicolumn{6}{@{}l}{\textbf{Dataset size}} \\

Cases
& $1{,}249$
& $84$
& $131$
& $1{,}464$
& $184$ \\

Reasoning trajectory timesteps
& $6{,}643$
& $464$
& $767$
& $7{,}874$
& $1{,}103$ \\

Diagnostic reasoning steps
& $71{,}701$
& $4{,}822$
& $7{,}521$
& $84{,}044$
& $8{,}888$ \\

\addlinespace[3pt]

\rowcolor{black!4}
\multicolumn{6}{@{}l}{\textbf{Per-case statistics}} \\

Timesteps
& $5.3 \pm 1.6$
& $5.5 \pm 1.3$
& $5.9 \pm 1.6$
& $5.4 \pm 1.5$
& $6.0 \pm 2.1$ \\

Diagnostic reasoning steps
& $57.4 \pm 16.1$
& $57.4 \pm 15.8$
& $57.4 \pm 16.1$
& $57.4 \pm 15.9$
& $48.3 \pm 12.0$ \\

Observed evidence items
& $104.6 \pm 41.9$
& $106.6 \pm 47.0$
& $105.8 \pm 37.7$
& $104.7 \pm 41.4$
& $69.1 \pm 32.4$ \\

Evidence--hypothesis relations
& $43.8 \pm 15.4$
& $45.0 \pm 15.8$
& $44.6 \pm 16.4$
& $44.0 \pm 15.5$
& $22.6 \pm 8.5$ \\

Requested action items
& $15.6 \pm 7.8$
& $16.4 \pm 7.2$
& $16.6 \pm 8.0$
& $15.8 \pm 7.7$
& $13.8 \pm 5.2$ \\

Mentioned hypotheses per case
& $44.9 \pm 21.7$
& $47.6 \pm 20.9$
& $46.1 \pm 20.1$
& $45.3 \pm 21.5$
& $40.2 \pm 16.6$ \\

\addlinespace[3pt]

\rowcolor{black!4}
\multicolumn{6}{@{}l}{\textbf{Token-length statistics}} \\

Case presentation / timesteps
& $158.1 \pm 106.9$
& $160.9 \pm 110.4$
& $155.5 \pm 105.7$
& $165.2 \pm 107.2$
& $111.9 \pm 79.4$ \\

Case presentation / case
& $887.9 \pm 377.9$
& $890.9 \pm 367.2$
& $890.2 \pm 336.3$
& $888.5 \pm 372.9$
& $670.7 \pm 313.2$ \\

Diagnostic reasoning / step
& $33.3 \pm 13.0$
& $33.9 \pm 13.7$
& $33.7 \pm 13.4$
& $33.4 \pm 13.1$
& $34.4 \pm 13.3$ \\

Diagnostic reasoning / timesteps
& $359.0 \pm 166.4$
& $353.2 \pm 175.5$
& $331.0 \pm 169.5$
& $356.3 \pm 167.8$
& $277.0 \pm 161.6$ \\

Diagnostic reasoning / case
& $1911.4 \pm 542.8$
& $1946.9 \pm 471.1$
& $1935.2 \pm 552.2$
& $1916.5 \pm 535.9$
& $1660.3 \pm 426.0$ \\

\bottomrule
\end{tabular*}
\end{table}

\subsection{Dataset Statistics and Label Distribution} \label{appx:data-distribution}
\begin{figure}[!h]
    \centering
    \includegraphics[width=\linewidth]{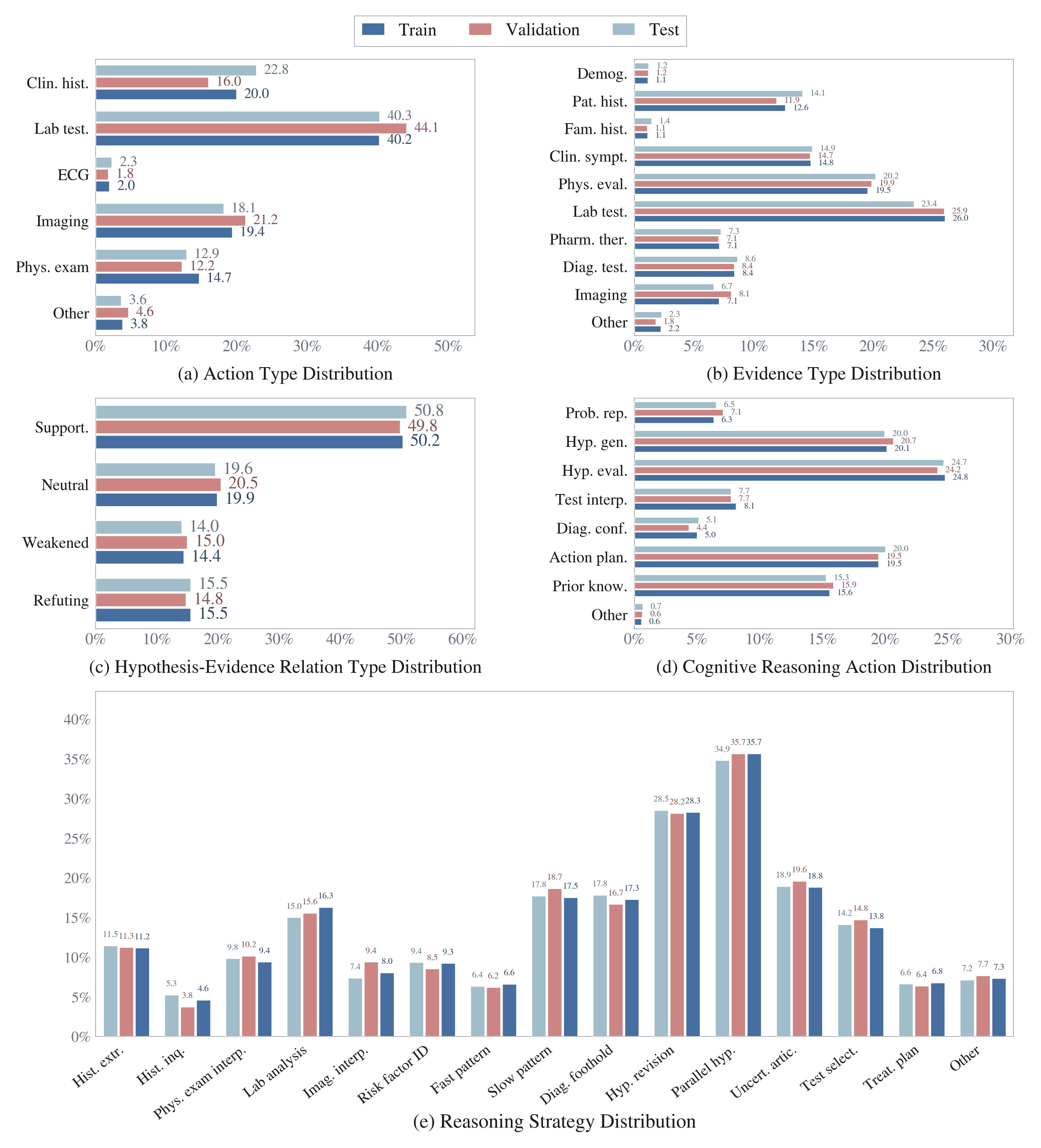}
    \caption{Within-split label distributions for the VMR data. (a) requested action types; (b) observed evidence types; (c) evidence–hypothesis relation types; (d) cognitive reasoning step types; (e) fine-grained reasoning strategy tags. Colors indicate train, validation, and test splits.}
    \label{fig:label_distributions}
\end{figure}

As shown in Table~\ref{tab:dataset_statistics}, we split the VMR data into train/validation/test sets and use the test set for evaluation. The RLR data statistics are reported in the final column, with 184 evaluation cases and slightly more average reasoning timesteps (6.0 per case) over all cases. Figure~\ref{fig:label_distributions} shows our curated dataset label distributions among different categories. In our experiments, we filter out all the traces labeled as ``Other'' in step types given those traces are irrelevant to the case. 

\begin{figure}[!h]
    \centering
    \includegraphics[width=\linewidth]{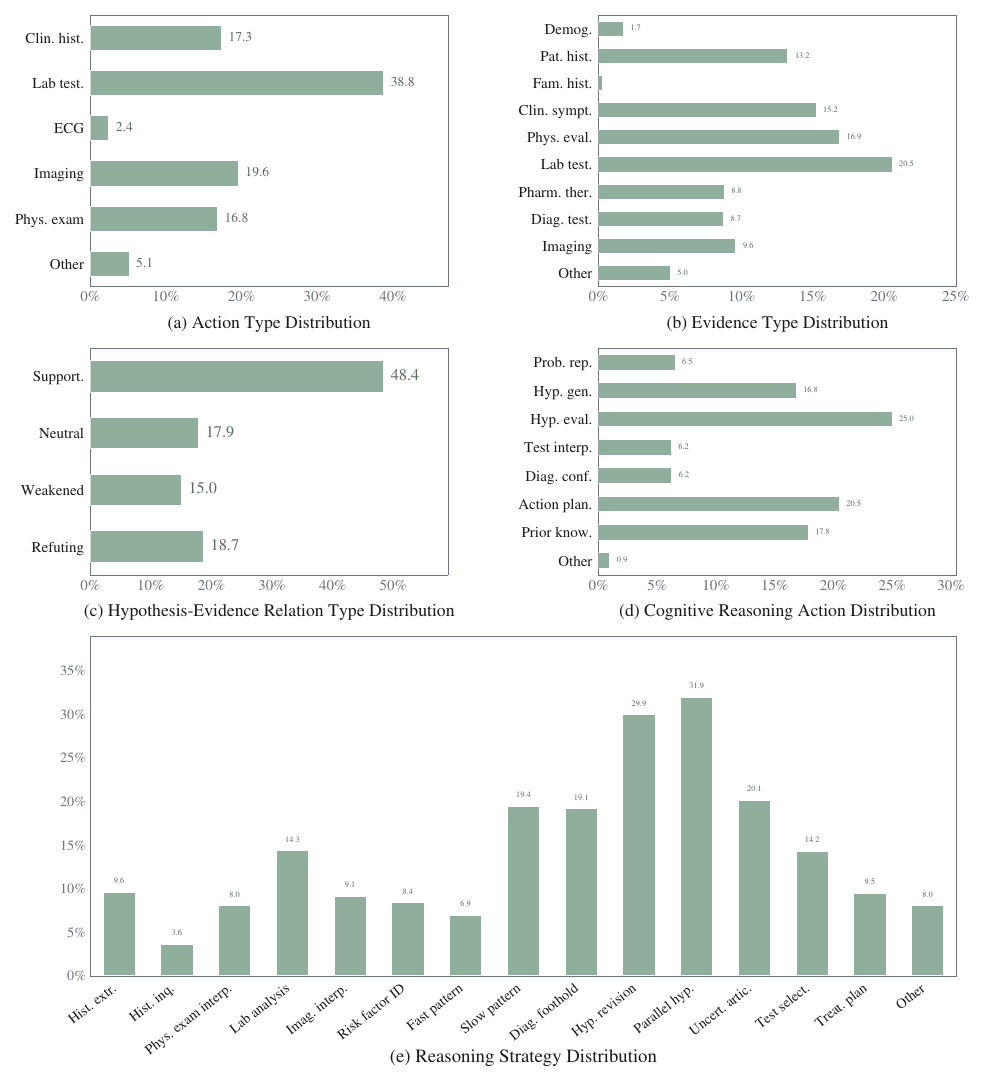}
    \caption{Overall label distributions for the RLR data. (a) requested action types; (b) observed evidence types; (c) evidence–hypothesis relation types; (d) cognitive reasoning step types; (e) fine-grained reasoning strategy tags.}
    \label{fig:rlr_label_distributions}
\end{figure}

The data statistics of RLR data is reported in Figure~\ref{fig:rlr_label_distributions}. Overall, RLR data share the similar label distribution on our extracted trajectories, showing the consistency and high quality of our curated benchmark.

\subsection{Case Taxonomy} \label{appx:case-taxonomy}

\begin{figure}[!h]
    \centering
    \includegraphics[width=\linewidth]{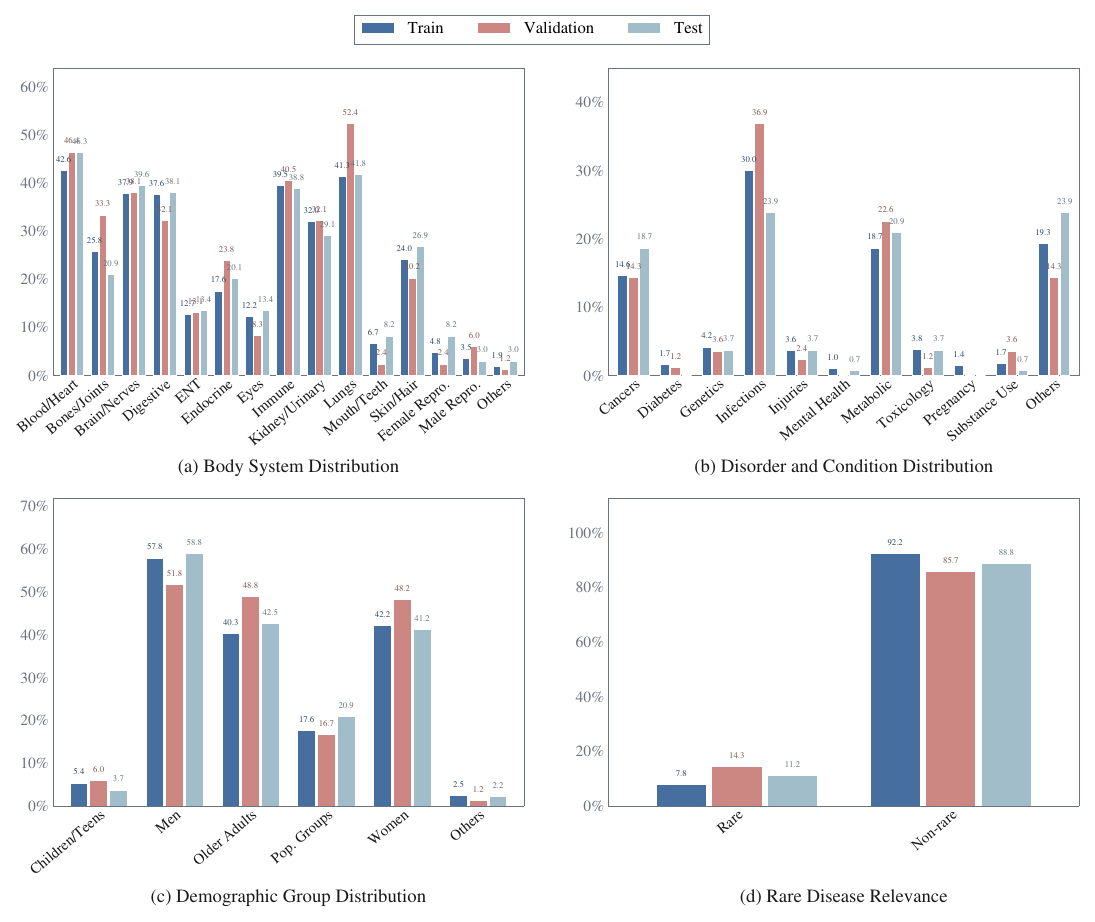}
    \caption{Case taxonomy distributions across train, validation, and test splits of VMR data.
\textbf{(a)} Body system, \textbf{(b)} disorder and condition, \textbf{(c)} demographic group, and \textbf{(d)} rare-disease relevance. Categories in (a--c) follow MedlinePlus Health Topics and are assigned by \texttt{GPT-5.4} from each case's final diagnosis and case presentations. Rare-disease labels in (d) were obtained via SciSpaCy/UMLS--Orphanet Rare Disease Ontology (ORDO) candidate matching and GPT verification. Bars indicate split-specific percentages of cases.}
    \label{fig:case_taxonomy}
\end{figure}

\begin{figure}[!h]
    \centering
    \includegraphics[width=\linewidth]{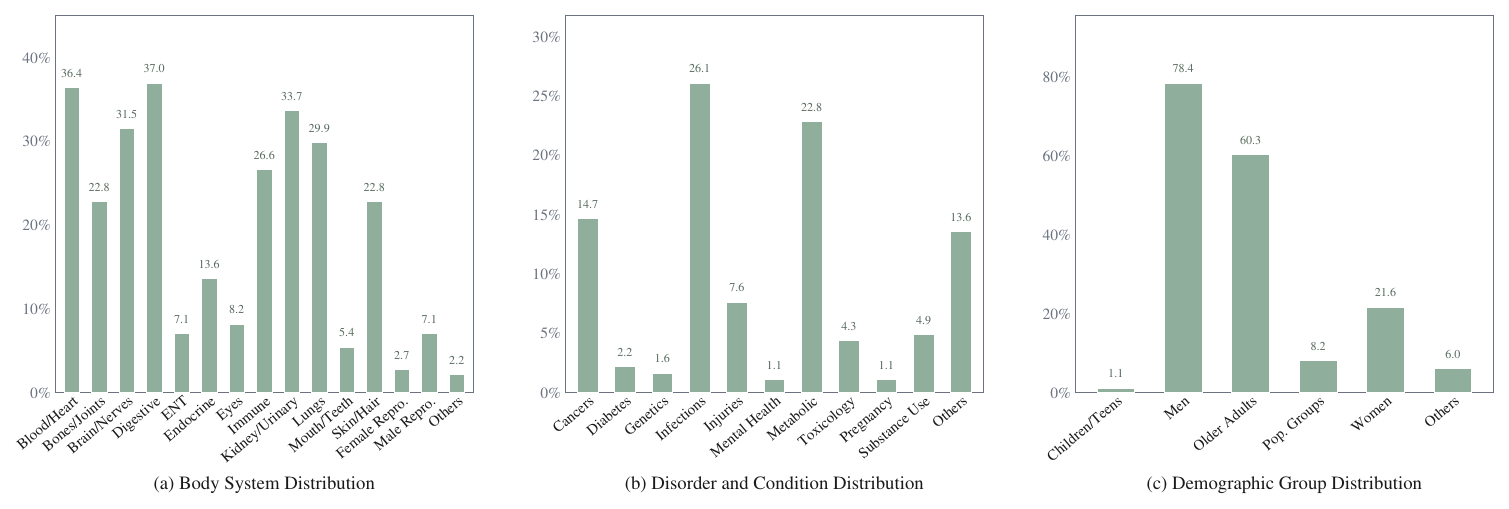}
    \caption{Case taxonomy distributions of RLR data. \textbf{(a)} Body system, \textbf{(b)} disorder and condition, and \textbf{(c)} patient demographic group. Categories in (a--c) follow MedlinePlus Health Topics and are assigned by \texttt{GPT-5.4} from each case's final diagnosis and case presentations.}
    \label{fig:rlr_ase_taxonomy}
\end{figure}

To understand the general body system distribution of our curated dataset, we select which body parts the case involves through an LLM from MedlinePlus (e.g., Blood/Heart, Brain/Nerves). Additionally, each case will have one disease type and multiple age, sex, and any named population labels from MedlinePlus labeled by the LLM. Following MedR-Bench \citep{qiu2025quantifying}, we further categorize the VMR cases into rare disease. Specifically, we apply a two-stage rare disease categorization strategy adapted from a previous study. First, the disease name in each case must match a disease listed in Orphanet\footnote{\url{https://www.orpha.net/}}, a rare disease database. Second, an LLM (i.e., \texttt{GPT-5.4}) must confirm that the case is indeed about that disease. If either criterion is not met, the case is categorized as ``not rare.'' As shown in Figure~\ref{fig:case_taxonomy}, the case taxonomy distribution shows that the men patients take over 50\% for all sets, with 126 rare disease cases. The taxonomy of RLR data is shown in Figure~\ref{fig:rlr_ase_taxonomy}, while no cases are classified as rare disease using our current grouping protocol.

Following MedR-Bench \citep{qiu2025quantifying}, we categorize the curated cases into different medical aspects. Specifically, we first classify each curated case based on the body locations/systems, disorders and conditions, and demographic groups using MedlinePlus\footnote{\url{https://medlineplus.gov/healthtopics.html}}. Following the prompts used in MedR-Bench, we further include Demographic Groups as another dimension. Cases that do not fit into the pre-defined categories will be labeled as ``Other.'' In Figure~\ref{fig:case_taxonomy}, we report the distribution of the case taxonomy across train, validation, and test splits on the VMR data, including body system, disorder and condition, patient demographic group, and rare-disease relevance.

\subsection{Provenance of VMR and RLR Reasoning Trajectories} \label{appx:vmr-rlr-comparison}

While Sec.~\ref{sec:data-collection} describes the provenance of VMR and RLR separately, this section directly compares their clinical content and reasoning structure. VMR is curated from the CPSolvers' multi-participant Virtual Morning Report sessions (a case presenter plus multiple physician discussants), whereas RLR is curated from a subscription podcast in which two board-certified physicians discuss each case. We characterize how this difference in discussion format is reflected in (i) the clinical topics discussed and (ii) the structure of the reasoning process itself.

\subsection{Dataset Quality Verification} \label{appx:human-eval-data-quality}

As we introduced in Sec.~\ref{sec:data-collection}, we recruit 12 medical experts to evaluate the data quality of our curated benchmark. We randomly sample 48 VMR cases, including 6 cases independently annotated by two physicians for inter-annotator agreement (IAA) calculation and 42 cases evaluated by a single expert (10 physicians in total, each is compensated with a \$15 Amazon gift card). We provide the annotation questions in Table~\ref{tab:physician_annotation_questions}.

\begin{table*}[t]
\centering
\scriptsize
\caption{
Physician annotation protocol for evaluating extracted clinical reasoning
trajectories of VMR. All questions are answered as \textit{Yes}/\textit{No}.
Questions Q3--Q6 are evaluated for each extracted reasoning step, and
Q1--Q2 and Q7--Q11 are evaluated per trajectory.
}
\label{tab:physician_annotation_questions}
\small
\setlength{\tabcolsep}{5pt}
\renewcommand{\arraystretch}{1.12}

\begin{tabularx}{\textwidth}{
    @{} c
    >{\raggedright\arraybackslash}p{2.5cm}
    >{\raggedright\arraybackslash}p{3.1cm}
    X
    @{}
}
\toprule
\textbf{ID} &
\textbf{Annotation level} &
\textbf{Evaluated field} &
\textbf{Question shown to physician annotators} \\
\midrule

\multicolumn{4}{@{}l}{\textbf{Observed clinical evidence}} \\[1pt]

Q1 &
Timestamp &
Observed evidence &
Is the observed evidence correctly decomposed into atomic, faithful clinical
facts from the case presentation? \\

Q2 &
Timestamp &
Evidence type &
Is the evidence-type label assigned to each observed evidence item correct? \\

\addlinespace[2pt]
\multicolumn{4}{@{}l}{\textbf{Clinical reasoning steps}} \\[1pt]

Q3 &
Reasoning step &
Reasoning fidelity &
Is the extracted reasoning faithful to the source clinical discussion and
reasonably inferable from it? \\

Q4 &
Reasoning step &
Step type &
Is the step type assigned to the reasoning step correct? \\

Q5 &
Reasoning step &
Reasoning attributes &
Are the reasoning attributes assigned to the reasoning step correct? \\

Q6 &
Reasoning step &
Hypothesis extraction &
Are the current hypotheses and ruled-out hypotheses correctly extracted from the diagnostic
reasoning? \\

\addlinespace[2pt]
\multicolumn{4}{@{}l}{\textbf{Structured trajectory fields}} \\[1pt]

Q7 &
Relation instance &
Evidence--hypothesis relation &
Is each evidence--hypothesis relation correctly linked, including its
relation type and supporting reason? \\

Q8 &
Action instance &
Requested action &
Is each requested action aligned with the corresponding action planning reasoning? \\

Q9 &
Timestamp &
Active hypotheses &
Does cumulative active hypotheses accurately reflect the
hypotheses that remain active in the discussion up to this timestamp? \\

\addlinespace[2pt]
\multicolumn{4}{@{}l}{\textbf{Case-level quality}} \\[1pt]

Q10 &
Case &
Hallucination &
Is the extracted output free of information unsupported by the source
discussion? \\

Q11 &
Case &
Temporal organization &
Are the extracted clinical reasoning traces organized according to the
correct temporal sequence of the source discussion? \\

\bottomrule
\end{tabularx}
\end{table*}

Across 1,532 annotation units in the six dual-annotated IAA cases, annotators achieve 95.7\% raw agreement, with a pooled annotation accuracy of 97.7\%. Across the remaining 9,450 annotation units from 42 single-annotated cases, pooled accuracy is 96.6\%, with most fields exceeding 95\% accuracy (Table~\ref{tab:human_eval_stats}--Table~\ref{tab:human_eval_dual}). These results indicate that the extracted reasoning trajectories closely reflect the source discussions and that annotator agreement is consistently high.

\begin{table}[t]
\centering
\caption{Overall statistics of the human evaluation annotations, grouped by
annotation level and data field. The human inter-annotator agreement (IAA) subset contains six dual-annotated
cases, while the remaining 42 cases were single-annotated.}
\label{tab:human_eval_stats}
\footnotesize
\setlength{\tabcolsep}{3.5pt}
\renewcommand{\arraystretch}{1.06}
\begin{tabularx}{\linewidth}{@{} l L r r r @{}}
\toprule
\textbf{Level} &
\textbf{Field} &
\shortstack{\textbf{IAA}\\\textbf{(6 cases)}} &
\shortstack{\textbf{Single}\\\textbf{(42 cases)}} &
\textbf{Total} \\
\midrule

Case &
Hallucination free &
6 & 38 & 44 \\

Case &
Time course correct &
6 & 42 & 48 \\

\addlinespace[1pt]
Timestamp &
Observed evidence correct &
21 & 90 & 111 \\

Timestamp &
Observed evidence type correct &
20 & 90 & 110 \\

Timestamp &
Cumulative active hypotheses correct &
21 & 84 & 105 \\

\addlinespace[1pt]
Item &
Evidence--hypothesis relations &
186 & 712 & 898 \\

Item &
Requested actions &
36 & 294 & 330 \\

\addlinespace[1pt]
Step &
Faithful to discussion &
309 & 2,025 & 2,334 \\

Step &
Step type correct &
309 & 2,025 & 2,334 \\

Step &
Tags correct &
309 & 2,025 & 2,334 \\

Step &
Hypotheses extraction correct &
309 & 2,025 & 2,334 \\

\midrule
\multicolumn{2}{@{}l}{\textbf{Total}} &
\textbf{1,532} &
\textbf{9,450} &
\textbf{10,982} \\
\bottomrule
\end{tabularx}
\end{table}

\begin{table}[t]
\centering
\caption{Inter-annotator agreement (IAA) on the six dual-annotated cases.
Agreement denotes the raw proportion of agreement, and AC1 denotes Gwet's
agreement coefficient. CI: confidence interval.}
\label{tab:human_eval_iaa}
\footnotesize
\setlength{\tabcolsep}{3.5pt}
\renewcommand{\arraystretch}{1.06}
\begin{tabularx}{\linewidth}{@{} l L r r r @{}}
\toprule
\textbf{Level} &
\textbf{Field} &
\textbf{$n$} &
\textbf{Agreement} &
\shortstack{\textbf{95\% CI}} \\
\midrule

Timestamp &
Cumulative active hypotheses correct &
21 & 1.000 & 1.000 \\

Timestamp &
Observed evidence correct &
21 & 1.000 & 1.000 \\

\addlinespace[1pt]
Step &
Faithful to discussion &
309 & 0.990 & [0.971, 1.000] \\

Step &
Step type correct &
309 & 0.990 & [0.982, 0.997] \\

Step &
Tags correct &
309 & 0.977 & [0.961, 0.993] \\

\addlinespace[1pt]
Item &
Evidence--hypothesis relations &
186 & 0.952 & [0.913, 0.979] \\

Timestamp &
Observed evidence type correct &
20 & 0.950 & [0.826, 1.000] \\

Item &
Requested actions &
36 & 0.944 & [0.826, 1.000] \\

Step &
Hypotheses extraction correct &
309 & 0.876 & [0.760, 0.942] \\

\addlinespace[1pt]
Case &
Hallucination free &
6 & 0.833 & [0.200, 1.000] \\

Case &
Time course correct &
6 & 0.833 & [0.200, 1.000] \\

\midrule
\multicolumn{2}{@{}l}{\textbf{Pooled}} &
\textbf{1,532} &
\textbf{0.957} &
\textbf{[0.940, 0.969]} \\
\bottomrule
\end{tabularx}
\end{table}

\begin{table}[t]
\centering
\caption{
Field-level annotation accuracy for the 42 single-annotated cases.
Accuracy is reported with the 95\% Wilson score confidence interval.
}
\label{tab:human_eval_single}
\footnotesize
\setlength{\tabcolsep}{3.5pt}
\renewcommand{\arraystretch}{1.06}

\begin{tabularx}{\linewidth}{@{} l L r r r r @{}}
\toprule
\textbf{Level} &
\textbf{Field} &
\shortstack{\textbf{$n$}\\\textbf{judged}} &
\textbf{Yes} &
\textbf{No} &
\shortstack{\textbf{Accuracy}\\\textbf{[95\% CI]}} \\
\midrule

Step &
Faithful to discussion &
2,025 & 2,016 & 9 &
99.6\% [99.2, 99.8] \\

Step &
Step type correct &
2,025 & 2,004 & 21 &
99.0\% [98.4, 99.3] \\

\addlinespace[1pt]

Timestamp &
Observed evidence correct &
90 & 89 & 1 &
98.9\% [94.0, 99.8] \\

Timestamp &
Observed evidence type correct &
90 & 88 & 2 &
97.8\% [92.3, 99.4] \\

\addlinespace[1pt]

Case &
Hallucination free &
38 & 37 & 1 &
97.4\% [86.5, 99.5] \\

\addlinespace[1pt]

Step &
Tags correct &
2,025 & 1,965 & 60 &
97.0\% [96.2, 97.7] \\

Item &
Requested actions &
294 & 284 & 10 &
96.6\% [93.9, 98.1] \\

Item &
Evidence--hypothesis relations &
712 & 682 & 30 &
95.8\% [94.0, 97.0] \\

Case &
Time course correct &
42 & 40 & 2 &
95.2\% [84.2, 98.7] \\

Timestamp &
Cumulative active hypotheses correct &
84 & 79 & 5 &
94.0\% [86.8, 97.4] \\

Step &
Hypotheses extraction correct &
2,025 & 1,846 & 179 &
91.2\% [89.8, 92.3] \\

\midrule

\multicolumn{2}{@{}l}{\textbf{Pooled}} &
\textbf{9,450} &
\textbf{9,130} &
\textbf{320} &
\textbf{96.6\% [96.2, 97.0]} \\

\bottomrule
\end{tabularx}
\end{table}

\begin{table}[t]
\centering
\caption{Field-level pooled annotation accuracy for the six dual-annotated
IAA cases.}
\label{tab:human_eval_dual}
\footnotesize
\setlength{\tabcolsep}{3.5pt}
\renewcommand{\arraystretch}{1.06}
\begin{tabularx}{\linewidth}{@{} l L r r r @{}}
\toprule
\textbf{Level} &
\textbf{Field} &
\shortstack{\textbf{$n$}\\\textbf{units}} &
\shortstack{\textbf{Pooled}\\\textbf{accuracy}} &
\textbf{95\% CI} \\
\midrule

Timestamp &
Cumulative active hypotheses correct &
21 & 100.0\% & [91.6, 100.0] \\

\addlinespace[1pt]
Step &
Faithful to discussion &
309 & 99.5\% & [98.6, 99.8] \\

Step &
Step type correct &
309 & 99.5\% & [98.6, 99.8] \\

Step &
Tags correct &
309 & 98.9\% & [97.7, 99.5] \\

\addlinespace[1pt]
Item &
Evidence--hypothesis relations &
186 & 97.6\% & [95.5, 98.7] \\

Timestamp &
Observed evidence type correct &
20 & 97.5\% & [87.1, 99.6] \\

Item &
Requested actions &
36 & 97.2\% & [90.4, 99.2] \\

Timestamp &
Observed evidence correct &
21 & 95.2\% & [84.2, 98.7] \\

Step &
Hypotheses extraction correct &
309 & 93.5\% & [91.3, 95.2] \\

\addlinespace[1pt]
Case &
Hallucination free &
6 & 91.7\% & [64.6, 98.5] \\

Case &
Time course correct &
6 & 91.7\% & [64.6, 98.5] \\

\midrule
\multicolumn{2}{@{}l}{\textbf{Pooled}} &
\textbf{1,532} &
\textbf{97.7\%} &
\textbf{[97.2, 98.2]} \\
\bottomrule
\end{tabularx}
\end{table}

\subsection{Data Quality Evaluation Platform} \label{appx:vmr-platform}

\begin{figure*}[!ht]
    \centering
    \begin{minipage}{0.95\linewidth}
        \begin{tcolorbox}[
            enhanced,
            colframe=black,
            colback=white,
            boxrule=0.6pt,
            arc=5pt]
            \centering
            \includegraphics[width=\linewidth,keepaspectratio]{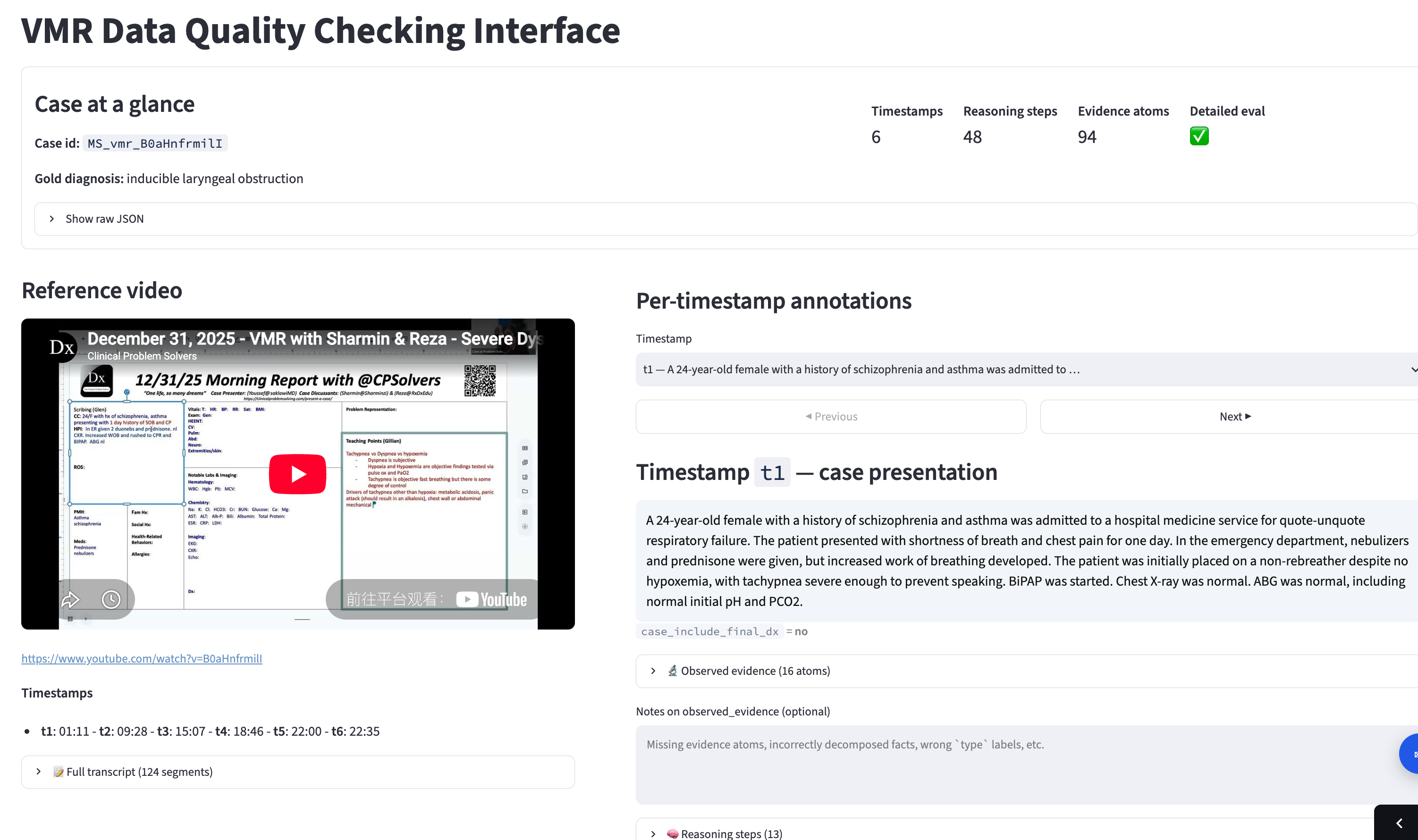}
        \end{tcolorbox}
    \end{minipage}
    \caption{The annotation main page for VMR data. Each case will be paired with the VMR video and the split timesteps.}
    \label{fig:interface2}
\end{figure*}

\begin{figure*}[!ht]
    \centering
    \begin{minipage}{0.95\linewidth}
        \begin{tcolorbox}[
            enhanced,
            colframe=black,
            colback=white,
            boxrule=0.6pt,
            arc=5pt]
            \centering
            \includegraphics[width=\linewidth,keepaspectratio]{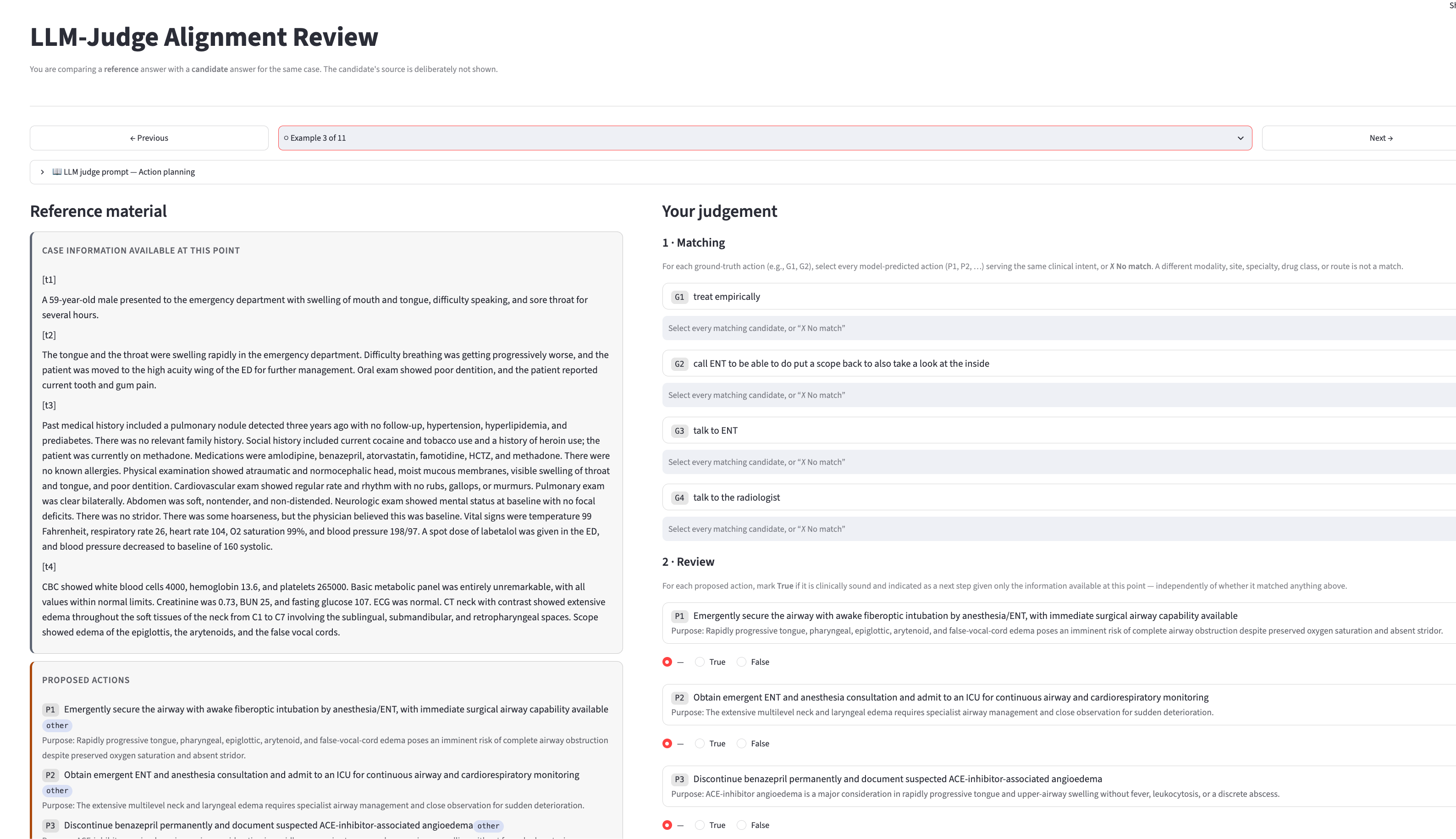}
        \end{tcolorbox}
    \end{minipage}
    \caption{An example of LLM-judge annotation schema and questions.}
    \label{fig:llj}
\end{figure*}

To validate the quality of our curated data, we develop a human evaluation protocol to validate our curated data quality. As shown from Figure~\ref{fig:interface2} to Figure~\ref{fig:llj}, we present the main annotation interface of both VMR data and LLM-judges validation tasks.

\section{Supplementary Experiment Results} \label{appx:experiment-results}

\subsection{Experiment Details} \label{appx:experiment-details}

Evidence type and reasoning step type prediction are multi-class classification tasks, while reasoning tag prediction is a multi-label classification task. We report final-timestep results only for progressive diagnostic reasoning, which evaluates diagnostic predictions based on all evidence revealed up to the final stage. Other tasks involve actions and hypothesis updates across stages or predictions at the level of individual statements and evidence–hypothesis relations, making a single case-level endpoint insufficient for evaluation. Similarly, full-case prompting supports only endpoint evaluation because the complete case is provided at once without a sequential reasoning trajectory (Figure~\ref{fig:final-timestamp}).

Due to computational constraints, we evaluate supervised fine-tuning (SFT) for \texttt{Llama} and \texttt{Qwen9B} using a single random seed on VMR. For external benchmark evaluation (Figure~\ref{fig:sft_pooled_comparison}), we randomly sample 100 cases each from MedCaseReasoning \citep{wu2025medcasereasoningevaluatinglearningdiagnostic} and ER-Reason \citep{erreason2025}, while using the full VMR test set for \benchmark. We report top-1 and top-5 diagnostic accuracy assessed by an LLJ.

For the SFT setyp, we perform multi-task supervised fine-tuning of \texttt{Llama-3.1-8B-Instruct} and \texttt{Qwen3.5 9B} using a shared pool of examples covering all five downstream tasks. Each example pairs a task-specific instruction with a structured reference response, and training minimized next-token cross-entropy over response tokens while masking prompt and padding tokens. We use LoRA with rank 32, scaling factor 64, and dropout 0.05, together with AdamW, a learning rate of 2e-4, linear learning-rate decay, and BF16 precision. Both models use an effective batch size of 32: \texttt{Llama} uses a per-device batch size of 16 with two gradient-accumulation steps, whereas \texttt{Qwen} uses 8 with four accumulation steps. Training was configured for up to two epochs, with aggregate and per-task validation, checkpointing every 200 steps, and early-stopping patience of three evaluations. Both runs ended at step 1,400, approximately 1.63 epochs, and restored checkpoint 800. The selected checkpoints achieve aggregate validation losses of 1.188 and 0.884 for \texttt{Llama} and \texttt{Qwen}, respectively. All experiments are conducted using maximum 2 A100 GPUs.

\subsection{Final-Timestep Results} \label{appx:final-timestep-results}

\paragraph{VMR cumulative-context prompting final timestep results.}
Other than the pooled results over timesteps, we also report the final timestep performance across 11 models and analyze the performance of LLMs when providing full cumulative case information. As shown in Table~\ref{tab:final_timestamp_vmr_all_results}, \texttt{GPT} reaches 98.5\% accuracy on top-3/5 DDx, showing the strong diagnosis prediction performance on clinical cases. Notably, the smaller \texttt{Qwen27B} model also achieves 96.2\% top-5 DDx accuracy. Several stronger models approach ceiling-level top-k accuracy at the final stage, while substantial gaps remain across the full model set.

\paragraph{RLR cumulative-context prompting final timestep results.}
Following the VMR protocol, we report final-timestep RLR performance across all LLMs in Table~\ref{tab:rlr_final_timestamp}. GPT achieves the highest top-5 DDx accuracy (98.3\%), while Claude leads in reasoning comprehensiveness (48.3\%). Notably, \texttt{Qwen9B} achieves the best final ICD-10 diagnosis accuracy, surpassing the second best \texttt{Grok} model.

\begin{table*}[!h]
\centering
\scriptsize
\setlength{\tabcolsep}{2pt}
\renewcommand{\arraystretch}{1.00}

\providecommand{\rlrCI}[2]{{\tiny\, [#1,#2]}}

\caption{
Final-timestep results of cumulative-context prompting on RLR on Task 1.
Each eligible case contributes only its own final timestamp;
an incomplete final response is not replaced by an earlier response.
Best and second-best means are \textbf{bold} and \protect\second{shaded}.
\llj{} denotes an LLM judge. RC: reasoning comprehensiveness;
RTR: reasoning trace recall; RTP: reasoning trace precision; CCR: clinical concept recall. All numbers are percentages, reported as mean [95\% CI]. Action planning and hypothesis tracking tasks are not applicable at the final timestep.
}
\label{tab:rlr_final_timestamp}

\resizebox{\textwidth}{!}{%
\begin{tabular}{@{}lccccccccccc@{}}
\toprule
\textbf{Metric}
& \openai \textbf{GPT}$^{\dagger}$
& \claude \textbf{Claude}
& \grok \textbf{Grok}
& \kimi \textbf{Kimi}
& \deepseek \textbf{DeepSeek}
& \meta \textbf{Llama}
& \qwen \textbf{Qwen9B}
& \qwen \textbf{Qwen27B}
& \lingshu \textbf{Lingshu}
& \textbf{Huatuo}
& \google \textbf{MedGemma} \\
\midrule

\multicolumn{12}{@{}l}{
    \textbf{\textsc{Task 1: Progressive Diagnostic Reasoning}}
} \\
\addlinespace[1pt]

Top-1 DDx Acc (ICD-10)
& 49.1\rlrCI{41.7}{56.5}
& 45.9\rlrCI{38.7}{53.3}
& \second{51.9}\rlrCI{44.8}{59.1}
& 47.2\rlrCI{40.0}{54.6}
& 43.9\rlrCI{36.7}{51.1}
& 50.8\rlrCI{43.6}{58.0}
& \best{53.9}\rlrCI{46.6}{61.1}
& 49.2\rlrCI{41.9}{56.6}
& 37.2\rlrCI{30.3}{44.4}
& 48.6\rlrCI{41.3}{55.9}
& 42.0\rlrCI{35.0}{49.4} \\

Top-1 DDx Acc\llj
& \best{93.8}\rlrCI{89.8}{97.2}
& 87.0\rlrCI{82.1}{91.9}
& 87.0\rlrCI{82.1}{91.9}
& 84.8\rlrCI{79.4}{89.7}
& \second{90.2}\rlrCI{85.9}{94.0}
& 78.8\rlrCI{72.8}{84.8}
& 85.9\rlrCI{81.0}{90.8}
& 88.6\rlrCI{83.7}{92.9}
& 57.6\rlrCI{50.5}{64.7}
& 84.2\rlrCI{78.8}{89.1}
& 66.9\rlrCI{59.8}{73.4} \\

Top-3 DDx Acc\llj
& \best{98.3}\rlrCI{96.0}{100.0}
& 92.4\rlrCI{88.6}{96.2}
& 92.4\rlrCI{88.6}{95.7}
& 92.9\rlrCI{89.1}{96.2}
& \second{94.0}\rlrCI{90.2}{97.3}
& 89.1\rlrCI{84.2}{93.5}
& 92.9\rlrCI{89.1}{96.2}
& \second{94.0}\rlrCI{90.2}{97.3}
& 66.9\rlrCI{59.8}{73.4}
& 89.7\rlrCI{85.3}{94.0}
& 77.2\rlrCI{71.2}{83.2} \\

Top-5 DDx Acc\llj
& \best{98.3}\rlrCI{96.0}{100.0}
& 92.9\rlrCI{89.1}{96.2}
& 92.4\rlrCI{88.6}{95.7}
& 93.5\rlrCI{89.7}{96.7}
& 94.6\rlrCI{91.3}{97.8}
& 91.9\rlrCI{87.5}{95.7}
& 94.0\rlrCI{90.2}{97.3}
& \second{95.1}\rlrCI{91.9}{97.8}
& 69.6\rlrCI{63.0}{76.1}
& 90.8\rlrCI{86.4}{94.6}
& 82.1\rlrCI{76.6}{87.5} \\

CCR
& 35.5\rlrCI{33.2}{37.8}
& \best{44.6}\rlrCI{41.8}{47.4}
& 31.3\rlrCI{29.0}{33.8}
& 34.6\rlrCI{32.1}{37.2}
& \second{44.0}\rlrCI{41.2}{46.8}
& 29.7\rlrCI{27.4}{32.2}
& 32.2\rlrCI{29.8}{34.5}
& 41.1\rlrCI{38.9}{43.5}
& 32.6\rlrCI{29.8}{35.4}
& 29.8\rlrCI{27.6}{32.1}
& 39.9\rlrCI{37.1}{42.7} \\

RTR \llj
& \second{72.2}\rlrCI{68.8}{75.6}
& \best{81.5}\rlrCI{77.6}{85.1}
& 66.1\rlrCI{62.2}{69.9}
& 68.6\rlrCI{64.5}{72.7}
& 71.8\rlrCI{68.1}{75.3}
& 42.8\rlrCI{39.0}{46.5}
& 63.0\rlrCI{59.1}{66.8}
& 71.6\rlrCI{67.8}{75.2}
& 49.8\rlrCI{45.8}{53.8}
& 65.4\rlrCI{61.3}{69.6}
& 59.1\rlrCI{54.9}{63.3} \\

RTP \llj
& \best{59.1}\rlrCI{55.8}{62.3}
& 54.9\rlrCI{51.9}{57.9}
& \second{58.2}\rlrCI{54.9}{61.6}
& 52.1\rlrCI{48.8}{55.4}
& 50.4\rlrCI{46.7}{53.4}
& 36.8\rlrCI{33.6}{40.1}
& 47.7\rlrCI{44.7}{50.7}
& 57.0\rlrCI{53.7}{60.3}
& 42.5\rlrCI{38.2}{46.7}
& 55.7\rlrCI{52.0}{59.4}
& 43.0\rlrCI{39.4}{46.8} \\

RC \llj
& 36.6\rlrCI{32.8}{40.4}
& \best{48.3}\rlrCI{44.0}{52.7}
& 28.8\rlrCI{25.3}{32.4}
& 33.7\rlrCI{30.0}{37.4}
& \second{38.1}\rlrCI{34.2}{42.1}
& 9.1\rlrCI{7.1}{11.3}
& 22.4\rlrCI{19.3}{25.7}
& 36.1\rlrCI{32.3}{40.0}
& 14.2\rlrCI{11.4}{17.1}
& 27.2\rlrCI{24.0}{30.6}
& 21.6\rlrCI{18.2}{25.1} \\

\bottomrule
\end{tabular}%
}
\end{table*}

\subsection{RLR cumulative-context prompting Results}  \label{appx:rlr-cumulative-results}

In addition to the VMR results under cumulative-context prompting (Table~\ref{tab:vmr_all_results}), we report results on the RLR dataset in Table~\ref{tab:rlr_all_results}. Consistent with the VMR findings, \texttt{Claude} and \texttt{GPT} generally lead across all five tasks, although both models achieve lower ICD-10 final diagnosis accuracy on RLR than on VMR.
\begin{table*}[!h]
\centering
\scriptsize
\setlength{\tabcolsep}{2pt}
\renewcommand{\arraystretch}{1.00}
\providecommand{\rlrPooledCI}[2]{{\tiny\, [#1,#2]}}

\caption{
Results of cumulative-context prompting on RLR over all timesteps across five downstream tasks.
For each metric, the best result is in \textbf{bold} and the second best is
\protect\second{shaded}.
\llj{} denotes evaluation by an LLM judge.
All numbers are percentages, reported as mean [95\% CI].
RC: reasoning comprehensiveness; RTR: reasoning trace recall; RTP: reasoning trace precision; CCR: clinical concept recall.
}
\label{tab:rlr_all_results}

\resizebox{\textwidth}{!}{%
\begin{tabular}{@{}lccccccccccc@{}}
\toprule
\textbf{Metric}
& \openai \textbf{GPT}$^{\dagger}$
& \claude \textbf{Claude}
& \grok \textbf{Grok}
& \kimi \textbf{Kimi}
& \deepseek \textbf{DeepSeek}
& \meta \textbf{Llama}
& \qwen \textbf{Qwen9B}
& \qwen \textbf{Qwen27B}
& \lingshu \textbf{Lingshu}
& \textbf{Huatuo}
& \google \textbf{MedGemma} \\
\midrule

\multicolumn{12}{@{}l}{
    \textbf{\textsc{Task 1: Progressive Diagnostic Reasoning}}
} \\
\addlinespace[1pt]

Top-1 DDx Acc (ICD-10)
& \best{24.3}\rlrPooledCI{20.6}{28.2}
& \second{23.9}\rlrPooledCI{20.1}{27.9}
& 22.5\rlrPooledCI{19.1}{25.9}
& 22.1\rlrPooledCI{18.9}{25.3}
& 19.9\rlrPooledCI{16.5}{23.4}
& 16.1\rlrPooledCI{13.4}{18.9}
& 20.0\rlrPooledCI{17.1}{23.0}
& 22.0\rlrPooledCI{18.8}{25.4}
& 11.0\rlrPooledCI{8.9}{13.2}
& 17.5\rlrPooledCI{14.5}{20.7}
& 13.6\rlrPooledCI{11.2}{16.1} \\

Top-1 DDx Acc\llj
& \best{50.5}\rlrPooledCI{46.5}{54.5}
& \second{47.4}\rlrPooledCI{43.4}{51.6}
& 43.4\rlrPooledCI{39.7}{47.2}
& 42.6\rlrPooledCI{38.8}{46.6}
& 44.4\rlrPooledCI{40.9}{48.1}
& 33.8\rlrPooledCI{30.2}{37.6}
& 40.9\rlrPooledCI{37.1}{44.9}
& 42.3\rlrPooledCI{38.9}{45.9}
& 27.4\rlrPooledCI{23.9}{31.0}
& 37.0\rlrPooledCI{33.3}{40.8}
& 32.5\rlrPooledCI{28.8}{36.2} \\

Top-3 DDx Acc\llj
& \second{63.5}\rlrPooledCI{59.2}{67.6}
& \best{64.1}\rlrPooledCI{59.9}{68.4}
& 56.7\rlrPooledCI{52.4}{61.0}
& 58.0\rlrPooledCI{54.0}{62.1}
& 56.5\rlrPooledCI{52.4}{60.6}
& 47.0\rlrPooledCI{42.5}{51.5}
& 54.2\rlrPooledCI{49.5}{58.9}
& 55.8\rlrPooledCI{51.5}{60.1}
& 38.4\rlrPooledCI{34.3}{42.8}
& 46.4\rlrPooledCI{42.1}{50.8}
& 45.0\rlrPooledCI{40.5}{49.4} \\

Top-5 DDx Acc\llj
& \second{69.1}\rlrPooledCI{64.9}{73.2}
& \best{70.0}\rlrPooledCI{65.8}{74.2}
& 62.8\rlrPooledCI{58.5}{67.2}
& 64.4\rlrPooledCI{60.3}{68.5}
& 61.7\rlrPooledCI{57.7}{65.9}
& 54.2\rlrPooledCI{49.5}{58.9}
& 60.1\rlrPooledCI{55.5}{64.7}
& 62.8\rlrPooledCI{58.5}{67.1}
& 44.1\rlrPooledCI{39.8}{48.5}
& 51.0\rlrPooledCI{46.3}{55.8}
& 52.7\rlrPooledCI{48.1}{57.3} \\

CCR
& 25.8\rlrPooledCI{24.6}{27.0}
& \best{36.5}\rlrPooledCI{35.0}{37.9}
& 22.8\rlrPooledCI{21.8}{23.9}
& 26.0\rlrPooledCI{24.7}{27.2}
& \second{30.5}\rlrPooledCI{29.2}{31.9}
& 19.4\rlrPooledCI{18.3}{20.5}
& 23.0\rlrPooledCI{22.0}{24.1}
& 29.2\rlrPooledCI{28.1}{30.4}
& 20.3\rlrPooledCI{19.4}{21.3}
& 22.5\rlrPooledCI{21.5}{23.5}
& 27.1\rlrPooledCI{25.9}{28.3} \\

RTR \llj
& \second{59.5}\rlrPooledCI{57.7}{61.2}
& \best{75.8}\rlrPooledCI{73.6}{77.9}
& 50.1\rlrPooledCI{48.4}{51.8}
& 55.3\rlrPooledCI{53.4}{57.0}
& 56.9\rlrPooledCI{55.0}{58.8}
& 31.4\rlrPooledCI{29.9}{32.9}
& 49.2\rlrPooledCI{47.6}{50.8}
& 54.6\rlrPooledCI{53.0}{56.3}
& 32.6\rlrPooledCI{31.0}{34.2}
& 48.9\rlrPooledCI{47.1}{50.8}
& 42.7\rlrPooledCI{40.9}{44.5} \\

RTP\llj
& \best{55.5}\rlrPooledCI{53.7}{57.4}
& 50.6\rlrPooledCI{48.7}{52.4}
& \second{52.1}\rlrPooledCI{50.3}{54.0}
& 51.3\rlrPooledCI{49.4}{53.2}
& 49.8\rlrPooledCI{48.0}{51.6}
& 38.5\rlrPooledCI{36.6}{40.5}
& 46.6\rlrPooledCI{44.8}{48.5}
& 51.4\rlrPooledCI{49.5}{53.3}
& 37.5\rlrPooledCI{35.5}{39.6}
& 51.9\rlrPooledCI{49.7}{54.1}
& 43.1\rlrPooledCI{41.1}{45.1} \\

RC \llj
& 20.0\rlrPooledCI{18.6}{21.4}
& \best{33.1}\rlrPooledCI{31.3}{34.9}
& 15.7\rlrPooledCI{14.6}{16.9}
& 18.6\rlrPooledCI{17.4}{19.9}
& \second{20.1}\rlrPooledCI{18.7}{21.6}
& 4.0\rlrPooledCI{3.3}{4.6}
& 11.6\rlrPooledCI{10.6}{12.7}
& 18.6\rlrPooledCI{17.2}{20.1}
& 5.2\rlrPooledCI{4.5}{6.0}
& 13.2\rlrPooledCI{12.1}{14.4}
& 9.5\rlrPooledCI{8.4}{10.5} \\

\addlinespace[3pt]
\midrule
\multicolumn{12}{@{}l}{
    \textbf{\textsc{Task 2: Action Planning}}
} \\
\addlinespace[1pt]

Clinical concept recall
& \second{23.2}\rlrPooledCI{20.5}{25.9}
& \best{30.3}\rlrPooledCI{27.6}{33.1}
& 11.1\rlrPooledCI{9.3}{13.0}
& 13.2\rlrPooledCI{11.0}{15.4}
& 13.7\rlrPooledCI{11.7}{15.7}
& 10.1\rlrPooledCI{8.5}{11.8}
& 7.7\rlrPooledCI{6.1}{9.3}
& 15.8\rlrPooledCI{13.5}{18.2}
& 6.1\rlrPooledCI{4.7}{7.5}
& 12.2\rlrPooledCI{10.1}{14.3}
& 5.9\rlrPooledCI{4.6}{7.2} \\

Action recall\llj
& \second{56.7}\rlrPooledCI{53.9}{59.4}
& \best{69.9}\rlrPooledCI{67.5}{72.3}
& 31.0\rlrPooledCI{28.5}{33.5}
& 36.3\rlrPooledCI{33.6}{39.1}
& 38.6\rlrPooledCI{36.1}{41.2}
& 16.6\rlrPooledCI{14.7}{18.5}
& 26.4\rlrPooledCI{24.1}{28.7}
& 37.0\rlrPooledCI{34.4}{39.7}
& 11.9\rlrPooledCI{10.0}{13.9}
& 32.6\rlrPooledCI{30.0}{35.3}
& 11.0\rlrPooledCI{9.2}{12.9} \\

Action precision\llj
& \second{22.1}\rlrPooledCI{20.0}{24.3}
& 20.7\rlrPooledCI{18.1}{22.3}
& \best{25.9}\rlrPooledCI{23.9}{27.9}
& 19.1\rlrPooledCI{17.5}{20.8}
& 19.0\rlrPooledCI{17.5}{20.6}
& 7.7\rlrPooledCI{6.8}{8.6}
& 20.0\rlrPooledCI{18.1}{22.1}
& 18.7\rlrPooledCI{17.2}{20.4}
& 8.5\rlrPooledCI{7.1}{9.9}
& 16.7\rlrPooledCI{15.2}{18.3}
& 13.0\rlrPooledCI{11.0}{14.9} \\

\addlinespace[3pt]
\midrule
\multicolumn{12}{@{}l}{
    \textbf{\textsc{Task 3: Hypothesis Tracking}}
} \\
\addlinespace[1pt]

Added Hypothesis recall\llj
& \second{23.8}\rlrPooledCI{21.3}{26.2}
& \best{42.2}\rlrPooledCI{40.1}{44.2}
& 17.9\rlrPooledCI{16.3}{19.4}
& 18.2\rlrPooledCI{16.6}{19.8}
& 14.4\rlrPooledCI{13.0}{15.8}
& 13.4\rlrPooledCI{11.8}{15.1}
& 9.0\rlrPooledCI{7.8}{10.3}
& 13.3\rlrPooledCI{11.9}{14.7}
& 10.6\rlrPooledCI{9.2}{12.1}
& 19.9\rlrPooledCI{18.3}{21.6}
& 11.8\rlrPooledCI{10.2}{13.4} \\

Added hypothesis precision\llj
& \best{49.0}\rlrPooledCI{45.6}{52.5}
& 41.4\rlrPooledCI{39.5}{43.2}
& \second{46.3}\rlrPooledCI{43.5}{49.1}
& 45.1\rlrPooledCI{42.1}{48.1}
& 45.0\rlrPooledCI{42.2}{47.9}
& 32.9\rlrPooledCI{30.1}{35.8}
& 35.0\rlrPooledCI{32.1}{37.9}
& 43.2\rlrPooledCI{40.3}{46.1}
& 31.9\rlrPooledCI{29.1}{34.9}
& 36.3\rlrPooledCI{34.0}{38.7}
& 25.0\rlrPooledCI{22.4}{27.6} \\

Ruled-out hypothesis recall
& 58.8\rlrPooledCI{53.1}{64.4}
& 59.0\rlrPooledCI{55.1}{63.0}
& \best{69.7}\rlrPooledCI{65.9}{73.4}
& \second{69.6}\rlrPooledCI{66.1}{73.1}
& 63.3\rlrPooledCI{59.2}{67.3}
& 45.6\rlrPooledCI{41.7}{49.3}
& 69.4\rlrPooledCI{65.5}{73.3}
& 64.9\rlrPooledCI{61.0}{68.8}
& 33.3\rlrPooledCI{29.3}{37.3}
& 68.5\rlrPooledCI{65.0}{71.9}
& 27.9\rlrPooledCI{23.9}{32.0} \\

Ruled-out hypothesis precision
& \best{36.9}\rlrPooledCI{32.6}{41.1}
& 27.8\rlrPooledCI{24.7}{31.0}
& 21.7\rlrPooledCI{19.0}{24.5}
& 20.4\rlrPooledCI{17.9}{23.1}
& \second{28.9}\rlrPooledCI{25.8}{32.1}
& 14.9\rlrPooledCI{13.0}{17.0}
& 19.7\rlrPooledCI{17.2}{22.4}
& 24.9\rlrPooledCI{22.0}{28.0}
& 21.0\rlrPooledCI{18.3}{23.7}
& 17.1\rlrPooledCI{15.0}{19.3}
& 20.5\rlrPooledCI{17.7}{22.3} \\

\addlinespace[3pt]
\midrule
\multicolumn{12}{@{}l}{
    \textbf{\textsc{Task 4: Clinical Evidence and Reasoning Typing}}
} \\
\addlinespace[1pt]

Evidence type macro-F$_1$
& \best{66.5}\rlrPooledCI{64.8}{67.8}
& \second{66.3}\rlrPooledCI{64.4}{67.6}
& 65.3\rlrPooledCI{63.4}{66.6}
& 60.5\rlrPooledCI{58.6}{65.7}
& 59.4\rlrPooledCI{57.7}{65.4}
& 19.4\rlrPooledCI{18.7}{26.9}
& 59.1\rlrPooledCI{57.2}{60.5}
& 59.9\rlrPooledCI{58.2}{65.5}
& 52.6\rlrPooledCI{50.7}{54.0}
& 62.4\rlrPooledCI{60.6}{63.6}
& 21.1\rlrPooledCI{20.3}{29.4} \\

Step type macro-F$_1$
& \best{41.0}\rlrPooledCI{40.3}{50.8}
& 38.8\rlrPooledCI{38.3}{47.9}
& \second{38.9}\rlrPooledCI{38.2}{48.1}
& 35.3\rlrPooledCI{34.8}{47.2}
& 36.0\rlrPooledCI{35.4}{47.3}
& 13.5\rlrPooledCI{13.0}{14.6}
& 35.1\rlrPooledCI{34.6}{46.1}
& 32.7\rlrPooledCI{32.1}{38.5}
& 16.4\rlrPooledCI{15.9}{17.7}
& 33.0\rlrPooledCI{32.3}{37.2}
& 9.1\rlrPooledCI{8.8}{10.5} \\

Reasoning attributes macro-F$_1$
& \best{44.2}\rlrPooledCI{43.7}{49.1}
& 41.8\rlrPooledCI{41.4}{46.3}
& \second{43.7}\rlrPooledCI{43.2}{48.6}
& 38.5\rlrPooledCI{38.0}{42.6}
& 37.4\rlrPooledCI{36.8}{42.1}
& 11.4\rlrPooledCI{10.4}{12.8}
& 31.9\rlrPooledCI{31.4}{36.6}
& 36.6\rlrPooledCI{36.0}{41.0}
& 9.5\rlrPooledCI{8.6}{10.9}
& 29.1\rlrPooledCI{28.8}{33.3}
& 4.3\rlrPooledCI{3.1}{5.7} \\

\addlinespace[3pt]
\midrule
\multicolumn{12}{@{}l}{
    \textbf{\textsc{Task 5: Evidence--Hypothesis Relation Prediction}}
} \\
\addlinespace[1pt]

Relation macro-F$_1$
& \second{87.4}\rlrPooledCI{85.9}{88.8}
& \best{88.2}\rlrPooledCI{86.9}{89.5}
& 58.4\rlrPooledCI{57.5}{59.4}
& 57.3\rlrPooledCI{56.4}{58.3}
& 43.0\rlrPooledCI{42.4}{58.0}
& 64.3\rlrPooledCI{62.0}{66.5}
& 85.5\rlrPooledCI{84.1}{86.9}
& 86.3\rlrPooledCI{84.8}{87.7}
& 67.1\rlrPooledCI{65.0}{69.1}
& 81.9\rlrPooledCI{80.3}{83.5}
& 32.4\rlrPooledCI{31.4}{66.0} \\

\bottomrule
\end{tabular}%
}
\end{table*}

\subsection{Timestep-wise Performance} \label{appx:timestamp-trajectories}

\begin{figure}[!h]
    \centering
    \includegraphics[width=\linewidth]{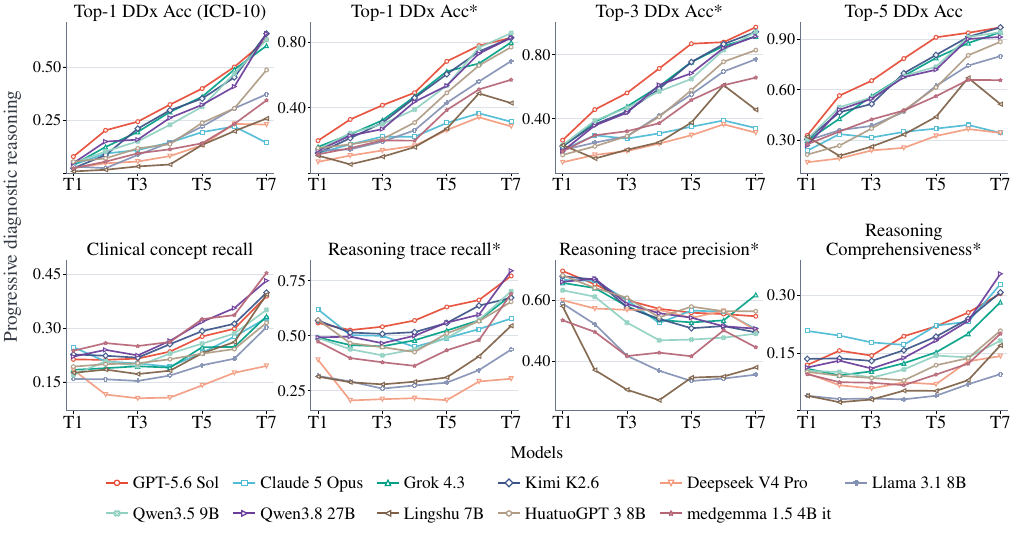}
    \caption{Per-timestep performance trajectories for all LLMs on progressive diagnostic reasoning task. Along the bottom, T1 to T7 represents the timestep points in the case where new information arrives. Y-axis represents the averaged score of each metric. DDx: Differential diagnosis; *: LLM judge.}
    \label{fig:progressive_trajectories}
\end{figure}

As shown in Figure~\ref{fig:progressive_trajectories}, we report timestep-wise trajectories over 11 LLMs on progressive diagnostic reasoning task. 

\begin{table*}[t]
\centering
\scriptsize
\setlength{\tabcolsep}{2.8pt}
\renewcommand{\arraystretch}{1.00}
\caption{Longitudinal task results before final diagnosis disclosure. Keep only timesteps before the first true \texttt{case\_include\_final\_dx} flag in each case. \llj{} denotes evaluation by an LLM judge. All scores are percentages, reported as means across three random seeds, with sample standard deviations shown as subscripts.}
\label{tab:vmr_pre_disclosure}
\resizebox{\textwidth}{!}{%
\begin{tabular}{@{}lccccccccccc@{}}
\toprule
\textbf{Metric} & \openai \textbf{GPT} & \claude \textbf{Claude} & \grok \textbf{Grok} & \kimi \textbf{Kimi} & \deepseek \textbf{DeepSeek} & \meta \textbf{Llama} & \qwen \textbf{Qwen9B} & \qwen \textbf{Qwen27B} & \lingshu \textbf{Lingshu} & \textbf{Huatuo} & \google \textbf{MedGemma} \\
\midrule
\multicolumn{12}{@{}l}{\textbf{\textsc{Task 1: Progressive Diagnostic Reasoning}}} \\
\addlinespace[1pt]
Top-1 DDx Acc (ICD-10)
& \best{19.9}\sd{1.6}
& 16.9\sd{5.4}
& \second{18.4}\sd{1.9}
& 18.3\sd{1.4}
& 14.4\sd{4.1}
& 6.6\sd{2.1}
& 14.5\sd{1.7}
& 15.1\sd{1.0}
& 3.0\sd{0.8}
& 9.7\sd{0.3}
& 5.7\sd{0.9} \\

Top-1 DDx Acc\llj
& \second{36.1}\sd{2.5}
& \best{37.7}\sd{3.0}
& 34.8\sd{2.9}
& 34.9\sd{3.2}
& 29.5\sd{2.7}
& 19.1\sd{3.2}
& 30.4\sd{0.8}
& 30.2\sd{2.1}
& 13.8\sd{2.6}
& 22.7\sd{1.8}
& 18.3\sd{2.0} \\

Top-3 DDx Acc\llj
& \second{51.0}\sd{3.8}
& \best{54.4}\sd{8.5}
& 49.1\sd{2.4}
& 50.2\sd{4.0}
& 41.5\sd{4.6}
& 32.5\sd{2.6}
& 44.7\sd{0.5}
& 45.2\sd{2.4}
& 24.0\sd{1.6}
& 32.1\sd{1.9}
& 33.3\sd{2.3} \\

Top-5 DDx Acc\llj
& \second{58.2}\sd{4.8}
& \best{63.1}\sd{1.2}
& 56.0\sd{2.4}
& 57.3\sd{3.5}
& 46.8\sd{1.6}
& 40.0\sd{2.2}
& 53.1\sd{1.3}
& 52.6\sd{0.4}
& 31.2\sd{1.7}
& 37.1\sd{2.1}
& 41.6\sd{3.1} \\

Clinical concept recall
& 20.8\sd{1.4}
& \best{28.9}\sd{1.4}
& 18.8\sd{1.0}
& 23.3\sd{2.2}
& \second{24.7}\sd{3.3}
& 15.5\sd{0.8}
& 19.8\sd{0.4}
& 24.1\sd{1.2}
& 17.3\sd{3.1}
& 19.8\sd{0.5}
& 21.2\sd{1.3} \\

Reasoning trace recall\llj
& 51.5\sd{4.1}
& \best{66.5}\sd{4.7}
& 46.9\sd{2.2}
& \second{52.9}\sd{1.4}
& 44.8\sd{1.8}
& 27.5\sd{0.7}
& 45.4\sd{0.8}
& 49.2\sd{1.4}
& 29.7\sd{0.6}
& 46.5\sd{2.8}
& 38.8\sd{1.3} \\

Reasoning trace precision\llj
& 56.2\sd{2.1}
& 54.2\sd{2.5}
& \second{57.3}\sd{0.8}
& \best{58.6}\sd{0.7}
& 45.5\sd{2.4}
& 40.8\sd{0.9}
& 50.7\sd{2.2}
& 56.7\sd{0.6}
& 41.4\sd{1.0}
& 55.9\sd{2.5}
& 48.7\sd{1.2} \\

Reasoning comprehensiveness\llj
& 14.0\sd{1.3}
& \best{25.4}\sd{2.6}
& 11.0\sd{1.3}
& \second{14.6}\sd{0.8}
& 13.2\sd{4.9}
& 2.7\sd{2.2}
& 9.4\sd{0.4}
& 12.8\sd{2.6}
& 3.2\sd{0.1}
& 10.0\sd{1.3}
& 7.2\sd{0.5} \\

\midrule
\multicolumn{12}{@{}l}{\textbf{\textsc{Task 2: Action Planning}}} \\
\addlinespace[1pt]
Clinical concept recall
& \second{20.1}\sd{0.7}
& \best{24.1}\sd{1.3}
& 7.2\sd{0.1}
& 9.7\sd{0.7}
& 9.3\sd{1.5}
& 8.2\sd{0.6}
& 5.3\sd{0.5}
& 10.0\sd{0.4}
& 4.0\sd{0.1}
& 11.5\sd{1.4}
& 2.9\sd{1.6} \\

Action recall\llj
& \second{51.4}\sd{1.0}
& \best{64.9}\sd{1.9}
& 26.2\sd{0.6}
& 32.6\sd{0.9}
& 37.1\sd{2.5}
& 14.5\sd{0.4}
& 25.5\sd{1.1}
& 33.9\sd{1.9}
& 11.6\sd{0.3}
& 30.3\sd{1.1}
& 8.3\sd{4.0} \\

Action precision\llj
& 17.3\sd{1.2}
& 19.5\sd{1.0}
& \best{23.3}\sd{0.9}
& \second{21.9}\sd{0.8}
& 15.8\sd{1.2}
& 9.9\sd{0.9}
& 19.1\sd{0.9}
& 20.4\sd{1.1}
& 10.3\sd{1.2}
& 18.3\sd{0.8}
& 11.6\sd{3.4} \\

\midrule
\multicolumn{12}{@{}l}{\textbf{\textsc{Task 3: Hypothesis Tracking}}} \\
\addlinespace[1pt]
Added hypothesis recall\llj
& \second{17.7}\sd{2.6}
& \best{32.5}\sd{1.5}
& 13.4\sd{0.8}
& 14.9\sd{0.5}
& 9.1\sd{2.2}
& 9.5\sd{0.5}
& 7.9\sd{1.4}
& 10.3\sd{1.0}
& 5.6\sd{2.6}
& 14.4\sd{1.3}
& 6.5\sd{0.7} \\

Added hypothesis precision\llj
& 31.0\sd{3.0}
& \second{40.5}\sd{1.4}
& \best{41.8}\sd{1.1}
& 40.2\sd{0.7}
& 31.2\sd{2.7}
& 29.7\sd{1.3}
& 31.5\sd{2.4}
& 36.6\sd{0.4}
& 22.4\sd{1.0}
& 28.1\sd{3.2}
& 20.5\sd{2.9} \\

Ruled-out hypothesis recall
& 53.4\sd{3.7}
& 52.0\sd{5.7}
& 60.4\sd{5.3}
& \best{65.5}\sd{3.4}
& 42.9\sd{2.9}
& 30.3\sd{1.6}
& 60.9\sd{5.1}
& 54.2\sd{3.4}
& 30.8\sd{4.3}
& \second{61.5}\sd{3.1}
& 27.0\sd{4.6} \\

Ruled-out hypothesis precision
& \best{23.2}\sd{2.8}
& 15.5\sd{3.0}
& 12.0\sd{2.8}
& 13.4\sd{2.4}
& 16.3\sd{2.1}
& 13.6\sd{1.4}
& 13.1\sd{3.6}
& 16.0\sd{2.5}
& \second{20.6}\sd{3.3}
& 9.0\sd{2.7}
& 10.1\sd{4.1} \\

\bottomrule
\end{tabular}%
}
\end{table*}
\subsection{Performance Before Final Diagnosis Disclosure} \label{appx:before_disclosure}

Table~\ref{tab:vmr_pre_disclosure} reports performance on Tasks 1--3 using only timesteps before the first flagged disclosure of the final diagnosis. We exclude the disclosure timestep and all subsequent timesteps because cumulative-context inputs retain previously revealed information. Across 1,464 VMR cases, 64 (4.4\%) first have \texttt{case\_include\_final\_dx=True} before the last timestep. Compared with the all-timestep results in Table~\ref{tab:vmr_all_results}, \texttt{Claude}'s top-1 and top-5 diagnostic accuracies are lower (37.7\% vs.\ 54.1\% and 63.1\% vs.\ 76.7\%, respectively). However, \texttt{Claude} ranks the highest accuracy across all three LLJ-based diagnostic criteria, with the highest reasoning trace recall (66.5\%), action recall (64.9\%), and added hypothesis recall (32.5\%). It also achieves the highest clinical appropriateness (79.8\%), while \texttt{GPT} leads in reasoning efficiency (70.9\%), highlighting complementary strengths in reasoning quality before diagnosis disclosure.

\subsection{Supervised Fine-tuning Results} \label{appx:sft-results-tables}
As we reported in Sec.~\ref{sec:experiments}, the supervised fine-tuning is performed under one random seed of VMR data over cumulative-context prompting setting on both \texttt{Llama} and \texttt{Qwen9B} models. As shown in Table~\ref{tab:vmr_sft_pooled}, we report the complete evaluation metrics over all five tasks over all timestep setting.

\providecommand{\sftCI}[3]{#1{\tiny\, [#2,\,#3]}}

\begin{table*}[!h]
\centering
\footnotesize
\setlength{\tabcolsep}{3.5pt}
\renewcommand{\arraystretch}{1.06}
\caption{
Cumulative context prompting results of supervised fine-tuning (SFT) on VMR
over all timesteps (one seed). Each cell reports percentage mean [95\% CI].
\llj{} indicates evaluation by an LLM judge.
}
\label{tab:vmr_sft_pooled}

\begin{tabular}{@{}lcccc@{}}

\toprule

& \multicolumn{2}{c}{\textbf{Llama}}
& \multicolumn{2}{c}{\textbf{Qwen9B}} \\

\cmidrule(lr){2-3}
\cmidrule(l){4-5}

\textbf{Metric}
& \textbf{Zero-shot}
& \textbf{SFT}
& \textbf{Zero-shot}
& \textbf{SFT} \\

\midrule


\multicolumn{5}{@{}l}{
    \textbf{A. Pooled timestamps (all timesteps)}
} \\

\addlinespace[3pt]


\multicolumn{5}{@{}l}{
    \textit{Task 1: Progressive Diagnostic Reasoning}
} \\

\addlinespace[1pt]

Top-1 DDx Acc (ICD-10)
& \sftCI{\textbf{13.4}}{10.6}{16.4}
& \sftCI{11.3}{8.9}{13.9}
& \sftCI{\textbf{22.7}}{18.8}{26.8}
& \sftCI{17.4}{14.6}{20.4} \\

Top-1 DDx Acc\llj
& \sftCI{\textbf{29.1}}{25.1}{33.3}
& \sftCI{28.9}{25.3}{32.6}
& \sftCI{\textbf{40.6}}{36.1}{44.7}
& \sftCI{37.4}{32.1}{40.7} \\

Top-3 DDx Acc\llj
& \sftCI{40.7}{36.3}{45.2}
& \sftCI{\textbf{44.5}}{39.9}{49.0}
& \sftCI{53.2}{48.3}{58.1}
& \sftCI{\textbf{54.6}}{49.8}{59.4} \\

Top-5 DDx Acc\llj
& \sftCI{48.2}{43.3}{53.2}
& \sftCI{\textbf{52.5}}{47.7}{57.4}
& \sftCI{61.7}{56.9}{66.4}
& \sftCI{\textbf{64.5}}{50.8}{67.8} \\

Clinical concept recall
& \sftCI{18.1}{16.9}{19.2}
& \sftCI{\textbf{24.3}}{23.2}{25.4}
& \sftCI{22.7}{21.7}{23.7}
& \sftCI{\textbf{24.8}}{21.3}{26.0} \\

Reasoning trace recall\llj
& \sftCI{30.4}{28.8}{32.0}
& \sftCI{\textbf{42.7}}{40.8}{44.7}
& \sftCI{48.5}{46.9}{50.1}
& \sftCI{\textbf{52.2}}{47.0}{56.1} \\

Reasoning trace precision\llj
& \sftCI{41.7}{37.8}{46.0}
& \sftCI{\textbf{49.4}}{47.1}{51.9}
& \sftCI{52.7}{50.4}{54.7}
& \sftCI{\textbf{54.5}}{49.3}{58.2} \\

Reasoning comprehensiveness\llj
& \sftCI{4.2}{3.5}{5.0}
& \sftCI{\textbf{8.3}}{7.2}{9.4}
& \sftCI{11.8}{10.8}{12.8}
& \sftCI{\textbf{12.6}}{8.4}{14.0} \\


\addlinespace[3pt]

\multicolumn{5}{@{}l}{
    \textit{Task 2: Action Planning}
} \\

\addlinespace[1pt]

Clinical concept recall
& \sftCI{9.2}{7.3}{11.3}
& \sftCI{\textbf{12.5}}{10.3}{14.8}
& \sftCI{6.3}{4.7}{8.1}
& \sftCI{\textbf{9.3}}{7.7}{11.1} \\

Action recall\llj
& \sftCI{16.6}{14.3}{18.9}
& \sftCI{\textbf{20.8}}{18.4}{23.3}
& \sftCI{\textbf{27.5}}{24.7}{30.4}
& \sftCI{19.8}{17.4}{22.4} \\

Action precision\llj
& \sftCI{13.3}{11.2}{15.5}
& \sftCI{\textbf{18.5}}{16.0}{21.7}
& \sftCI{20.5}{17.8}{22.9}
& \sftCI{\textbf{21.7}}{19.5}{24.0} \\


\addlinespace[3pt]

\multicolumn{5}{@{}l}{
    \textit{Task 3: Hypothesis Tracking}
} \\

\addlinespace[1pt]

Added-hypothesis recall\llj
& \sftCI{13.3}{11.7}{15.0}
& \sftCI{\textbf{28.6}}{26.8}{30.5}
& \sftCI{10.1}{8.8}{11.5}
& \sftCI{\textbf{21.2}}{19.5}{22.9} \\

Added-hypothesis precision\llj
& \sftCI{34.5}{31.3}{38.1}
& \sftCI{\textbf{38.8}}{34.6}{42.5}
& \sftCI{33.9}{31.1}{35.8}
& \sftCI{\textbf{40.4}}{38.7}{42.4} \\

Ruled-out-hypothesis recall
& \sftCI{30.8}{27.8}{34.7}
& \sftCI{\textbf{37.3}}{33.3}{41.4}
& \sftCI{\textbf{55.8}}{50.7}{60.8}
& \sftCI{46.7}{42.2}{51.3} \\

Ruled-out-hypothesis precision
& \sftCI{20.4}{17.9}{23.4}
& \sftCI{\textbf{22.3}}{19.5}{25.9}
& \sftCI{\textbf{18.2}}{16.6}{20.3}
& \sftCI{21.0}{19.3}{23.8} \\


\addlinespace[3pt]

\multicolumn{5}{@{}l}{
    \textit{Task 4: Clinical Evidence and Reasoning Typing}
} \\

\addlinespace[1pt]

Evidence type macro-F1
& \sftCI{16.0}{14.1}{22.6}
& \sftCI{\textbf{62.2}}{61.4}{74.0}
& \sftCI{58.4}{57.2}{59.6}
& \sftCI{\textbf{66.8}}{62.0}{71.0} \\

Step type macro-F1
& \sftCI{13.6}{13.1}{15.6}
& \sftCI{\textbf{36.9}}{36.2}{45.1}
& \sftCI{33.1}{32.7}{43.4}
& \sftCI{\textbf{46.6}}{40.5}{54.7} \\

Reasoning attributes macro-F1
& \sftCI{6.8}{4.6}{9.4}
& \sftCI{\textbf{30.3}}{27.4}{37.0}
& \sftCI{29.9}{29.6}{36.5}
& \sftCI{\textbf{30.6}}{30.3}{37.3} \\


\addlinespace[3pt]

\multicolumn{5}{@{}l}{
    \textit{Task 5: Evidence--hypothesis Relation Prediction}
} \\

\addlinespace[1pt]

Relation macro-F1
& \sftCI{\textbf{64.4}}{62.4}{66.3}
& \sftCI{52.8}{51.6}{80.6}
& \sftCI{\textbf{84.8}}{83.0}{86.4}
& \sftCI{52.5}{51.4}{80.0} \\

\bottomrule

\end{tabular}%

\end{table*}

\begin{table}[!h]
\centering
\caption{LLM-judge validation against a physician on 44 randomly sampled VMR cases. All values are percentages.}
\label{tab:llj-validation}
\footnotesize
\setlength{\tabcolsep}{3.5pt}
\renewcommand{\arraystretch}{1.06}

\begin{tabular*}{\columnwidth}{@{\extracolsep{\fill}}lrrr@{}}
\toprule
& \multicolumn{3}{c@{}}{\textbf{Mean score}} \\
\cmidrule(l){2-4}
\textbf{Metric}
& \textbf{GPT-5.6 Luna}
& \textbf{Claude Sonnet 5}
& \textbf{Physician} \\
\midrule

Reasoning comprehensiveness
& 13.4
& 10.7
& 14.0 \\

Reasoning trace recall
& 63.7
& 54.9
& 68.4 \\

Reasoning trace precision
& 61.2
& 55.0
& 79.6 \\

\addlinespace[2pt]

Top-1 DDx
& 72.7
& 72.7
& 81.8 \\

Top-3 DDx
& 81.8
& 81.8
& 100.0 \\

Top-5 DDx
& 100.0
& 100.0
& 100.0 \\

\addlinespace[2pt]

Action recall
& 29.5
& 29.5
& 31.4 \\

Action precision
& 18.9
& 20.2
& 25.3 \\

\midrule

& \multicolumn{3}{c@{}}{\textbf{Pairwise agreement}} \\
\cmidrule(l){2-4}
\textbf{Metric}
& \textbf{GPT--Claude}
& \textbf{GPT--Physician}
& \textbf{Claude--Physician} \\
\midrule

Reasoning comprehensiveness
& 95.2
& 90.4
& 88.0 \\

Reasoning trace recall
& 86.2
& 76.9
& 75.4 \\

Reasoning trace precision
& 87.0
& 77.8
& 79.2 \\

\addlinespace[2pt]

Top-1 DDx
& 100.0
& 90.9
& 90.9 \\

Top-3 DDx
& 100.0
& 81.8
& 81.8 \\

Top-5 DDx
& 100.0
& 100.0
& 100.0 \\

\addlinespace[2pt]

Action recall
& 100.0
& 97.6
& 97.6 \\

Action precision
& 98.3
& 93.1
& 94.8 \\

\bottomrule
\end{tabular*}

\vspace{2pt}
\begin{minipage}{\columnwidth}
\end{minipage}
\end{table}

\subsection{LLM-as-a-Judge Validation}
\label{appx:llj-validation}

On 44 randomly sampled VMR cases, one physician independently scored outputs evaluated by both LLM judges. Each judge agreed with the physician on 97.6\% of action-recall decisions and 90.9\% of top-1 diagnosis decisions (Table~\ref{tab:llj-validation}). Agreement was lower for reasoning-trace recall (75.4--76.9\%) than for reasoning comprehensiveness (88.0--90.4\%). The physician assigned equal or higher mean scores across all reported metrics; for example, both judges obtained a mean top-3 diagnosis score of 81.8\%, compared with 100.0\% from the physician. These results suggest that the LLM judges are generally conservative and align well with the physician on diagnosis and action evaluation, while reasoning coverage remains more evaluator-sensitive. Because the comparison uses a single physician, we interpret it as a calibration check rather than a definitive estimate of inter-rater reliability.

\section{Case Study} \label{appx:case-study}

As shown in Table~\ref{tab:case_study}, we randomly select a VMR case with expert clinical discussion and \texttt{Claude} model's generation.
\definecolor{cBand}{HTML}{3C6FB0} 
\definecolor{cEvBg}{HTML}{E6EFF8} 
\definecolor{cKeyBg}{HTML}{FFDCA8}  
\definecolor{cHypBg}{HTML}{EBE0F6} 
\definecolor{cOkBg}{HTML}{C9EBD5}  
\definecolor{cSup}{HTML}{146B39}   
\definecolor{cRef}{HTML}{B3261E}   
\definecolor{cStep}{HTML}{6A4C9C}  
\definecolor{cAct}{HTML}{0E6E78}   
\definecolor{cTag}{HTML}{8C8C8C}   

\newcommand{\chip}[2]{{\setlength{\fboxsep}{1.6pt}\colorbox{#1}{\strut#2}}}
\newcommand{\evidence}[1]{\chip{cEvBg}{#1}}
\newcommand{\key}[1]{\chip{cKeyBg}{#1}}
\newcommand{\hyp}[1]{\chip{cHypBg}{#1}}
\newcommand{\ok}[1]{\chip{cOkBg}{#1}}      
\newcommand{\dxb}[1]{\chip{cOkBg}{\textcolor{cSup}{\bfseries #1}}}
\newcommand{\ty}[1]{\raisebox{0.55ex}{\textcolor{cTag}{\tiny\textsf{#1}}}}
\newcommand{\stp}[1]{\textcolor{cStep}{\tiny\textsf{\textbf{[#1]}}}}
\newcommand{\act}[1]{\textcolor{cAct}{\tiny\textsf{\textbf{[#1]}}}}
\newcommand{\lab}[1]{{\scriptsize\textsf{#1}}}

\newcommand{\cmm}{\textcolor{cSup}{$\boldsymbol{\checkmark}$}}
\newcommand{\xm}{\textcolor{cRef}{$\boldsymbol{\times}$}}
\newcommand{\supto}{\,\textcolor{cSup}{$\xrightarrow{\text{\tiny\textsf{supports}}}$}\,}
\newcommand{\refto}{\,\textcolor{cRef}{$\xrightarrow{\text{\tiny\textsf{refutes}}}$}\,}
\newcommand{\lcrstrike}[1]{\leavevmode\sbox0{#1}\rlap{\usebox0}\rule[0.42ex]{\wd0}{0.45pt}}
\newcommand{\hadd}[1]{\textcolor{cSup}{$\boldsymbol{+}$\,#1}}
\newcommand{\hdrop}[1]{\textcolor{cRef}{$\boldsymbol{-}$\,\lcrstrike{#1}}}
\newcommand{\hkeep}[1]{\textcolor{black!50}{$\boldsymbol{=}$\,#1}}
\newcommand{\tsb}[1]{{\setlength{\fboxsep}{2.5pt}\colorbox{cBand}{\textcolor{white}{\bfseries\footnotesize$t_{#1}$}}}}

\newcolumntype{L}[1]{>{\raggedright\arraybackslash}p{#1}}
\newcommand{\tsep}{\midrule[0.02em]}

\begin{table}[!h]
\centering
\scriptsize
\setlength{\tabcolsep}{2.5pt}
\renewcommand{\arraystretch}{1.05}
\caption{A case study of \benchmark (VMR test split). \ok{Light green} marks content aligned with the reference. Evidence types: demo: demographic, sym: clinical symptom, hist: patient history, pex: physical evaluation, lab: laboratory testing, dx-test: diagnostic testing.}
\label{tab:case_study}
\par\vspace{1pt}
\noindent{\setlength{\fboxsep}{2.5pt}\colorbox{black!4}{%
\begin{minipage}{\dimexpr\linewidth-5pt\relax}\centering\tiny
\key{key evidence}\, \evidence{evidence}\, \hyp{hypothesis}\, \ok{aligned with reference}\;
\hadd{added}\, \hdrop{dropped}\; \stp{reasoning step type}\, \act{action}
\end{minipage}}}
\par\vspace{2pt}

\noindent\begin{tabular}{@{}L{0.310\linewidth}L{0.335\linewidth}L{0.335\linewidth}@{}}
\toprule
\textbf{Case presentation revealed at $t$} & \textbf{Reference (expert discussion)} & \textbf{Model prediction (\texttt{Claude Opus 5})}\\
\midrule

\tsb{1} A \evidence{78-year-old female}\ty{demo} presented with \evidence{weakness}\ty{sym}\ldots{} There was 7 kg of \key{unintentional weight loss}\ty{sym} over 4 weeks, with \key{episodes of subjective fever}\ty{sym}. &
\stp{problem representation} ``Weight loss over several weeks with subjective fevers\ldots{} suggests chronic infection\ldots{} or a malignancy.''\newline
\key{weight loss}$+$\key{fever} \supto \hyp{chronic infection}, \hyp{subacute bacterial endocarditis} \ldots{}\newline
Hypothesis: \hadd{chronic infection, subacute bacterial endocarditis} &
Clinical reasoning: ``\ok{Chronic/subacute infection} remains a key competing hypothesis'' \cmm{}; ``night-sweat-equivalent symptoms'' \xm{} (not reported).\newline
Relation: \key{weight loss}$+$\key{fever} \supto \hyp{chronic infection}, \hyp{subacute bacterial endocarditis} \cmm{}\newline
Hypothesis: Non-Hodgkin lymphoma \xm{}\\
\tsep

\tsb{2} Past medical history included \key{anemia under investigation}\ty{hist}, \evidence{diabetes}\ty{hist}, Alzheimer's disease, \evidence{previous ischemic stroke}\ty{hist}\ldots{} \evidence{alcohol use unknown}\ty{hist}\ldots{} &
\stp{hypothesis generation} ``Anemia could be a paraphenomenon of another inflammatory process, a bone marrow process, or many other causes.''\newline
\key{anemia under investigation} \supto \hyp{bone marrow process}, \hyp{inflammatory process}, \hyp{malignancy}\newline
Hypothesis: \hadd{bone marrow process, urinary catheter infection, aspiration, sacral decubitus ulcer} \ldots&
Clinial reasoning: ``\ldots anemia antedating the current illness raises the possibility of \ok{a primary bone marrow disorder} \ldots'' \cmm{}; Hypothesis:  \ok{aspiration, sacral decubitus ulcer}, amiodarone-induced thyroid dysfunction \xm{} (no exposure reported). \newline
Evidence typing: \evidence{alcohol use unknown} $\rightarrow$ other \xm{} \newline
Hypothesis: urinary catheter infection, aspiration, sacral decubitus ulcer \ldots \cmm{}\\
\tsep

\tsb{3} Vital signs were\ldots{} oxygen saturation \evidence{90\% on room air}\ty{pex}, temperature \evidence{38 degrees Celsius}\ty{pex}\ldots{} Cardiac examination showed\ldots{} a \key{diastolic murmur}\ty{pex} in the apical area, intensity 2/6. &
\stp{hypothesis generation} ``A murmur in the apical area sounds like mitral valve involvement, one of the more frequently involved valves for bacterial endocarditis.''\newline
\act{laboratory testing} ``blood cultures before giving antibiotics; look for splinter hemorrhages, Osler's nodes; getting a chest X-ray \ldots''\newline
\key{diastolic murmur} \supto \hyp{mitral stenosis}\newline
Hypothesis: \hadd{mitral stenosis}; \hdrop{active rheumatic fever} &
Clinical reasoning: fever/murmur ``is highly suggestive of \ok{subacute infective endocarditis}'' \cmm{}; ``iron-deficiency-pattern anemia'' \xm{} (not established at $t_3$).\newline
Actions: \ok{all recovered} \cmm{} --- among 19 proposed\newline
Hypothesis: \ok{mitral stenosis}, keep active rheumatic fever \xm{}\\
\tsep

\tsb{4} Laboratory studies showed \key{hemoglobin 6.6}\ty{lab}\ldots{} \key{WBC 18,000}\ty{lab} with \key{7\% neutrophil}\ty{lab} and \key{8\% basophil}\ty{lab}\ldots{} \evidence{CRP 70}\ty{lab}, \evidence{lactate 5.2}\ty{lab}. &
\stp{hypothesis evaluation} ``Strong support for endocarditis\ldots{} and now a neutrophilia, but the basophilia may be a hidden clue that this is not endocarditis at all.''\newline
\key{7\% neutrophil} \supto \hyp{endocarditis}\newline
\key{8\% basophil} \supto \hyp{CML}\newline
\key{Hb 6.6}$+$\key{WBC 18k} \supto \hyp{anemia of chronic disease}\newline
\act{laboratory testing} ``get a smear''\newline
Hypothesis: \hadd{anemia of chronic disease, CML (basophilia)}. &
Clinical reasoning: basophilia ``raises concern for a myeloproliferative neoplasm\ldots'' \cmm{} \newline
\key{7\% neutrophil} \refto \hyp{endocarditis} \xm{} \emph{``absence of the neutrophilic leukocytosis typically seen with bacterial''}\newline
\key{Hb 6.6}$+$\key{WBC 18k} \refto \hyp{anemia of chronic disease} \xm\newline
Actions \ok{``repeat\ldots{} blood smear''} \cmm{} among 13\newline
Hypothesis: \ok{CML}; fail to add anemia of chronic disease \xm{}\\
\tsep

\tsb{5} \ldots{} Echocardiography showed \key{aortic valve vegetation}\ty{dx-test}. Blood culture was \key{positive for Enterococcus sp}\ty{lab}. &
\stp{diagnostic confirmation} ``Aortic valve vegetation\ldots{} plus blood culture positive for Enterococcus sp establishes enterococcal endocarditis.''\newline
\key{vegetation}$+$\key{Enterococcus} \supto \hyp{enterococcal endocarditis}\quad\refto \hyp{mitral stenosis}\newline
Hypothesis: \hdrop{AI (aortic insufficiency)\ldots}\newline
Final diagnosis: \emph{infectious endocarditis} due to \emph{Enterococcus} sp &
Clinical reasoning: vegetation plus positive culture, ``\ok{establishing a definite diagnosis} of \ok{infective endocarditis}'' \cmm{}.\newline
Relation: \ok{6/6 labels aligned} \cmm{}.\newline
Final diagnosis: \dxb{enterococcal} (likely \emph{E.~faecalis}) native \dxb{aortic valve infective endocarditis} with sepsis \cmm{} (core diagnosis aligned)\newline
Hypothesis: fail to rule out aortic insufficiency \xm{}\\
\bottomrule
\end{tabular}
\end{table}

\clearpage

\section{Prompt Templates} \label{appx:prompts}

\subsection{Downstream Tasks Prompts} \label{appx:downstream-tasks-prompt}

\paragraph{Task 1: Progressive Diagnostic Reasoning}

\begin{tcolorbox}[
  breakable,
  title={Prompt 1: Progressive Diagnostic Reasoning},
  colback=gray!10,
  colframe=black!60,
  fonttitle=\bfseries
]
\refstepcounter{promptbox}\label{prompt:progressive}
\begin{Verbatim}[breaklines, fontsize=\small]
Clinical information is revealed sequentially over time. Use only the information available through the current timestep, as a clinician would when reasoning through an unfolding case.

You will be given the case id, the current timestep, and all patient's case presentations available up to that timestep. Provide the following together in one JSON object:

1. reasoning_traces: a list of professional and comprehensive clinical reasoning statements that are justified by the available information. Each statement should stand alone.
2. ddx: the diagnoses or diagnostic hypotheses that remain plausible at this point, ordered from most to least probable, giving the most likely 5 differential diagnoses.
3. final_dx: the single most likely final diagnosis. The final diagnosis must be identical to the first entry in the ddx list (the most probable diagnosis).

Case id: {case_id}

Current timestep: {timestep}

Available case presentation through the current timestep: {context}

Output schema:
{"reasoning_traces":["professional and comprehensive clinical reasoning statement", "..."],
"ddx":["diagnosis 1 (equal to final_dx)", "diagnosis 2", ..., "diagnosis 5"],
"final_dx":"the most likely final diagnosis"
}
Return only valid JSON matching this schema. Do not include markdown, commentary, or explanatory text outside the JSON.
\end{Verbatim}
\end{tcolorbox}

\paragraph{Task 2: Action planning} 

\begin{tcolorbox}[
  breakable,
  title={Prompt 2: Action Planning},
  colback=gray!10,
  colframe=black!60,
  fonttitle=\bfseries
]
\refstepcounter{promptbox}\label{prompt:action}
\begin{Verbatim}[breaklines, fontsize=\small]
Clinical workup proceeds by choosing useful next actions based on the information available at the current point in the case.
 
You will be given the case id, the current timestep, and all patient's case presentations available up to that timestep. Recommend the next useful diagnostic, monitoring, consult, or management actions. For each recommended action, return the action type, the action atom (the specific action to take), and the reason for recommending it. Use an empty actions list if no action is needed or if the presentation does not justify a specific next action.
 
Allowed action types: {allowed_types}
 
Case id: {case_id}

Current timestep: {timestep}
 
Available case presentation through the current timestep: {context}
 
Output schema:
{"actions":
  [
    {"action_type":"type",
     "action atom":"action",
     "purpose":"reason for recommending the action"}
  ]
}

Return only valid JSON matching this schema. Do not include markdown, commentary, or explanatory text outside the JSON.
\end{Verbatim}
\end{tcolorbox}

\paragraph{Task 3: Hypothesis tracking}

\begin{tcolorbox}[
  breakable,
  title={Prompt 3: Hypothesis Tracking},
  colback=gray!10,
  colframe=black!60,
  fonttitle=\bfseries
]
\refstepcounter{promptbox}\label{prompt:longitudinal-hypothesis-update}
\begin{Verbatim}[breaklines, fontsize=\small]
Diagnostic hypotheses should be maintained, revised, added, or deprioritized as new information becomes available.

You will be given the longitudinal case history of a patient through the previous timestep, then the list of hypotheses active at that point, then the next timestep's new case presentation. Predict the active hypotheses after incorporating this new presentation.

Apply all three operations to the prior list and report each one separately: "kept" for the prior hypotheses the new presentation leaves in play, "dropped" for the prior hypotheses it rules out, and "added" for hypotheses it newly raises that were not in the prior list. Every prior hypothesis must appear in exactly one of "kept" or "dropped". The prior list is a starting point, not a closed set -- new information can introduce a hypothesis that was not previously under consideration, and such a hypothesis belongs in "added" when the new presentation justifies it. Then output "active_hypotheses" as the complete resulting set, which is "kept" followed by "added".

Case id: {case_id}
Previous timestep: {previous}
Target timestep: {target}

History through previous timestep:
{history}

Prior active hypotheses:
{prior_active}

New target timestep presentation [{target_timstamp}]:
{new_presentation}

Output schema:
{"kept":["prior hypothesis the new presentation leaves in play"],
 "dropped":["prior hypothesis the new presentation rules out"],
 "added":["hypothesis the new presentation newly raises"],
 "active_hypotheses":["the complete resulting set, kept followed by added"]}

Return only valid JSON matching this schema. Do not include markdown, commentary, or explanatory text outside the JSON.
\end{Verbatim}
\end{tcolorbox}

\paragraph{Task 4a: Clinical evidence and reasoning typing -- Evidence span}

\begin{tcolorbox}[
  breakable,
  title={Prompt 4a: Clinical evidence and reasoning typing --- Evidence Span},
  colback=gray!10,
  colframe=black!60,
  fonttitle=\bfseries
]
\refstepcounter{promptbox}\label{prompt:typing-evidence}
\begin{Verbatim}[breaklines, fontsize=\small]
Case presentations contain evidence spans that play different roles in clinical reasoning.
 
You will be given one evidence span from a case presentation. Classify it into exactly one allowed evidence type.
 
Allowed evidence types: {evidence_types}
 
Evidence span:
{evidence_text}
 
Output schema:
{"target":"evidence","evidence_type":"one allowed evidence type"}

Return only valid JSON matching this schema. Do not include markdown, commentary, or explanatory text outside the JSON.
\end{Verbatim}
\end{tcolorbox}

\paragraph{Task 4b: Clinical evidence and reasoning typing -- Reasoning step}

\begin{tcolorbox}[
  breakable,
  title={Prompt 4b: Clinical evidence and reasoning typing --- Reasoning Step},
  colback=gray!10,
  colframe=black!60,
  fonttitle=\bfseries
]
\refstepcounter{promptbox}\label{prompt:typing-reasoning}
\begin{Verbatim}[breaklines, fontsize=\small]
Clinical reasoning traces can be categorized by the type of reasoning step and by finer-grained reasoning attributes.
 
You will be given one clinical reasoning statement. Classify the statement into exactly one allowed step type and all applicable allowed attributes.
 
Allowed step types: {step_types}
Allowed attributes: {attributes}
 
Clinical reasoning statement:
{reasoning_statement}
 
Output schema:
{"target":"reasoning_step","step_type":"one allowed step type","attributes":["allowed tag"]}

Return only valid JSON matching this schema. Do not include markdown, commentary, or explanatory text outside the JSON.
\end{Verbatim}
\end{tcolorbox}

\paragraph{Task 5: Evidence-hypothesis relation prediction}

This is a binary classification task. 
\begin{tcolorbox}[
  breakable,
  title={Prompt 5: Evidence--Hypothesis Relation Prediction},
  colback=gray!10,
  colframe=black!60,
  fonttitle=\bfseries
]
\refstepcounter{promptbox}\label{prompt:ehr}
\begin{Verbatim}[breaklines, fontsize=\small]
Clinical reasoning often requires deciding how newly observed evidence changes support for a diagnostic hypothesis.
 
You will be given one candidate hypothesis and the current evidence spans associated with that hypothesis. Choose the relation label that best describes whether the evidence supports or refutes related to the candidate hypothesis, using only the allowed relation labels.
 
Allowed relation labels: {allowed}
 
Case id: {case_id}
Timestep: {timestep}
Candidate hypothesis: {candidate}
 
Current evidence:
{evidence_list}
 
Output schema:
{"relation":"one allowed relation"}

Return only valid JSON matching this schema. Do not include markdown, commentary, or explanatory text outside the JSON.
\end{Verbatim}
\end{tcolorbox}

\subsection{LLM-as-a-Judge Prompts} \label{appx:llj-prompt}

We use the consistent LLM-as-a-judge(i.e., \texttt{GPT-5.6 Luna}\footnote{\url{https://developers.openai.com/api/docs/models/gpt-5.6-luna}}) with the default parameter setting for all LLJ-based evaluation.

\paragraph{Clinical Reasoning Evaluation Prompts} 

Referring to MedCaseReasoning \citep{wu2025medcasereasoningevaluatinglearningdiagnostic}, we apply the same clinical reasoning recall evaluation prompt to evaluate the reasoning trace recall between gold and predicted traces. The recall is calculated on trace-level. 

\begin{tcolorbox}[
  breakable,
  title={Clinical Reasoning Recall},
  colback=blue!4,
  colframe=blue!55!black,
  fonttitle=\bfseries
]
\refstepcounter{promptbox}\label{prompt:diagnostic-reason-alignment}
\begin{Verbatim}[breaklines, fontsize=\small]
You are a medical expert aligning individual clinical reasoning statements.

This task measures semantic alignment between ground-truth and predicted reasoning traces. It does not evaluate whether the predicted overall reasons are comprehensive.

For each numbered Groundtruth Diagnostic Reasons, identify any Predicted Diagnostic Reasons that shows similar clinical proposition.

Matching criteria:
- Match paraphrases that assert the similar clinical finding, inference, causal relationship, or evidence-to-diagnosis relationship.
- A predicted statement may contain additional compatible detail.
- Do not require the prediction to reproduce every secondary detail of the ground-truth statement.
- Do not match based only on shared keywords, symptoms, or diagnosis names.
- Do not match statements that reverse the clinical relationship.
- Do not judge the completeness or overall quality of the full predicted reasons.

Example:
- Ground truth: "The patient has a fever"
- Match: "The patient has a fever due to a viral infection"
- Not a match: "The patient has a sore throat"

Output instructions:
1. Return one JSON object with the single top-level key "matching_dict".
2. Each key must be a ground-truth statement number represented as a string.
3. Each value must be a list of matching predicted statements.
4. Copy every matched statement verbatim from Predicted Reasoning Statements.
5. Use an empty list when no predicted statement matches.
6. Include exactly one key for every ground-truth statement.
7. Return only the JSON object wrapped in ```json tags.

Required structure:
```json
{{
  "matching_dict": {{
    "1": [],
    "2": ["Verbatim matching predicted statement"],
    "3": ["First verbatim match", "Second verbatim match"]
  }}
}}
```
Groundtruth Diagnostic Reasons:
{gold_block}

Predicted Diagnostic Reasons:
{pred_block}
\end{Verbatim}
\end{tcolorbox}

To further evaluate the comprehensiveness of model-generated clinical reasoning traces, we apply the same prompt used in MedR-Bench \citep{qiu2025quantifying} to evaluate the alignment between the gold and predicted reasoning traces. This metric is calculated by taking the reasoning traces as a whole instead of trace-level, which is more strict than reasoning recall in the above prompt. 

\begin{tcolorbox}[
  breakable,
  title={Clinical Reasoning Quality Evaluation},
  colback=blue!4,
  colframe=blue!55!black,
  fonttitle=\bfseries
]
\refstepcounter{promptbox}\label{prompt:rationale-quality-evaluation}
\begin{Verbatim}[breaklines, fontsize=\small]
You are an experienced medical expert evaluating the quality of a model's predicted rationales relative to ground-truth rationales and the clinical information available at the current point in time.

You will be given the cumulative case information available through the current timestep, a set of ground-truth rationales, and the model's predicted reasoning traces. Evaluate the prediction in two ways.

1. Comprehensiveness

Given the set of ground-truth rationales and the model's prediction, evaluate whether the prediction comprehensively mentions each ground-truth rationale. Grade in a point-wise manner:

- A ground-truth rationale is considered mentioned only if its main content is explicitly stated in the model's prediction.
- Do not award the rationale if any key information of the ground-truth rationale is missing from the model's prediction.
- Do not award the rationale if any information in the model's prediction conflicts with the ground-truth rationale.
- Do not award the rationale if only a small part of the ground-truth rationale is mentioned in the model's prediction.
- Judge only what is explicitly stated in the model's prediction. Do not infer missing reasoning from the case information.

For each ground-truth rationale, output a Boolean indicating whether the prediction comprehensively mentions it.

Cumulative case information:
{question}

Ground-truth rationales:
{gold_block}

Model-predicted reasoning traces:
{predicted_block}

Return only a JSON object with exactly this key structure, replacing every <true or false> placeholder with a JSON Boolean:
{response_template}

- "evaluations" must contain exactly one key per ground-truth rationale, numbered in order starting at 1.
- "reasoning_review" must contain exactly one key per predicted reasoning trace, numbered in order starting at 1.
- Every value in "evaluations" must be a Boolean.
- Use an empty object when the corresponding list is empty.
\end{Verbatim}
\end{tcolorbox}

\paragraph{Diagnosis Accuracy Evaluation}

Given the complexity of clinical diagnosis evaluation, traditional ICD-10-based metrics are unable to match more implicit overlap between two diagnoses. Therefore, we follow the prior work to evaluate the diagnosis accuracy using LLM-as-a-judge \citep{gaber2025evaluating}.

\begin{tcolorbox}[
  breakable,
  title={Diagnosis Accuracy Evaluation},
  colback=blue!4,
  colframe=blue!55!black,
  fonttitle=\bfseries
]
\refstepcounter{promptbox}\label{prompt:diagnosis-matching-evaluation}
\begin{Verbatim}[breaklines, fontsize=\small]
You are an experienced healthcare professional with expertise in medical and clinical domains. I will provide a list of real diagnoses for a patient and {n} predicted diagnoses. For each predicted diagnosis, determine if it has the same meaning as one of the real diagnoses or if the prediction falls under a broader category of one of the real diagnoses (e.g., a specific condition falling under a general diagnosis category).

If it matches, return 'True'; otherwise, return 'False'.

Output format:
- Return exactly {n} lines, one verdict per predicted diagnosis, in the same order as listed below.
- Each line must be exactly True or False (capitalized).
- Wrap all verdict lines inside <evaluation> tags.
- Do not include numbering, labels, explanations, markdown, or any text outside the <evaluation> block.

Example for 2 predicted diagnoses:
<evaluation>
False
True
</evaluation>

Real Diagnoses: {real_block}

{pred_lines}
\end{Verbatim}
\end{tcolorbox}

\paragraph{Action Planning Evaluation}

To evaluate the model-predicted actions compared with the gold actions in our dataset, we design a two-way LLM-as-a-judge prompt inspired by the Clinical Reasoning Quality Evaluation prompt. 

\begin{tcolorbox}[
  breakable,
  title={Prompt 6f: Clinical Action Matching},
  colback=blue!4,
  colframe=blue!55!black,
  fonttitle=\bfseries
]
\refstepcounter{promptbox}\label{prompt:clinical-action-evaluation}
\begin{Verbatim}[breaklines, fontsize=\small]
You are an experienced medical expert evaluating the next clinical actions a model proposed for a patient case at a given point in time.

You will be given:
- Case information available at this timestep
- Reference actions: the next actions the treating clinician actually requested at this point (the coverage target)
- Proposed actions: the model's recommended next actions

Evaluate the proposed actions in two ways.

1. Matching (reference coverage). For each numbered reference action, find the numbered proposed actions that serve the same clinical intent. For instance, if reference action 1 is "CT angiography of the chest" and proposed action 2 is "CTA chest to evaluate for pulmonary embolism", then proposed action 2 matches reference action 1. If reference action 1 is "send blood cultures" and proposed action 1 is "order labs", then that is not a match.
- Do not match actions that differ in modality, anatomical site, specialty, drug class, or route.
- Do not match a broader proposed action unless carrying it out necessarily includes the reference action.
- Match on the action itself, not on the type label or the stated purpose.
- One proposed action may match several reference actions, and several proposed actions may match the same reference action.

Case information:
{case_context}

Reference actions (use these numbers in matching_dict keys):
{reference_block}

Proposed actions (use these numbers in matching_dict values and action_review keys):
{predicted_block}

Wrap your JSON output in ```json tags.

Example of the required JSON structure:
```json
{{
  "matching_dict": {{
    "1": [2],
    "2": []
  }}
}}
```

JSON numbering rules:

- "matching_dict" keys are reference-action numbers from the Reference actions list above.
- Each "matching_dict" value is a list of proposed-action numbers from the Proposed actions list above. In the example, reference action 1 matches proposed action 2.
- Use an empty list when a reference action has no matching proposed action.
- Include every reference-action number even when the list is empty. Use {{}} only when there are zero reference actions.
- "action_review" keys are proposed-action numbers from the Proposed actions list above.
- Refer to actions only by these list numbers. Do not invent new numbers.
\end{Verbatim}
\end{tcolorbox}

\end{CJK*}
\end{document}